\documentclass{article}

\usepackage{microtype}
\usepackage{graphicx}
\usepackage{subcaption}
\usepackage{booktabs}
\usepackage{multirow}
\usepackage{array}
\usepackage{xcolor}
\usepackage{placeins}
\usepackage{hyperref}

\usepackage[preprint]{icml2027}
\hypersetup{
  pdfauthor={Xizhe Zhang, Fan Shi, Mianzhao Wang, Jiangpeng Zheng, Xu Cheng, Shengyong Chen},
  pdftitle={Cross-Class Interference in Streaming Open-Vocabulary Aerial Detection}
}
\usepackage{amsmath}
\usepackage{amssymb}
\usepackage{mathtools}
\usepackage{amsthm}
\newtheorem{proposition}{Proposition}
\usepackage[capitalize,noabbrev]{cleveref}

\newcommand{\cls}[1]{\textit{#1}}
\newcommand{\meth}[1]{\textup{#1}}
\newcommand{\im}{\operatorname{im}}
\newcommand{\norm}[1]{\|#1\|_2}
\newcommand{\normalize}{\operatorname{normalize}}
\newcommand{\clip}{\operatorname{clip}}
\newcommand{\passmk}{\checkmark}
\newcommand{\tolmk}{$\sim$}
\newcommand{\failmk}{$\times$}

\icmltitlerunning{Cross-Class Interference in Streaming Open-Vocabulary Aerial Detection}

\begin{document}

\twocolumn[
  \icmltitle{Cross-Class Interference in Streaming\texorpdfstring{\\}{ }Open-Vocabulary Aerial Detection}

  \makeatletter
  \newcounter{@affilinst1}\setcounter{@affilinst1}{1}
  \newcounter{@affilinst2}\setcounter{@affilinst2}{2}
  \newcounter{@affilinst3}\setcounter{@affilinst3}{3}
  \setcounter{@affiliationcounter}{3}
  \makeatother
  \icmlsetsymbol{corr}{*}

  \begin{icmlauthorlist}
    \icmlauthor{Xizhe Zhang}{inst3}
    \icmlauthor{Fan Shi}{inst1,inst2,inst3,corr}
    \icmlauthor{Mianzhao Wang}{inst1,inst2}
    \icmlauthor{Jiangpeng Zheng}{inst3}
    \icmlauthor{Xu Cheng}{inst3}
    \icmlauthor{Shengyong Chen}{inst1,inst2,inst3}
  \end{icmlauthorlist}

  \icmlaffiliation{inst1}{Engineering Research Center of Learning-Based Intelligent System, Ministry of Education, Tianjin University of Technology, 391 Binshui West Road, Xiqing District, Tianjin 300384, China}
  \icmlaffiliation{inst2}{Key Laboratory of Computer Vision and System, Ministry of Education, Tianjin University of Technology, 391 Binshui West Road, Xiqing District, Tianjin 300384, China}
  \icmlaffiliation{inst3}{School of Computer Science and Engineering, Tianjin University of Technology, 391 Binshui West Road, Xiqing District, Tianjin 300384, China}
  \icmlcorrespondingauthor{Fan Shi}{shifan@email.tjut.edu.cn}
  \icmlkeywords{Open-Vocabulary Object Detection, Test-Time Adaptation, Cross-Class Interference, Remote Sensing}

  \vskip 0.15in
]

\printAffiliationsAndNotice{}

\begin{abstract}
Updating a subset of query templates in a streaming open-vocabulary detector can suppress unchanged classes via two coupled mechanisms. Outer unit-sphere normalization rescales updated templates' projections onto a background subspace, causing signed background-score drift whose false positives crowd out unchanged classes across per-level top-$K_\ell$ and final top-$300$ filters. On \meth{OpenRSD} streams, our closed-form unit-norm update (\meth{Exact}) locks background projections while holding the orthogonal direction fixed, raising unchanged-class recall by $+4.5$~pp on DOTA-v1.0 and $+1.6$~pp on DIOR-R with zero reverse losses. Reserving $10\%$ of final slots recovers $92\%$ (DOTA) and $66\%$ (DIOR-R) of lost targets yet leaves $54$--$87$ extra background false positives per unit. Removing the final cap still leaves $83$ DIOR-R misses ($82$ at per-level filtering): raising per-level capacity alone recovers $77/82$, versus $0/82$ for the internal post-NMS limit. Across budgets, vocabularies, \meth{OWLv2}, and LVIS, these results establish when static inference, slot reservation, or projection locking is preferable.
\end{abstract}

\section{Introduction}
\label{sec:intro}

\begin{figure*}[t]
  \centering
  \includegraphics[width=\textwidth]{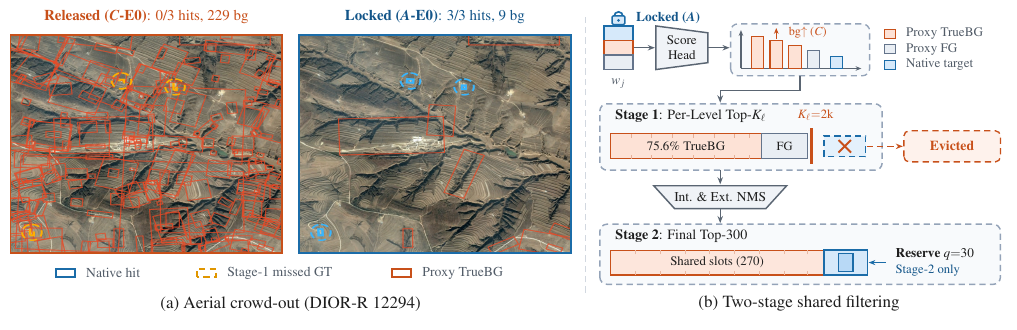}
  \vskip -0.05in
  \caption{Cross-class interference in streaming open-vocabulary aerial detection. \emph{(a)~Real aerial crowd-out} (DIOR-R \texttt{12294}, unchanged Native \cls{Windmill} GTs \texttt{0,6,7}, cap-removed $E_0$, displayed Proxy TrueBG $\ge 0.30$): releasing projections ($C$-$E_0$) floods the scene with $229$ displayed background boxes ($503$ at $0.05$) and evicts all $3/3$ \cls{Windmill} targets at Stage~1, whereas projection locking ($A$-$E_0$) cuts displayed background boxes to $9$ ($136$ at $0.05$) and retains $3/3$ hits. \emph{(b)~Two-stage shared filtering:} Proxy background fills $75.6\%$ of Stage-1 top-$2{,}000$ slots across the $82$ affected DIOR-R targets; downstream reservation ($q{=}30$) acts only at Stage~2.}
  \label{fig:teaser}
\end{figure*}

Streaming open-vocabulary detectors \citep{gu2022vild,li2022glip,minderer2022owlvit,cheng2024yoloworld,liu2024groundingdino} deployed on unlabeled aerial imagery \citep{li2024castdet,pan2025laedino} often adapt query templates online toward historical visual prototypes to compensate for vocabulary or domain mismatch, while keeping detector weights frozen and leaving well-aligned categories unmodified. In dense object detectors, however, categories are not filtered independently. Candidates from updated proxy classes and frozen native classes compete inside shared per-level top-$K_\ell$ filters and a shared final output cap of $K_{\text{out}}{=}300$ detections per image or tiled patch (\cref{fig:teaser}). On background-heavy aerial streams, where $42.1\%$ of single-scale DOTA-v1.0 patches contain zero annotated objects and zero-shot detectors already exhibit high false-positive rates \citep{tsourveloudis2026aerial}, even modest upward drift in proxy background logits floods these shared pools and removes true native detections whose templates were never modified.

Prior work showed that fixed per-image detection caps induce cross-class ranking interactions in \emph{static} detectors \citep{dave2021evaluating}, while streaming test-time adaptation (TTA) \citep{wang2021tent,wang2022cotta,niu2023sar} faces error accumulation and ranking inversions under latency or calibration constraints \citep{alfarra2024evaluation,sheng2025illusion,sreeram2026tempora,jiang2026zaec}. Training-free vision-language adaptation updates caches \citep[\meth{TDA},][]{karmanov2024tda}, Bayesian posteriors \citep[\meth{BCA}/\meth{BCA+},][]{zhou2025bca,zhou2025bcaplus}, or whitened prototypes \citep[\meth{SOBA},][]{ding2025soba}; gradient-based prompt regularizers use text dispersion \citep[\meth{C-TPT},][]{yoon2024ctpt} or inter-class orthogonality \citep[\meth{O-TPT},][]{sharifdeen2025otpt}, and open-vocabulary detection TTA uses Mean-Teacher updates \citep{tarvainen2017meanteacher,gao2025ttaod}, text adapters \citep[\meth{VLOD-TTA},][]{belal2026vlodtta}, or visual-token prompt refinement \citep[\meth{ViTPrompt},][]{qin2026vitprompt}. None links a streaming template update to target loss in unchanged classes, nor separates what downstream slot allocation recovers from what persists upstream.

Building on \citet{dave2021evaluating}, we trace \emph{streaming} cross-class interference end to end—identifying the geometric trigger, localizing target loss across two shared filters, and comparing upstream projection control against slot reservation—with three contributions:

\textbf{(1) Mechanism and isolation.} Decomposing logits along an online background subspace shows that outer unit-sphere normalization rescales background projections and drives signed drift in shared top-$K$ pools (\cref{sec:problem,sec:method}). We derive \meth{Exact}, a closed-form unit-norm update locking this projection, and use a $2{\times}2$ design to separate projection locking from orthogonal direction.

\textbf{(2) Slot reservation vs.\ upstream pruning.} Per-target tracking across both filters (\cref{sec:native}) shows that final slot reservation recovers most affected DOTA-v1.0 targets, whereas a DIOR-R $2{\times}2$ capacity intervention identifies Stage-1 per-level pruning as the causal bottleneck behind remaining misses.

\textbf{(3) Budget trade-offs and scope.} Across false-positive budgets (\cref{sec:budget}), projection locking shifts relative recall by $+1.52$ to $+3.51$~pp (persisting under slot reservation), trading tight-budget \cls{Small\_Vehicle} recall for relaxed-budget recall and \cls{Harbor} protection. Frozen calibration, four vocabularies, and \meth{OWLv2}/LVIS audits (\cref{sec:gen,sec:when}) establish when static inference, reservation, or projection locking helps.

\section{Problem Setup and Shared Candidate Competition}
\label{sec:problem}

\subsection{Causal Streaming Protocol and Scoring Head}
A frozen open-vocabulary detector processes an unlabeled aerial stream $\{I_1,\dots,I_T\}$ in strict \textbf{causal single-pass} order: subspace statistics and prototype buffers start empty at $t{=}1$, $I_t$ is scored using only $\{I_1,\dots,I_{t-1}\}$ before updating (\texttt{predict} $\to$ \texttt{update}), and no gradients are computed. Online updates use no labels, frozen operating points use calibration labels, and retrospective sweeps use deployment labels. Here \emph{single-pass} refers to causal image order; when rotation-consensus mining (\meth{CoCal}) triggers on $I_t$, the post-prediction update runs one $90^\circ$ rotated pass.

Let $x\in\mathbb{R}^d$ be the post-projection visual embedding at a dense location in \meth{OpenRSD} with $d{=}256$ or at a region proposal in \meth{OWLv2} with $d{=}512$, and let $\{w_j\}_{j=1}^M$ with $\norm{w_j}{=}1$ denote query templates for classes $c(j)\in\{1,\dots,C\}$. In \meth{OpenRSD}, $10$ templates per class traverse a three-layer two-way cross-attention module before classification, so the hooked $w_j$ are \textbf{post-cross-attention, image-conditioned templates}. In \meth{OWLv2}, $w_j$ are static projected text embeddings with one template per class. Template logits take the affine form
\begin{equation}
  \ell_j(x) = g(x)\,x^\top w_j + b(x),
  \label{eq:affine}
\end{equation}
where the scale $g(x){>}0$ and bias $b(x)$ are FPN-level constants in \meth{OpenRSD} and per-proposal learned terms in \meth{OWLv2}. To produce per-class scores, \meth{OpenRSD} takes the maximum logit across each class's templates before applying a sigmoid, whereas \meth{OWLv2} passes its single template logit directly through a sigmoid.

Target classes partition into disjoint subsets $\mathcal{C}_{\text{proxy}}\sqcup\mathcal{C}_{\text{native}}$. \textbf{Proxy} classes are queried with external semantic-neighbor templates such as \cls{Oil\_Or\_Gas\_Facility} for \cls{Storage\_Tank} (Appendix~\ref{app:protocol}) that remain mapped to target class IDs and are adapted online, whereas \textbf{Native} classes keep unmodified in-domain templates throughout.

\begin{figure*}[t]
  \centering
  \includegraphics[width=\textwidth]{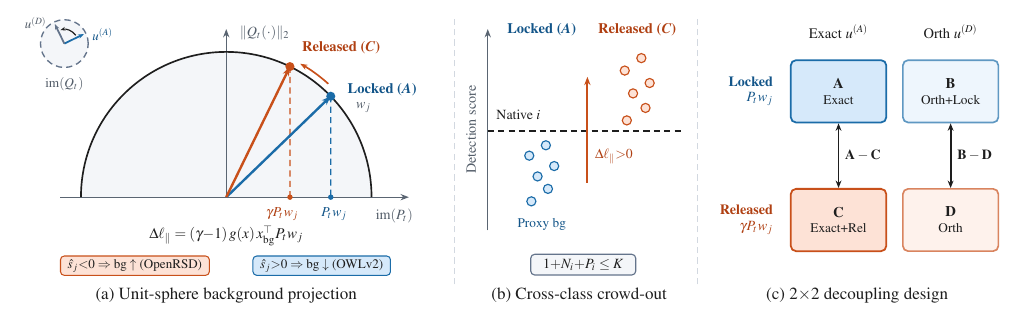}
  \vskip -0.05in
  \caption{Geometry of background-projection drift and $2{\times}2$ controlled design. \emph{(a)~Unit-sphere projection (schematic, 1D slice along $P_t w_j$):} $w_j$ and Locked ($A$) coincide on the unit circle while rotating in $\im(Q_t)$ at radius $r_{t,j}$ (inset: $u^{(A)}$ vs.\ $u^{(D)}$); Released ($C$) scales $P_t w_j$ by $\gamma$, adding $(\gamma{-}1)g(x)x_{\text{bg}}^\top P_t w_j$ (for typical $\gamma{<}1$, violating \cref{eq:gamma_cond}, drift is upward for $\hat{s}_j{<}0$ [\meth{OpenRSD}] and downward for $\hat{s}_j{>}0$ [\meth{OWLv2}]). \emph{(b)~Score-axis crowd-out:} upward drift raises $P_i$ past $1{+}N_i{+}P_i{\le}K$, evicting fixed Native $i$. \emph{(c)~$2{\times}2$ decoupling:} fixed-direction $A{-}C$ and $B{-}D$ isolate projection locking.}
  \label{fig:geom}
\end{figure*}

\subsection{Two-Stage Shared Filtering and Survival Condition}
\label{sec:rank_cond}
Even when Native templates remain untouched, \meth{OpenRSD} filters predictions jointly across all classes at two sequential bottlenecks (\cref{fig:teaser}b). \textbf{Stage~1} is per-level top-$K_\ell$ filtering, which retains the highest-scoring $K_\ell$ candidates across all classes at each FPN scale \citep{lin2017fpn} at strides $8$, $16$, and $32$ before NMS. Between Stage~1 and Stage~2, concatenated multi-level candidates pass through internal class-wise rotated NMS and an internal $2{,}000$-box cap (Appendix~\ref{app:head_cfg}), followed by external class-wise rotated NMS. \textbf{Stage~2} is the final top-$300$ cap, which truncates post-NMS detections across all classes to at most $K_{\text{out}}{=}300$ boxes per image or patch. Because both internal and external NMS operate per class, Proxy candidates cannot directly suppress Native boxes during NMS.

Within any shared candidate pool of capacity $K$ under a fixed tie-breaking rule, consider a Native candidate $i$ whose score is unchanged. Let $N_i$ and $P_i$ denote the numbers of strictly higher-ranked Native and Proxy candidates in that pool. Candidate $i$ survives the stage if and only if
\begin{equation}
  1 + N_i + P_i \le K.
  \label{eq:survival}
\end{equation}
When streaming updates alter only Proxy scores and the surviving Native pool is fixed, upward Proxy background drift increases $P_i$ and pushes $i$ past the boundary \eqref{eq:survival}. Because \eqref{eq:survival} applies separately within each stage, any Stage-1 drop changes the candidate set entering Stage~2, where $N_i$ and $P_i$ must be recounted. Modifying only Stage~2, such as reserving $q{=}30$ of $300$ final slots for Native detections while keeping total outputs fixed at $300$, can therefore rescue only candidates that already survived Stage~1.

Our attribution distinguishes three nested GT outcomes: \textbf{candidate survival} (passes Stages~1 and~2), \textbf{GT coverage} ($\ge 1$ surviving same-class box with rotated $\text{IoU}\ge 0.50$), and \textbf{strict one-to-one matching} (greedy descending-score assignment at $\text{IoU}\ge 0.50$, counting duplicates as FPs).

\subsection{Evaluation Metrics and Calibration Protocols}
We evaluate four quantities (full definitions in Appendix~\ref{app:protocol}):
\begin{itemize}\setlength{\itemsep}{1pt}\setlength{\parskip}{0pt}\setlength{\topsep}{2pt}
  \item \textbf{Accuracy.} Rotated Proxy/Native AP50, strict Native TP and recall, and harmonic mean HM (appendices).
  \item \textbf{Fixed-threshold background FPs.} TrueBG@$\tau$ counts Proxy boxes per unit with score $\ge\tau$ and max rotated IoU $<0.10$ against all GTs ($\tau{=}0.30$ \meth{OpenRSD}, $0.10$ \meth{OWLv2}).
  \item \textbf{Retrospective budget sweeps.} At $b\!\in\!\{1,2,5\}$, R@$b$ is max Proxy micro-recall from sweeping a global threshold with deployment labels under Proxy FP/unit $\le b$ (atomic ties), giving $\Delta(b){=}R_A(b){-}R_C(b)$ and $I{=}\Delta(5){-}\Delta(1)$.
  \item \textbf{Strict frozen-threshold deployment.} On a causal $30\%{\to}70\%$ zero-scene-overlap split, thresholds $\tau_m(b)$ fit solely on calibration scenes ($K0$ raw, $K1_\beta$ targeting $\beta b$ for $\beta\!\in\!\{0.5,0.8\}$, split classwise shifts $K3$) under integer compliance $\text{FP}\le b\cdot N_{\text{dep}}$; recall is comparable only when both arms pass.
\end{itemize}
DOTA-v1.0 normalizes FP per patch and resamples over $321$ original scenes; DIOR-R counts and resamples per image.

\subsection{Relation to Static Cap Effects and VLM TTA}
Unlike \citet{dave2021evaluating}'s offline static-cap analysis and \meth{GRAIN} \citep{zhou2026grain}, where multi-crop re-observation crowds a shared final top-$K$ cap, streaming template updates induce background logit drift across both per-level and final filters. Whereas narrow-vocabulary weight fine-tuning degrades out-of-vocabulary coverage even when output caps are expanded to $3{,}000$ boxes \citep{bui2026losing}, frozen streaming template updates suffer recoverable Stage-2 truncation alongside Stage-1 pruning. Finally, unlike \meth{SubTTA} \citep{zeng2026subtta}, which updates visual LayerNorm parameters for classification, and recent VLM/OVD TTA \citep{shu2022tpt,farina2024zero,zhang2024dpe,belal2026vlodtta,qin2026vitprompt} over frozen detectors \citep{radford2021clip,minderer2023owlv2,liu2024remoteclip,huang2025openrsd}, we lock template background projections without gradients and link update geometry directly to two-stage candidate allocation.

\section{Geometry of Background Drift and Controlled Design}
\label{sec:method}

\subsection{Background Projection Rescaling and \meth{Exact} Update}
\label{sec:exact_math}

At step $t$, let $U_t\in\mathbb{R}^{d\times k}$ have orthonormal columns ($U_t^\top U_t{=}I_k$) spanning the rank-$k$ background subspace estimated from $\{I_1,\dots,I_{t-1}\}$, with projectors $P_t{=}U_t U_t^\top$ and $Q_t{=}I{-}P_t$. Decomposing any unit-norm proxy template $w_j{=}P_t w_j{+}Q_t w_j$ splits \eqref{eq:affine} into
\begin{equation}
  \ell_j(x) = g(x)\big[(P_t x)^\top P_t w_j + (Q_t x)^\top Q_t w_j\big] + b(x).
  \label{eq:decomp}
\end{equation}
Consider an orthogonal-prototype blend with outer L2 normalization (\meth{Orth}), $\widetilde{w}_{t,j}^{\text{orth}} = \normalize((1{-}\alpha_{t,c})w_j + \alpha_{t,c}\hat{v}_{t,c,\perp})$, where $\hat{v}_{t,c,\perp}\in\im(Q_t)$ is a unit-norm orthogonalized class prototype and $\alpha_{t,c}\in(0,1)$. Because $P_t\hat{v}_{t,c,\perp}{=}0$, outer normalization rescales the background projection by $\gamma_{t,j} = (1{-}\alpha_{t,c})/\norm{(1{-}\alpha_{t,c})w_j + \alpha_{t,c}\hat{v}_{t,c,\perp}}$, which generally differs from one. Under unit vectors, $0{<}\alpha_{t,c}{<}1$, and a nonzero blend,
\begin{equation}
  \gamma_{t,j} > 1 \iff w_j^\top \hat{v}_{t,c,\perp} < -\frac{\alpha_{t,c}}{2(1-\alpha_{t,c})},
  \label{eq:gamma_cond}
\end{equation}
so outer normalization usually shrinks ($\gamma_{t,j}{<}1$) but can occasionally expand $P_t w_j$ when template and orthogonal prototype are strongly anti-aligned, as observed on DOTA \cls{Storage\_Tank} in $3{,}110/49{,}610$ template steps with $\gamma{>}1.001$ (proof and distribution in Appendix~\ref{app:geometry}). Let $x_{\text{bg}}$ denote a true-background embedding with no overlapping annotated object. For a fixed template $w_j$ and step $t$, whenever the expected unadapted background projection $\hat{s}_j{=}\mathbb{E}[g(x_{\text{bg}})x_{\text{bg}}^\top P_t w_j]$ is systematically signed, rescaling $P_t w_j$ adds a parallel shift $(\gamma_{t,j}{-}1)g(x_{\text{bg}})x_{\text{bg}}^\top P_t w_j$: upward when $\gamma_{t,j}{<}1$ and $\hat{s}_j{<}0$ (\meth{OpenRSD}), and downward when $\gamma_{t,j}{<}1$ and $\hat{s}_j{>}0$ (\meth{OWLv2}).

To remove this parallel shift, \meth{Exact} locks $P_t w_j$ per template and adapts only inside $\im(Q_t)$. Normalizing $\hat{w}_{t,j,\perp} = Q_t w_j/\norm{Q_t w_j}$, forming the re-projected orthogonal blend
\begin{equation}
  u_{t,j} = \frac{Q_t\big((1-\alpha_{t,c})\hat{w}_{t,j,\perp} + \alpha_{t,c}\hat{v}_{t,c,\perp}\big)}{\norm{Q_t\big((1-\alpha_{t,c})\hat{w}_{t,j,\perp} + \alpha_{t,c}\hat{v}_{t,c,\perp}\big)}},
  \label{eq:blend}
\end{equation}
and reconstructing with exact residual orthogonal norm gives
\begin{equation}
  \widetilde{w}_{t,j} = P_t w_j + r_{t,j} u_{t,j}, \qquad r_{t,j} = \sqrt{1 - \norm{P_t w_j}^2}.
  \label{eq:exact}
\end{equation}
Note that $\norm{Q_t w_j}{=}r_{t,j}$ for unit vectors $w_j$. Under non-degeneracy of $r_{t,j}$, the orthogonalized prototype, and the blend (exact numerical guards in Appendix~\ref{app:geometry}), \eqref{eq:exact} satisfies both $P_t\widetilde{w}_{t,j}{=}P_t w_j$ and $\norm{\widetilde{w}_{t,j}}{=}1$; degenerate cases fall back to $w_j$, and $\mathcal{C}_{\text{native}}$ templates remain untouched.

\textbf{Conditional logit-shift identity.} Under shared post-cross-attention visual features $x$, scale $g(x)$, and bias $b(x)$, the logit change $\Delta\ell_j(x){=}\ell_j^{\text{adapt}}(x){-}\ell_j^{\text{static}}(x)$ satisfies
\begin{equation}
  \Delta \ell_j(x) = g(x)\,(Q_t x)^\top Q_t(\widetilde{w}_{t,j} - w_j),
  \label{eq:shift}
\end{equation}
eliminating parallel drift under the current projector $P_t$ identically. Two limits remain: real background embeddings carry nonzero orthogonal residuals $Q_t x$, and $P_t$ evolves causally along the stream. Live hook audits confirm $\max\|P_t(\widetilde{w}_{t,j}{-}w_j)\|_\infty\!\le\!1.30{\times}10^{-7}$ across $4.4\text{M}$ template-level checks logged separately over the three FPN levels ($3{,}158{,}580$ on DIOR-R and $1{,}257{,}060$ on DOTA-v1.0).

\subsection{Online Estimation and $2{\times}2$ Fixed-Direction Design}
\label{sec:design}

\textbf{Causal subspace and prototype mining (\meth{OpenRSD}).} After scoring $I_t$, we deterministically sample $64$ spatial embeddings per FPN level, forming $X_t\in\mathbb{R}^{192\times d}$, and accumulate the uncentered second-moment matrix $S_t{=}\sum_{\tau\le t} X_\tau^\top X_\tau$ over $N_t{=}192t$ sampled embeddings to capture dominant background directions including any nonzero mean. We extract the top-$k$ eigenvectors $U_{t+1}$ at $k{=}8$ once $N_t{\ge}512$. Proxy prototypes are mined from shared \meth{Static} outputs via on-demand \meth{CoCal} so that every arm reads identical historical states, and update strength $\alpha_{t,c}$ is gated jointly by buffer count and cosine coherence (full thresholds and gating equation in Appendix~\ref{app:online_eqs}).

\textbf{Decoupling projection locking from orthogonal direction.} Comparing full \meth{Exact} ($A$) directly against full \meth{Orth} ($D$) conflates projection locking with whether the orthogonal blend uses unit $\hat{w}_{t,j,\perp}$ ($u^{(A)}$) or unnormalized $Q_t w_j$ ($u^{(D)}$). On identical caches and trajectories, our $2{\times}2$ design (\cref{fig:geom}c) pairs locked $A$ vs.\ released $C$ (matching \meth{Orth}'s $\gamma_{t,j}$ along $u^{(A)}$) and locked $B$ vs.\ released $D$ (\meth{Orth}) along $u^{(D)}$, making fixed-direction \textbf{$A{-}C$} and \textbf{$B{-}D$} our primary causal contrasts. Because unit norm couples $\norm{P_t\widetilde{w}_{t,j}}^2 + \norm{Q_t\widetilde{w}_{t,j}}^2 = 1$, we also audit an orthogonal-radius control ($T_E$) and historical-mean affine controls ($M_E$, $M_O$; App.~\ref{app:geometry}).

\section{Experiments}
\label{sec:exp}

\subsection{Setup and Full-Stream Baselines}
\label{sec:baselines}

We evaluate frozen \meth{OpenRSD~A12} \citep[$d{=}256$, slot seed \texttt{2026}, score floor $0.05$, rotated NMS $\text{IoU}{=}0.30$, top-$300$/img;][]{huang2025openrsd} on \textbf{DOTA-v1.0} \citep[$5{,}297$ patches / $458$ scenes, $2{,}231$ empty, $8$ Proxy / $7$ Native;][]{xia2018dota} and \textbf{DIOR-R} \citep[$11{,}738$ imgs, $9$ Proxy / $11$ Native;][]{cheng2022anchor}. Here \meth{r8}/\meth{r16} denote ranks $8$/$16$, and \texttt{s42}/\texttt{s100} denote scene-grouped orders. DOTA \meth{Exact} Proxy AP50 is reported across all three protocols: shuffled full stream ($69.00$, \cref{tab:baselines}), \texttt{s42} $70\%$ deployment ($68.204$, \cref{tab:native}), and \texttt{s42} full stream ($66.46$, \cref{sec:gen}).

\begin{table*}[t]
  \caption{Full-stream causal benchmarks on frozen \meth{OpenRSD~A12} (shuffled streams, slot seed \texttt{2026}, empty bank at $t{=}1$; DIOR-R $11{,}738$ imgs, DOTA-v1.0 $5{,}297$ patches incl.\ $2{,}231$ empty). \meth{1$\times$ SV}: single-view ($s_0\!\ge\!0.45$); \meth{+CoCal}: $90^\circ$ triggers ($50.0\%$ DIOR-R / $52.3\%$ DOTA).}
  \label{tab:baselines}
  \vskip 0.04in
  \centering
  \resizebox{\textwidth}{!}{%
  \setlength{\tabcolsep}{3.5pt}
  \begin{scriptsize}
  \begin{tabular}{lcccccccc}
    \toprule
    & \multicolumn{4}{c}{\textbf{DIOR-R} (shuffled full, $11{,}738$ imgs)} & \multicolumn{4}{c}{\textbf{DOTA-v1.0} (shuffled full, $5{,}297$ patches)} \\
    \cmidrule(lr){2-5}\cmidrule(lr){6-9}
    Method (View Budget) & Proxy AP50 & Native AP50 & TrueBG@0.30 & R@1 / 2 / 5 & Proxy AP50 & Native AP50 & TrueBG@0.30 & R@1 / 2 / 5 \\
    \midrule
    \meth{Static} (1$\times$ SV) & 56.17 & 77.47 & 0.153 & 58.95 / 64.88 / 71.70 & 62.41 & 69.57 & 2.657 & 59.69 / \textbf{68.51} / \textbf{77.19} \\
    \meth{TDA-adapted} (1$\times$ SV) & 58.63 & 77.47 & 0.217 & 62.47 / 68.25 / 74.64 & \textbf{69.50} & 69.51 & 7.729 & 61.21 / 67.73 / 75.27 \\
    \meth{BCA+ dense} ($\gamma{=}0.5$, 1$\times$ SV) & 57.62 & 77.47 & 0.317 & 49.52 / 63.42 / 73.45 & 60.36 & 69.57 & 3.355 & 57.57 / 66.67 / 76.88 \\
    \meth{SOBA-inspired} ($\alpha{=}2.0$, 1$\times$ SV) & 59.69 & 77.42 & 4.882 & 61.69 / 67.39 / 74.68 & 66.61 & 69.40 & 23.273 & 59.72 / 68.12 / 75.73 \\
    \midrule
    \meth{Orth r8} (1$\times$ SV, no CoCal) & 62.36 & 76.45 & 71.422 & 70.54 / 75.99 / 81.11 & 61.45 & 67.31 & 112.469 & 58.01 / 61.98 / 67.87 \\
    \textbf{\meth{Exact r8} (1$\times$ SV, no CoCal)} & 62.79 & 77.38 & 3.851 & 69.11 / 76.04 / 83.53 & 64.58 & 69.38 & 20.447 & 56.47 / 62.20 / 71.37 \\
    \midrule
    \meth{Orth r8} (+CoCal) & 62.69 & 76.38 & 73.935 & \textbf{70.80} / \textbf{76.94} / 82.13 & 68.05 & 66.91 & 125.618 & \textbf{62.26} / 67.44 / 74.55 \\
    \textbf{\meth{Exact r8} (+CoCal)} & \textbf{62.96} & 77.40 & 4.067 & 69.52 / 76.55 / \textbf{83.73} & 69.00 & 69.38 & 21.640 & 57.53 / 64.15 / 74.89 \\
    \bottomrule
  \end{tabular}
  \end{scriptsize}%
  }
\end{table*}

\cref{tab:baselines} anchors our analysis against standard single-view baselines \citep[\meth{TDA-adapted}, \meth{BCA+ dense}, \meth{SOBA-inspired}; details in Appendix~\ref{app:baselines}]{karmanov2024tda,zhou2025bcaplus,ding2025soba}. On DIOR-R, \meth{Exact~r8} leads Proxy AP50 ($62.96$, $+4.33$ over \meth{TDA-adapted}) and retains $+4.16$ AP50 strictly single-view ($62.79$), though gains concentrate heavily in \cls{Storage\_Tank} ($81.95$ vs.\ $43.95$; single-view \meth{Exact~r8} reaches $82.03$). On DOTA-v1.0, \meth{Exact~r8} trails \meth{TDA-adapted} on AP50 ($69.00$ vs.\ $69.50$) and relies on \meth{CoCal} ($-4.42$ AP50 single-view as weak-starting \cls{Storage\_Tank} starves under $s_0\!\ge\!0.45$). Across both datasets and view budgets, \meth{Orth~r8} inflates TrueBG@0.30 by $5.5$--$18.5\times$ and drops Native AP50 by $1.0$--$2.7$~pp, whereas \meth{Exact~r8} keeps Native AP50 within $0.07$--$0.19$~pp of \meth{Static}. The next two subsections dissect where these Native losses occur, how far slot reservation reaches, and how Proxy recall behaves across false-positive budgets.

\subsection{Two-Stage Native Attrition and Slot Reservation}
\label{sec:native}

\begin{figure*}[t]
  \centering
  \includegraphics[width=\textwidth]{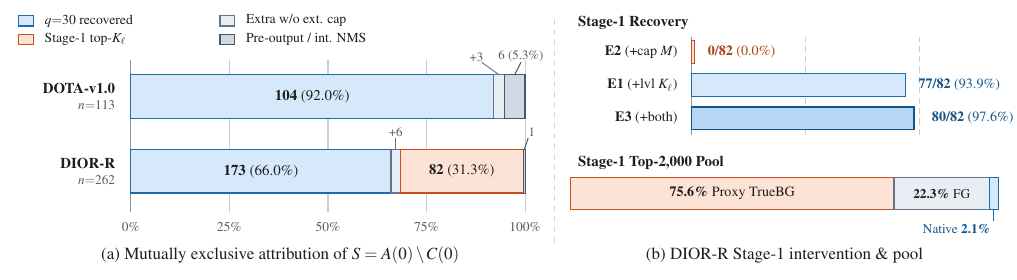}
  \vskip -0.05in
  \caption{\emph{(a)~Mutually exclusive fate} of $S{=}A(0)\setminus C(0)$ ($0$ rev.\ losses; \texttt{s42} $70\%$ dep.: $2{,}492$ DOTA / $16{,}900$ DIOR-R Native GTs; $C_{q=30}\!\subset\!C_{\text{relaxed\_ext}}$; $B{-}D$: $116/125$ DOTA, $246/366$ DIOR-R at $q{=}30$, $118/125$ and $250/366$ w/o ext.\ cap, $116/116$ at top-$K_\ell$). \emph{(b)~DIOR-R Stage-1 $2{\times}2$ intervention \& top-$2{,}000$ pool} on the same $82$ Stage-1 GTs (no ext.\ cap): $E_2$ (+$M$) recovers $0/82$, $E_1$ (+$K_\ell$) $77/82$, and $E_3$ (+both) $80/82$, cutting full $A{-}C$ TP gap $87\!\to\!15\!\to\!5$ while raising $C$ TrueBG@0.05 $1.78\times$ ($445.9\!\to\!793.9$/img, $+144.9$~ms/img; still $17.1\times$ $A$'s $46.5$/img, $+302.7$~ms/img at $E_3$). Bottom bar: descriptive $C$-$E_0$ top-$2{,}000$ pool ($75.6\%$ Proxy TrueBG, $22.3\%$ Proxy FG/other, $2.1\%$ Native; App.~\ref{app:capacity}, \cref{fig:app_gallery}).}
  \label{fig:native}
\end{figure*}

\begin{table*}[t]
  \caption{Native protection, reservation ($q{=}30$ of $300$ slots), and external cap removal (\texttt{relaxed\_ext}) on \texttt{s42} $70\%$ deployment segments (DOTA: $3{,}875$ patches / $321$ scenes, $2{,}492$ Native GT; DIOR-R: $8{,}217$ imgs, $16{,}900$ Native GT). Differences and ratios are computed from unrounded values.}
  \label{tab:native}
  \vskip 0.04in
  \centering
  \resizebox{\textwidth}{!}{%
  \setlength{\tabcolsep}{3.5pt}
  \begin{scriptsize}
  \begin{tabular}{llrrrrrrrrrr}
    \toprule
    & & \multicolumn{5}{c}{\textbf{DOTA-v1.0} (\texttt{s42} dep.\ $70\%$, $2{,}492$ Native GT)} & \multicolumn{5}{c}{\textbf{DIOR-R} (\texttt{s42} dep.\ $70\%$, $16{,}900$ Native GT)} \\
    \cmidrule(lr){3-7}\cmidrule(lr){8-12}
    Setting & Arm & Nat.\ AP50 & Nat.\ TP & Nat.\ Rec\% & Prx.\ AP50 & TrueBG@0.30 & Nat.\ AP50 & Nat.\ TP & Nat.\ Rec\% & Prx.\ AP50 & TrueBG@0.30 \\
    \midrule
    \multirow{5}{*}{$q{=}0$ (orig.\ cap $300$)} & \meth{Static} & 71.503 & 2,252 & 90.369 & 62.924 & 2.64 & 77.824 & 14,900 & 88.166 & 56.460 & 0.15 \\
    & $A$ (\meth{Exact}) & 71.228 & 2,236 & 89.727 & 68.204 & 23.82 & 77.749 & 14,869 & 87.982 & 63.249 & 4.02 \\
    & $C$ (Exact dir., rel.) & 68.917 & 2,123 & 85.193 & 68.877 & 110.88 & 77.155 & 14,607 & 86.432 & 63.503 & 58.66 \\
    & $D$ (\meth{Orth}) & 68.605 & 2,104 & 84.430 & 67.363 & 128.82 & 76.804 & 14,491 & 85.746 & 63.244 & 72.83 \\
    & $M_E$ (hist.\ mean) & 71.502 & 2,252 & 90.369 & 62.509 & 0.50 & 77.823 & 14,899 & 88.160 & 59.844 & 0.16 \\
    \midrule
    \multirow{4}{*}{$q{=}30$ (fixed $300$)} & \meth{Static} & 71.502 & 2,252 & 90.369 & 62.689 & 2.62 & 77.826 & 14,901 & 88.172 & 56.411 & 0.15 \\
    & \textbf{$A$ (\meth{Exact})} & \textbf{71.489} & \textbf{2,250} & \textbf{90.289} & 68.177 & \textbf{23.69} & \textbf{77.827} & \textbf{14,896} & \textbf{88.142} & 63.202 & \textbf{4.02} \\
    & \textbf{$C$ (Exact dir., rel.)} & \textbf{71.475} & \textbf{2,239} & \textbf{89.848} & 68.863 & \textbf{110.46} & \textbf{77.653} & \textbf{14,806} & \textbf{87.609} & 63.479 & \textbf{58.49} \\
    & $D$ (\meth{Orth}) & 71.465 & 2,238 & 89.807 & 67.355 & 128.34 & 77.572 & 14,775 & 87.426 & 63.226 & 72.54 \\
    \midrule
    \multirow{2}{*}{\texttt{relaxed\_ext} (no ext.\ cap)} & $A$ (\meth{Exact}) & 71.510 & 2,252 & 90.369 & 69.093 & 27.04 & 77.825 & 14,900 & 88.166 & 63.336 & 4.03 \\
    & $C$ (Exact dir., rel.) & 71.489 & 2,243 & 90.008 & 69.862 & 130.80 & 77.655 & 14,813 & 87.651 & 63.597 & 63.47 \\
    \midrule
    \multirow{2}{*}{Contrasts ($\Delta$)} & $A(30){-}C(30)$ (same-$q$) & $+0.014$ & $+11$ & $+0.441$ & $-0.686$ & $-86.77$ & $+0.174$ & $+90$ & $+0.533$ & $-0.277$ & $-54.47$ \\
    & $C(30){-}A(0)$ (cross-pol.) & $+0.247$ & $+3$ & $+0.120$ & $+0.659$ & $+86.64$ & $-0.096$ & $-63$ & $-0.373$ & $+0.230$ & $+54.46$ \\
    \bottomrule
  \end{tabular}
  \end{scriptsize}%
  }
\end{table*}

We trace every Native GT on \texttt{s42} deployment segments (full 8-arm tables in Appendices~\ref{app:attribution}--\ref{app:capacity}).

\textbf{Zero-reversal protection.} At $q{=}0$ (\cref{tab:native}), locking $P_t w_j$ ($k{=}8$, $A{-}C$) retains $113$ additional Native TPs on DOTA ($+4.535$~pp $[1.249, 9.156]$; AP50 $+2.311$) and $262$ on DIOR-R ($+1.550$~pp $[1.266, 1.862]$; AP50 $+0.594$), with zero reverse losses ($B{-}D$: $+125/0$ DOTA, $+366/0$ DIOR-R). All Native differences come from lost coverage, with zero matching failures and median score/rank shifts of $0.0$ on shared hits. Relative to \meth{Static}, $A(0)$ misses $16$ (DOTA) and $31$ (DIOR-R) Native TPs. $S{=}A(0)\setminus C(0)$ spans $22$ DOTA scenes ($65.5\%$ in two; App.~\ref{app:attribution}) and $165$ DIOR-R images. Excluding the two highest-contributing DOTA scenes from evaluation (fixed online history) retains $39$ targets across $20$ scenes ($+1.71$~pp, $95\%$~CI $[0.85, 2.84]$); under a second arrival order with fixed split membership (\texttt{order100}; App.~\ref{app:attribution}), $A$ retains $117$ DOTA and $270$ DIOR-R targets, both with zero reverse losses for $A(0)\setminus C(0)$.

\textbf{Slot reservation ($q{=}30$) and Stage-1 capacity intervention.} Reserving $q{=}30$ of $300$ slots for Native boxes recovers $104/113$ ($92.04\%$) of $S$ on DOTA and $173/262$ ($66.03\%$) on DIOR-R (\cref{fig:native}a, \cref{tab:native}), narrowing the $A{-}C$ Native AP50 gap to $+0.014$ and $+0.174$ at minimal Proxy cost ($-0.027$/$-0.047$ for $A$). Total $C(30)$ Native TPs rise by $+116$ and $+199$ (also rescuing $12$ and $26$ \meth{Static} targets lost by $A(0)$ at Stage~2), and every $C(30)$ hit survives \texttt{relaxed\_ext} ($0$ reverse misses). Yet two gaps persist:
(i) \emph{Same-$q$ recall and background FPs:} at $q{=}30$, $A{-}C$ leads by $+0.441$~pp $[0.088, 0.912]$ (DOTA) and $+0.533$~pp $[0.379, 0.724]$ (DIOR-R) with TrueBG@0.30 lower by $86.77$ and $54.47$; cross-policy $C(30){-}A(0)$ is $+0.120$~pp ($+3$~TP) on DOTA and $-0.373$~pp ($-63$~TP) on DIOR-R while raising TrueBG by $+86.64$ and $+54.46$.
(ii) \emph{Stage-1 attrition and causal intervention:} \texttt{relaxed\_ext} recovers $3$ more DOTA ($107/113$) and $6$ more DIOR-R ($179/262$) targets, leaving $6$ unsubdivided pre-Stage-2 DOTA misses and $83$ DIOR-R misses ($31.68\%$: $82$ at per-level top-$K_\ell$, $1$ at internal NMS/cap; $B{-}D$: $116/116$ at top-$K_\ell$). Distinct from the geometry $2{\times}2$ ($A/B/C/D$), we independently varied per-level $K_\ell\!\in\!\{2\text{k},10\text{k}\}$ and internal post-NMS cap $M\!\in\!\{2\text{k},10\text{k}\}$ on DIOR-R \texttt{s42} arms $A$ and $C$ with fixed online history and the final top-$300$ cap removed (external NMS retained; $E_0$--$E_3$, \cref{fig:native}b, App.~\ref{app:capacity}). In arm $C$, raising $K_\ell$ alone ($E_1$) recovered $77$ of the $82$ Stage-1 targets ($93.9\%$); raising $M$ alone ($E_2$) recovered none ($0/82$); raising both ($E_3$) recovered $80$ ($97.6\%$) and reduced the full deployment-set Native TP gap $A{-}C$ from $87$ to $5$ ($+0.030$~pp $[0.000, 0.060]$). Stage-1 pool logging shows proxy background boxes fill $75.6\%$ of top-$2{,}000$ slots across these $82$ targets. Expanding $C$ ($E_0\!\to\!E_3$) inflates cap-removed TrueBG@0.05 from $445.9$ to $793.9$/img ($17.1\times$ $A$'s $46.5$/img under $E_3$) and adds $144.9$~ms/img decode time ($876.9$ vs.\ $574.2$~ms for $A$).

\textbf{Auxiliary controls ($T_E$, $M_E$).} Radius-matched $T_E$ fixes $A$'s orthogonal radius while leaving $P_t w_j$ scaled (App.~\ref{app:geometry}), retaining far fewer Native TPs ($2{,}113$ vs.\ $2{,}236$ DOTA; $14{,}333$ vs.\ $14{,}869$ DIOR-R). Historical-mean $M_E$ applies a constant FPN-level shift: it drops TrueBG@0.30 to $0.50$/$0.16$ and keeps $2{,}252/2{,}252$ and $14{,}898/14{,}900$ \meth{Static} Native TPs, but lowers Proxy AP50 ($62.509$ vs.\ $68.204$ DOTA; $59.844$ vs.\ $63.249$ DIOR-R; DOTA $A{-}M_E$ $R@1$ $+3.13$~pp $[-0.095, {+}6.106]$; under $q{=}30$: $-5.91$/$-3.40$ Proxy AP50, App.~\ref{app:capacity}).

\subsection{Budget-Dependent Trade-Offs and Frozen Calibration}
\label{sec:budget}

\begin{figure*}[t]
  \centering
  \includegraphics[width=\textwidth]{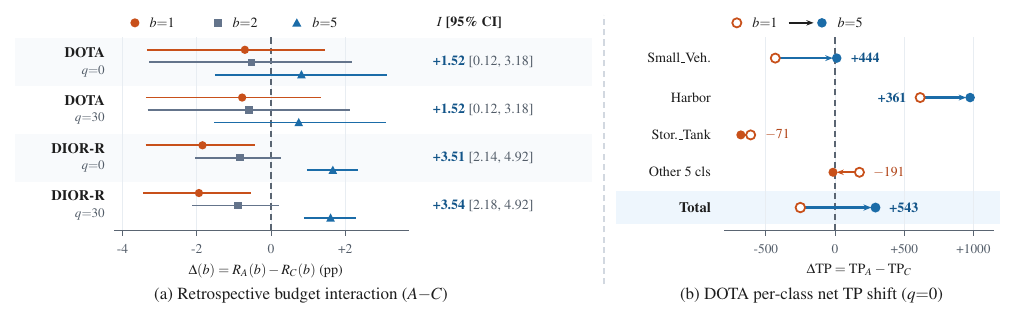}
  \vskip -0.05in
  \caption{\emph{(a)~Retrospective Proxy budget interaction} $\Delta(b){=}R_A(b){-}R_C(b)$ at $b\!\in\!\{1,2,5\}$ FP/unit ($95\%$ scene-paired bootstrap CIs, $2{,}000$ draws, conditional on \texttt{s42}); $q{=}30$ leaves $I{=}\Delta(5){-}\Delta(1)$ virtually unchanged ($J{=}I(30){-}I(0)$: $+0.000$ $[-0.018, {+}0.024]$ DOTA, $+0.033$ $[-0.019, {+}0.080]$~pp DIOR-R; $B{-}D$ $q{=}0$: $I{=}{+}2.04$ / $+4.05$~pp). \emph{(b)~DOTA per-class net TP shift} ($A{-}C$, $q{=}0$, $b{=}1\!\to\!5$): \cls{Small\_Vehicle} ($-432\!\to\!{+}12$, $+444$), \cls{Harbor} ($+615\!\to\!{+}976$, $+361$), \cls{Storage\_Tank} ($-610\!\to\!{-}681$, $-71$), and other $5$ classes ($+176\!\to\!{-}15$, $-191$) reconcile to $+543$~TP ($-251\!\to\!{+}292$, $+1.523$~pp over $35{,}653$ Proxy GTs).}
  \label{fig:budget}
\end{figure*}

\begin{table*}[t]
  \caption{Strict frozen-threshold calibration (calibration-only; \texttt{s42} $30\%{\to}70\%$; integer compliance $\text{FP}\!\le\!b\cdot N_{\text{dep}}$ marked \passmk/\failmk; DOTA per patch / $321$-scene bootstrap, DIOR-R per image). Joint pass checks the cap without equalizing realized FP.}
  \label{tab:frozen}
  \vskip 0.04in
  \centering
  \resizebox{\textwidth}{!}{%
  \setlength{\tabcolsep}{3.4pt}
  \begin{scriptsize}
  \begin{tabular}{llcrrrrrrr}
    \toprule
    Dataset & Policy ($q$) & $b$ & \meth{Static} FP / Rec\% & $A$ (\meth{Exact}) FP / Rec\% & $C$ (Rel.) FP / Rec\% & $A{-}C$ $\Delta$Rec [95\% CI] & $A$ \& $C$ Pass? \\
    \midrule
    \multirow{5}{*}{\textbf{DOTA-v1.0} ($N_{\text{dep}}{=}3{,}875$)} & $K3$ ($q{=}0$) & 1 & 1.124 \failmk\ / 63.05 & 2.201 \failmk\ / 66.38 & 2.503 \failmk\ / 67.57 & $-1.20$ [$-4.14, +1.28$] & No (fail) \\
    & $K1_{0.5}$ ($q{=}0$) & 1 & 0.320 \passmk\ / 52.96 & 0.433 \passmk\ / 55.93 & 0.603 \passmk\ / 58.14 & $-2.21$ [$-4.55, -0.51$] & \textbf{Yes} \\
    & $K1_{0.5}$ ($q{=}0$) & 5 & 2.296 \passmk\ / 69.65 & 3.884 \passmk\ / 70.58 & 4.495 \passmk\ / 71.43 & $-0.85$ [$-3.35, +1.31$] & \textbf{Yes} \\
    & $K1_{0.8}$ ($q{=}30$) & 1 & 0.563 \passmk\ / 56.65 & 0.916 \passmk\ / 59.50 & 1.232 \failmk\ / 61.80 & $-2.30$ [$-4.87, -0.34$] & No ($A$ only) \\
    & $K1_{0.8}$ ($q{=}30$) & 5 & 5.325 \failmk\ / 76.41 & 6.393 \failmk\ / 76.45 & 7.060 \failmk\ / 76.60 & $-0.15$ [$-2.10, +1.64$] & No (fail) \\
    \midrule
    \multirow{5}{*}{\textbf{DIOR-R} ($N_{\text{dep}}{=}8{,}217$)} & $K3$ ($q{=}0$) & 1 & 1.017 \failmk\ / 61.57 & 1.034 \failmk\ / 71.73 & 0.978 \passmk\ / 72.53 & $-0.80$ [$-2.43, +0.73$] & No ($C$ only) \\
    & $K1_{0.5}$ ($q{=}0$) & 1 & 0.502 \passmk\ / 51.63 & 0.558 \passmk\ / 62.28 & 0.605 \passmk\ / 64.87 & $-2.59$ [$-4.06, -1.15$] & \textbf{Yes} \\
    & $K1_{0.5}$ ($q{=}0$) & 5 & 2.363 \passmk\ / 66.76 & 2.779 \passmk\ / 78.72 & 2.799 \passmk\ / 78.61 & $+0.11$ [$-0.95, +1.13$] & \textbf{Yes} \\
    & $K1_{0.8}$ ($q{=}30$) & 1 & 0.772 \passmk\ / 56.84 & 0.857 \passmk\ / 67.41 & 0.942 \passmk\ / 70.41 & $-3.00$ [$-4.65, -1.37$] & \textbf{Yes} \\
    & $K1_{0.8}$ ($q{=}30$) & 5 & 3.885 \passmk\ / 70.11 & 4.349 \passmk\ / 82.21 & 4.456 \passmk\ / 80.99 & \textbf{$+1.22$ [$+0.43, +1.95$]} & \textbf{Yes} \\
    \bottomrule
  \end{tabular}
  \end{scriptsize}%
  }
\end{table*}

\textbf{Budget-dependent relative recall ($I$) persists under $q{=}30$.} Under retrospective sweeps (\cref{fig:budget}), $A$ gains relative to $C$ as $b$ relaxes at $q{=}0$: DOTA rises from $-0.704$ ($b{=}1$) and $-0.519$ ($b{=}2$) to $+0.819$~pp ($b{=}5$), giving \textbf{$I{=}{+}1.523$ $[{+}0.116, {+}3.183]$~pp}; on DIOR-R (protocol frozen prior to evaluating the $8{,}217$-image split), $\Delta(b)$ rises from $-1.846$ $[-3.377, -0.434]$ ($b{=}1$) and $-0.837$ ($b{=}2$) to $+1.664$ $[{+}0.965, {+}2.344]$ ($b{=}5$), giving \textbf{$I{=}{+}3.511$ $[{+}2.138, {+}4.923]$~pp}. Both endpoint $95\%$ CIs exclude zero \emph{only on DIOR-R} (DOTA straddles zero), and $B{-}D$ replicates ($I{=}{+}2.042$ DOTA, $+4.047$~pp DIOR-R). Reserving $q{=}30$ leaves $I$ nearly unchanged ($I(30){=}{+}1.523$ / $+3.544$~pp; reserve shift $J{=}I(30){-}I(0)$: $0.000$ $[-0.018, {+}0.024]$ and $+0.033$ $[-0.019, {+}0.080]$~pp). Against \meth{Static}, $A(0)$ trails on DOTA $R@1$/$R@5$ ($60.12\%$/$73.46\%$ vs.\ $61.77\%$/$76.57\%$) but leads on DIOR-R ($69.21\%$/$83.27\%$ vs.\ $59.67\%$/$72.10\%$).

\textbf{Per-class mechanism on DOTA: \cls{Small\_Vehicle} vs.\ \cls{Harbor}.} Four-tier per-GT attribution on DOTA (\cref{fig:budget}b, App.~\ref{app:attribution}) reconciles the $+543$~TP overall swing ($-251\!\to\!{+}292$) across all $8$ Proxy classes. On \cls{Small\_Vehicle} ($A{-}C$, retrospective $b{=}1$), $A$ nets \textbf{$-432$~TP} ($454$ lost, $22$ gained) despite $96.87\%$--$98.80\%$ coverage/strict matching ($A$ leads $C$ by $+6$ GTs), so below-threshold lag accounts for the deficit (\textbf{$82.2\%$, $355/432$ in $16$--$32$~px}; visual example in \cref{fig:app_gallery}d). By $b{=}5$, \cls{Small\_Vehicle} swings $+444$ to \textbf{$+12$~TP} ($16$--$32$~px still nets $-10$~TP). Within-class fixed-FP checks confirm top-rank compression at $b{=}1$ ($14.23\%$ vs.\ $20.22\%$, gone by $b{=}5$: $57.38\%$ vs.\ $57.07\%$). Conversely, \cls{Harbor} flips sign between within-class fixed FP ($20.75\%$ $A$ vs.\ $26.33\%$ $C$) and global $b{=}1$ ($+615$~TP, rising to $+976$~TP at $b{=}5$, $+361$ swing), confirming cross-class global budget protection, while \cls{Storage\_Tank} ($-71$) and the other $5$ classes ($-191$) partially offset the swing.

\textbf{Strict frozen-threshold deployment is conditional.} Under calibration-only frozen deployment, \cref{tab:frozen} evaluates strict integer compliance ($\text{FP}\!\le\!b\cdot N_{\text{dep}}$) across $K3$, $K1_{0.5}$, and $K1_{0.8}$ (full $K0$--$K5$ replay in Appendix~\ref{app:calibration}). Under $K3$ ($q{=}0, b{=}1$), both arms fail on DOTA and only $C$ passes on DIOR-R ($A$ vs.\ $D$ fails both on both streams). Conservative $K1_{0.5}$ ($q{=}0$) passes on both datasets, where $A$ lowers realized FP yet trails $C$ at $b{=}1$ ($-2.21$ and $-2.59$~pp) and reaches $-0.85$ and $+0.11$~pp at $b{=}5$. Under DIOR-R $K1_{0.8}$ ($q{=}30$), all four corners pass strictly: $A{-}C$ shifts from \textbf{$-3.004$ $[-4.646, -1.365]$~pp} at $b{=}1$ to \textbf{$+1.219$ $[{+}0.434, {+}1.946]$~pp} at $b{=}5$ ($q{=}0$: $+1.286$~pp). The same $K1_{0.8}$ policy fails $4$-corner compliance on DOTA. Under fixed-member arrival reordering (\texttt{order100}; Appendix~\ref{app:calibration}), retrospective $I$ stays positive on both streams ($\approx{+}1.91$~pp $[0.34, 3.85]$ DOTA; $\approx{+}3.18$~pp $[1.87, 4.61]$ DIOR-R), and DIOR-R $K1_{0.8}$ ($q{=}0$) again passes strictly across $b\!\in\!\{1,2,5\}$ ($-2.47$ to $+1.42$~pp) whereas DOTA has zero compliant cells across the four tested frozen policies. Across multi-seed replay (Appendix~\ref{app:calibration}), all $192$ Platt-scaling \citep{platt1999probabilistic} ($K4$) fits converge during calibration, yet frozen \meth{Orth+Platt} on DOTA \texttt{s100} still overshoots to $5.99$~FP/patch at $b{=}1$.

\subsection{Vocabulary Generalization and Cross-Detector Scope}
\label{sec:gen}

\begin{table*}[t]
  \caption{Four-vocabulary generalization on \texttt{s42} full streams (DOTA $5{,}297$ patches, DIOR-R $11{,}738$ imgs; Proxy/Native AP50, TrueBG@0.30, and leave-top-class-out LOO deltas). $V0$: proxies; $V1$: true names; $V2$: independent alternatives; $V3$: single-class swap. Differences and ratios are computed from unrounded values.}
  \label{tab:vocab}
  \vskip 0.04in
  \centering
  \resizebox{\textwidth}{!}{%
  \setlength{\tabcolsep}{3.5pt}
  \begin{scriptsize}
  \begin{tabular}{llrrrrrrrr}
    \toprule
    Dataset & Vocab & \meth{Static} P / N & \meth{TDA} P / N & \meth{Orth} P / N (BG) & \textbf{\meth{Exact}} P / N (BG) & \meth{Ex$-$Orth} P / N & \meth{Ex$-$TDA} P (LOO) \\
    \midrule
    \multirow{4}{*}{\textbf{DOTA} (\texttt{s42} full)} & $V0$ (proxy) & 62.41 / 69.57 & 67.77 / 69.50 & 65.82 / 66.93 (123.4) & 66.46 / 69.39 (21.8) & $+0.64$ / $+2.46$ & $-1.31$ ($-3.08$) \\
    & $V1$ (true) & \textbf{79.81} / 69.87 & 78.86 / 69.83 & 75.04 / 66.19 (178.1) & 77.32 / 69.63 (24.9) & $+2.28$ / $+3.44$ & $-1.54$ ($-1.78$) \\
    & $V2$ (alt.) & 43.43 / 70.00 & 46.98 / 70.00 & 48.24 / 69.78 (70.9) & \textbf{50.31} / \textbf{70.03} (4.7) & $+2.07$ / $+0.25$ & $+3.33$ ($+1.29$) \\
    & $V3$ (1-cls) & 65.57 / 69.05 & \textbf{69.64} / 69.02 & 64.24 / 66.02 (129.5) & 68.62 / 68.88 (22.6) & $+4.38$ / $+2.86$ & $-1.02$ ($-3.05$) \\
    \midrule
    \multirow{4}{*}{\textbf{DIOR-R} (\texttt{s42} full)} & $V0$ (proxy) & 56.17 / 77.47 & 58.63 / 77.47 & 62.62 / 76.46 (71.0) & \textbf{62.88} / 77.39 (3.9) & $+0.26$ / $+0.93$ & $+4.25$ ($+0.00$) \\
    & $V1$ (true) & \textbf{74.69} / 77.70 & 74.28 / 77.66 & 70.29 / 75.47 (121.7) & 73.14 / 77.52 (7.2) & $+2.85$ / $+2.05$ & $-1.14$ ($-1.35$) \\
    & $V2$ (alt.) & 38.35 / 77.34 & 38.07 / 77.34 & 37.63 / 74.33 (130.0) & \textbf{38.98} / 77.27 (7.5) & $+1.35$ / $+2.94$ & $+0.91$ ($+0.56$) \\
    & $V3$ (1-cls) & 63.56 / 77.45 & \textbf{63.99} / 77.45 & 62.52 / 76.19 (84.7) & 63.64 / 77.37 (5.1) & $+1.12$ / $+1.18$ & $-0.35$ ($-0.75$) \\
    \bottomrule
  \end{tabular}
  \end{scriptsize}%
  }
\end{table*}

\textbf{Vocabulary generalization ($V0$--$V3$).} \cref{tab:vocab} tests four query vocabularies on identical \texttt{s42} streams. Across $8/8$ conditions, \meth{Exact} beats \meth{Orth} on both Proxy and Native AP50 while cutting TrueBG@0.30 by $5.7$--$18.1\times$. Even under zero-mismatch true names ($V1$), \meth{Orth} drops Native AP50 by $3.68$~pp on DOTA and $2.23$~pp on DIOR-R, confirming interference is not an artifact of Proxy naming. Versus \meth{Static} and \meth{TDA-adapted}, outcomes depend on mismatch: \meth{Static} leads $V1$ Proxy AP50 on both streams; DIOR-R $V0$'s $+4.25$ lead over \meth{TDA-adapted} drops to $+0.00$ without \cls{Storage\_Tank} ($-0.35$ on $V3$); on independent alternatives ($V2$, zero shared keys or prototype rows with $V0$), \meth{Exact} leads both datasets even after dropping the top class (LOO $+1.29$ DOTA, $+0.56$ DIOR-R). On DOTA $V2$ frozen $K0, b{=}1$, all four methods pass strictly (\meth{Static} $0.783$/$35.95\%$, \meth{TDA} $0.753$/$36.32\%$, \meth{Orth} $0.994$/$44.59\%$, \meth{Exact} \textbf{$0.914$/$46.25\%$}), with \meth{Exact} highest.

\textbf{Cross-detector transfer and LVIS boundary.} Prospective window-ahead audits on \meth{OpenRSD} and frozen \meth{OWLv2} \citep[App.~\ref{app:vocab_arch}]{minderer2023owlv2} show the closed-form parallel term predicts logit-difference magnitude (\meth{Orth}$-$\meth{Exact}) with Pearson $r{=}0.883$--$0.990$ and MAE $0.019$--$0.178$ (a fixed detector sign already matches sign). Excluding the first scorable post-warmup window (Geo vs.\ Lag), the formula has higher MAE on \meth{OpenRSD} ($0.136$ vs.\ $0.105$ DOTA; $0.120$ vs.\ $0.095$ DIOR-R) yet higher $r$ ($0.956$ vs.\ $0.921$; $0.874$ vs.\ $0.665$), and wins both on \meth{OWLv2} ($0.048$ vs.\ $0.070$, $r{=}0.902$ vs.\ $0.814$ DOTA; $0.019$ vs.\ $0.045$, $r{=}0.990$ vs.\ $0.960$ DIOR-R). On \meth{OWLv2} ($\hat{s}_j{>}0$, score-level only), \meth{Exact~r16} lifts aerial HBB AP50 over \meth{Static} ($+3.34$/$+3.73$) with higher TrueBG@0.10 than \meth{Orth~r16}, while the $4{,}809$-image LVIS v1 val $\cap$ COCO \texttt{val2017} subset ($1{,}203$ classes) \citep{lin2014coco,gupta2019lvis} stays below \meth{Static} even with \meth{OpenRSD}-style gating ($44.18$ vs.\ $48.68$ AP; App.~\ref{app:vocab_arch}).

\section{When Does Projection Preservation Help?}
\label{sec:when}

Across observed regimes, selecting among no adaptation, slot reservation, and projection locking follows three checks:

\textbf{(1) Check whether adaptation beats \meth{Static}.} \meth{Static} leads Proxy AP50 or AP when queries match class names ($V1$, \cref{tab:vocab}) or on in-domain long-tail streams (LVIS).

\textbf{(2) Localize where unchanged classes lose coverage.} Separate Stage-2 crowding from Stage-1 loss. Where Stage-2 dominates (DOTA: $q{=}30$ recovers $104/113$ of $S$, Native AP50 gap $+0.014$), slot reservation fixes most Native loss cheaply. Where Stage-1 pruning dominates (DIOR-R: $82/83$ residual misses w/o ext.\ cap), raising per-level capacity alone ($E_1$) recovers $77/82$ and joint expansion ($E_3$) recovers $80/82$, but increases $C$'s cap-removed TrueBG@0.05 $1.78\times$ ($445.9\!\to\!793.9$/img, $+144.9$~ms/img decoding); at $E_3$, $C$ still emits $17.1\times$ as many background detections as $A$ ($+302.7$~ms/img). Projection locking (\meth{Exact}) is preferable when preventing drift before Stage~1, keeping downstream TrueBG@0.30 low ($54$--$87$ lower under $q{=}30$), or preserving \cls{Harbor}-like cross-class threshold protection matters.

\textbf{(3) Verify frozen thresholds on held-out scenes.} Retrospective interactions ($I$) need not transfer to frozen thresholds: all four methods pass $K0$ on DOTA $V2$ (\meth{Exact} highest), whereas $V0$ requires conservative policies ($K1_{0.5}$/$K1_{0.8}$). Even under strict compliance, relaxed budgets do not universally favor \meth{Exact} (DIOR-R $K1_{0.8}$, $q{=}30, b{=}5$: $+1.219$~pp; DOTA $K1_{0.8}$ overshoots, and compliant DOTA $K1_{0.5}$, $q{=}0, b{=}5$ stays $-0.85$~pp $[-3.35, {+}1.31]$).

\textbf{Limitations.} (i) We tested two arrival orders with fixed split membership; the capacity intervention covered the original DIOR-R order and one fixed-direction contrast ($A{-}C$), and bootstrap CIs condition on realized histories (pointwise uncorrected). (ii) $B$/$T_E$/$M_O$ lack \texttt{relaxed\_ext} caches; \meth{OWLv2} evidence is score-level only. (iii) Our leak-free harness runs \texttt{bbox\_head} twice per frame ($3.31\times$ \meth{Static} for vectorized \meth{Exact~r8}, $2.23\times$ \meth{TDA-adapted}, $3.96\times$ unvectorized \meth{Orth~r8}; App.~\ref{app:repro}).

\section{Conclusion}
\label{sec:conclusion}

Online template updates in frozen streaming detectors suppress untouched classes via signed background-projection drift and two-stage shared filtering. Reserving $30$ of $300$ slots recovers $92.0\%$ ($104/113$) of affected DOTA-v1.0 Native targets and $66.0\%$ ($173/262$) on DIOR-R. Without the external cap, $83$ DIOR-R targets remain unrecovered ($82$ at per-level top-$K_\ell$); raising per-level capacity alone recovers $77/82$ ($0/82$ for the internal post-NMS cap; $80/82$ jointly). Expanding candidate capacity recovers most Stage-1 misses at the cost of increased background detections at the $0.05$ score threshold and extra decoding time. Separately, under a fixed $300$-box cap, reserving $30$ Native slots leaves the retrospective Proxy budget interaction nearly unchanged. Jointly accounting for update geometry, multi-stage allocation, and independent frozen calibration provides a concrete basis for controlling cross-class interference.

\clearpage
\section*{AI Disclosure Statement}
Generative AI tools were used in a limited assistive capacity for language polishing, figure formatting and polishing, and literature organization. All outputs were reviewed and verified by the authors, who take full responsibility for the content, analyses, citations, and conclusions of this manuscript.

\section*{Impact Statement}

This paper analyzes cross-class interference, background false-positive drift, and frozen-threshold reliability in streaming open-vocabulary aerial detectors. Clarifying when online adaptation suppresses untouched target categories or violates false-positive budgets can help practitioners prevent silent missed detections and false-alarm floods in civil Earth observation workflows such as environmental monitoring, disaster assessment, maritime traffic tracking, and infrastructure inspection. Like all remote-sensing detection research, automated aerial detection methods carry dual-use risks in surveillance or defense contexts. Our work is strictly methodological and diagnostic on public academic benchmarks (DOTA-v1.0, DIOR-R, LVIS/COCO); we explicitly document failure modes, strict-budget non-compliance, and conditions where \meth{Static} outperforms online adaptation rather than promoting autonomous deployment.

\bibliography{references}
\bibliographystyle{icml2027}

\newpage
\appendix
\onecolumn
\numberwithin{table}{section}
\numberwithin{figure}{section}
\renewcommand{\topfraction}{0.92}
\renewcommand{\bottomfraction}{0.85}
\renewcommand{\textfraction}{0.06}
\renewcommand{\floatpagefraction}{0.85}

\section*{Appendix Roadmap}
\begin{center}
\renewcommand{\arraystretch}{1.12}
\begin{footnotesize}
\begin{tabular}{@{}lp{13.4cm}@{}}
  \toprule
  \textbf{Section} & \textbf{Contents} \\
  \midrule
  \textbf{Appendix~\ref{app:protocol}} & Protocol, head filtering limits, vocabularies ($V0$--$V3$), and evaluation-split / upstream provenance checks \\
  \textbf{Appendix~\ref{app:geometry}} & Proofs, $\gamma$ distribution, $8$-arm definitions, and offline projection-scaling / rank controls \\
  \textbf{Appendix~\ref{app:baselines}} & Baselines (\meth{TDA}, \meth{BCA+}, \meth{SOBA}), per-class breakdowns, Ex-\cls{Storage\_Tank}, and view-budget ablations \\
  \textbf{Appendix~\ref{app:attribution}} & Per-GT Native/Proxy attribution, DOTA scene sensitivity, and fixed-member \texttt{order100} Native replication \\
  \textbf{Appendix~\ref{app:capacity}} & Full $46$-row capacity reservation tables, DIOR-R Stage-1 $2{\times}2$ intervention ($E_0$--$E_3$), and qualitative case gallery (\cref{fig:app_gallery}) \\
  \textbf{Appendix~\ref{app:calibration}} & Bootstrap protocol, $K0$--$K5$ calibration replay, multi-seed $K0$ tables, and \texttt{order100} budget replication \\
  \textbf{Appendix~\ref{app:vocab_arch}} & Full $8$-condition vocabulary frozen audit, cross-detector drift scatter (\cref{fig:app_exp63_scatter}), and \meth{OWLv2}/LVIS/\meth{RemoteCLIP} \\
  \textbf{Appendix~\ref{app:repro}} & Compute environment, same-GPU latency decomposition, reproducibility summary, and licenses \\
  \bottomrule
\end{tabular}
\end{footnotesize}
\end{center}
\vspace{4pt}

\section{Experimental Protocols, Vocabularies, and Metric Definitions}
\label{app:protocol}

\subsection{Detector Configuration, Stage Capacities, and Deterministic Parity}
\label{app:head_cfg}
All oriented aerial evaluations use frozen \meth{OpenRSD~A12} \citep[\texttt{epoch\_24.pth}, $896{\times}896$ letterboxed input, $10$ templates/class, post-projection embedding dimension $d{=}256$, three-layer two-way cross-attention head over FPN strides $\{8,16,32\}$]{huang2025openrsd}. Because \meth{OpenRSD}'s fusion head permutes class slots via NumPy RNG inside \texttt{forward}, we fix \texttt{np.random.seed(2026)} per forward pass (restoring global RNG state afterward), yielding bit-exact parity across scripts ($\max|\Delta\text{box}|=0.0$, $\max|\Delta\text{score}|=0.0$ across $20/20$ verified images). This class-slot seed (\texttt{2026}) is distinct from the scene-grouped stream-ordering seeds (\texttt{s42}, \texttt{s100}, \texttt{s2026}).

\textbf{Exact two-stage filtering parameters (\texttt{head.test\_cfg}).} Across all \meth{OpenRSD} streams:
\begin{enumerate}\setlength{\itemsep}{2pt}
  \item \textbf{Stage~1 (per-level top-$K_\ell$):} At each FPN stride $\{8,16,32\}$, pair-level \texttt{filter\_scores\_and\_topk} filters dense scores $>0.05$ and retains at most $K_\ell = \texttt{nms\_pre} = 2{,}000$ class--location candidates jointly across all Proxy and Native classes.
  \item \textbf{Internal NMS and cap:} Concatenated multi-level candidates undergo class-wise internal rotated NMS (\texttt{batched\_nms} with class labels and \texttt{nms\_rotated}, $\text{IoU}=0.10$) and an internal cap of \texttt{max\_per\_img} $=2{,}000$ boxes.
  \item \textbf{External NMS and Stage~2 (final top-$300$ cap):} Post-head outputs undergo external per-class rotated NMS ($\text{IoU}=0.30$, score floor $0.05$) and are truncated jointly across all classes to at most $K_{\text{out}}=300$ detections per image or tiled patch. The cap-removal diagnostic (\texttt{relaxed\_ext}) removes only the external $K_{\text{out}}=300$ truncation while preserving Stage~1 (\texttt{nms\_pre} $=2{,}000$), internal NMS/cap ($2{,}000$), and external rotated NMS ($\text{IoU}=0.30$).
\end{enumerate}

\subsection{Dataset Denominators, Stream Orders, and Empty Patches}
\label{app:streams}
\begin{itemize}\setlength{\itemsep}{2pt}
  \item \textbf{DOTA-v1.0} \citep{xia2018dota}: Full single-scale validation split has $5{,}297$ tiled patches from $458$ original scenes, of which $2{,}231$ patches ($42.1\%$) contain zero annotated objects ($8$ Proxy classes with $52{,}288$ Proxy GT or $47{,}548$ Ex-\cls{Storage\_Tank}, and $7$ Native classes with $3{,}516$ Native GT). Full-stream benchmarks (\cref{tab:baselines,tab:vocab}) and scene-grouped deployment audits (\cref{tab:native,tab:frozen}) retain all empty patches. FP counts are normalized per patch, and paired bootstrap resampling clusters by original scene. Diagnostic $500$- and $200$-image DOTA subsets (Appendices~\ref{app:geometry}, \ref{app:baselines}, \ref{app:vocab_arch}) evaluate non-empty patches only (noted in each table caption).
  \item \textbf{DIOR-R} \citep{cheng2022anchor}: Full test set has $11{,}738$ images ($9$ Proxy classes with $100{,}139$ Proxy GT or $76{,}778$ Ex-\cls{Storage\_Tank}, and $11$ Native classes). Scene-grouped \texttt{s42} splits all $11{,}738$ images causally into $3{,}521$ calibration and $8{,}217$ deployment images ($16{,}900$ Native GT and $69{,}648$ Proxy GT in the deployment segment). Supplementary multi-seed splits \texttt{s100} and \texttt{s2026} evaluate $3{,}000$-image streams ($900 \to 2{,}100$, Appendix~\ref{app:calibration}). Both FP normalization and paired bootstrap resampling are per image.
\end{itemize}

\textbf{Evaluation-split zero-overlap verification and upstream training provenance.} Using \texttt{check\_split\_ids.py}, we verified zero image overlap and zero parent-scene overlap across \texttt{cal\_fit}, \texttt{cal\_thr}, and \texttt{dep} for both \texttt{s42} and fixed-member \texttt{order100} (DOTA-v1.0: $688$/$734$/$3{,}875$ patches across $68$/$69$/$321$ scenes; DIOR-R: $1{,}760$/$1{,}761$/$8{,}217$ images), with identical \texttt{member\_sha256} and distinct \texttt{order\_sha256} between \texttt{s42} and \texttt{order100}. Separately, for upstream \meth{OpenRSD~A12} pretraining, the detector training configuration (\texttt{A12\_flex\_rtm\_v3\_1\_self\_training\_Labelver5.py}) declares \texttt{DOTA2\_1024\_500/train} and \texttt{DIOR\_R\_dota/train\_val} alongside auxiliary federated and self-training sources, distinct by split name from our DOTA-v1.0 validation and DIOR-R test evaluations; however, complete upstream federated and self-training pseudo-label image ID manifests are not locally available, so per-image upstream pretraining overlap cannot be verified independently.

\subsection{Complete Query Vocabularies ($V0$--$V3$)}
\label{app:vocabs}
\cref{tab:app_vocabs} lists the exact Proxy query mappings for $V0$ (primary semantic-neighbor proxies drawn from FAIR1M, xView, and FMoW support banks), $V1$ (true class names, zero mismatch), $V2$ (pre-locked independent alternative phrases from FAIR1M, xView, FMoW, HRSC2016, and ShipRSImageNet verified by unit test to have zero shared query keys and zero identical template embedding rows with $V0$), and $V3$ (single-class swap reverting only one designated Proxy class---\cls{Storage\_Tank} on DIOR-R, \cls{Small\_Vehicle} on DOTA---from $V0$ back to its true class name while keeping all remaining Proxy classes on $V0$, isolating single-class sensitivity). Remaining classes ($11$ DIOR-R: \cls{Baseball\_Field}, \cls{Basketball\_Court}, \cls{Dam}, \cls{Expressway\_Service\_Area}, \cls{Expressway\_Toll\_Station}, \cls{Golf\_Field}, \cls{Ground\_Track\_Field}, \cls{Harbor}, \cls{Tennis\_Court}, \cls{Trainstation}, \cls{Windmill}; $7$ DOTA: \cls{Baseball\_Field}, \cls{Basketball\_Court}, \cls{Helicopter}, \cls{Roundabout}, \cls{Soccer\_Ball\_Field}, \cls{Swimming\_Pool}, \cls{Tennis\_Court}) remain frozen Native templates throughout.

\begin{table}[ht]
  \caption{Complete Proxy vocabulary mappings ($V0$ primary proxies and $V2$ pre-locked independent alternatives with zero shared query keys and zero identical prototype rows vs.\ $V0$). $V1$ uses true target class names; $V3$ swaps one target class (\cls{Storage\_Tank} on DIOR-R, \cls{Small\_Vehicle} on DOTA).}
  \label{tab:app_vocabs}
  \vskip 0.04in
  \centering
  \resizebox{\linewidth}{!}{%
  \begin{scriptsize}
  \begin{tabular}{llll@{\hspace{1.8em}}llll}
    \toprule
    Dataset & Proxy Class & $V0$ Query & $V2$ Alternative (Source Bank) & Dataset & Proxy Class & $V0$ Query & $V2$ Alternative (Source Bank) \\
    \midrule
    DIOR-R & \cls{Airplane} & \texttt{Fixed\_Wing\_Aircraft} & \texttt{Passenger\_Or\_Cargo\_Plane} (xView) & DOTA & \cls{Bridge} & \texttt{Road\_Bridge} & \texttt{Railway\_Bridge} (FMoW) \\
    DIOR-R & \cls{Airport} & \texttt{Runway} & \texttt{Airport\_Terminal} (FMoW) & DOTA & \cls{Ground\_Track\_Field} & \texttt{Recreational\_Facility} & \texttt{Race\_Track} (FMoW) \\
    DIOR-R & \cls{Bridge} & \texttt{Road\_Bridge} & \texttt{Railway\_Bridge} (FMoW) & DOTA & \cls{Harbor} & \texttt{Port} & \texttt{Dock} (ShipRSImageNet) \\
    DIOR-R & \cls{Chimney} & \texttt{Smokestack} & \texttt{Tower} (xView) & DOTA & \cls{Large\_Vehicle} & \texttt{Cargo\_Truck} & \texttt{Haul\_Truck} (xView) \\
    DIOR-R & \cls{Overpass} & \texttt{Interchange} & \texttt{Intersection} (FAIR1M) & DOTA & \cls{Plane} & \texttt{Fixed\_Wing\_Aircraft} & \texttt{Passenger\_Or\_Cargo\_Plane} (xView) \\
    DIOR-R & \cls{Ship} & \texttt{Maritime\_Vessel} & \texttt{Merchant\_Ship} (HRSC2016) & DOTA & \cls{Ship} & \texttt{Maritime\_Vessel} & \texttt{Merchant\_Ship} (HRSC2016) \\
    DIOR-R & \cls{Stadium} & \texttt{Recreational\_Facility} & \texttt{Football\_Field} (FAIR1M) & DOTA & \cls{Small\_Vehicle} & \texttt{Passenger\_Vehicle} & \texttt{Passenger\_Car} (xView) \\
    DIOR-R & \cls{Storage\_Tank} & \texttt{Oil\_Or\_Gas\_Facility} & \texttt{Factory\_Or\_Powerplant} (FMoW) & DOTA & \cls{Storage\_Tank} & \texttt{Oil\_Or\_Gas\_Facility} & \texttt{Factory\_Or\_Powerplant} (FMoW) \\
    DIOR-R & \cls{Vehicle} & \texttt{Passenger\_Vehicle} & \texttt{Other\_Vehicle} (FAIR1M) & & & & \\
    \bottomrule
  \end{tabular}
  \end{scriptsize}%
  }
\end{table}

\subsection{Online Subspace Estimation, \meth{CoCal} Mining, and Calibration Policies}
\label{app:online_eqs}
\textbf{Online subspace and prototype gating (\meth{OpenRSD}).} After scoring $I_t$ with $U_t$ and buffers from $\{I_1,\dots,I_{t-1}\}$, we sample $64$ spatial locations per FPN level ($192$/img, deterministic seed \texttt{10000+img\_idx}), update $S_t{=}S_{t-1}{+}X_t^\top X_t$, and extract top-$k$ eigenvectors $U_{t+1}$ ($k{=}8$, active once $N_t{\ge}512$, refreshed on buffer update or every $10$ frames). When \meth{CoCal} is enabled, static detections with $s_0{\ge}0.25$ trigger one $90^\circ$ clockwise pass iff any candidate Proxy class has $<n_{\max}{=}15$ entries or $\sqrt{s_0}>s_{\text{comb}}^{(n_{\max})}$. Inverse-rotated boxes matching at $s_{90}{\ge}0.15$ and rotated $\text{IoU}{\ge}0.50$ enter the class priority buffer ranked by $s_{\text{comb}}{=}\sqrt{s_0 s_{90}}\cdot\text{IoU}$. When a class buffer holds $n_c{\ge}n_{\min}$ ($n_{\min}{=}4$) features, each feature is projected onto $\im(Q_t)$ and normalized before average-normalizing to form $\hat{v}_{t,c,\perp}$. Let $\bar{\rho}_c$ be the mean cosine similarity of the projected unit features to $\hat{v}_{t,c,\perp}$. The blending strength is
\begin{equation}
  \alpha_{t,c} = \alpha_{\max}\min\!\Big(1,\frac{n_c{-}n_{\min}{+}1}{n_{\max}{-}n_{\min}{+}1}\Big)\clip\!\Big(\frac{\bar{\rho}_c{-}\tau_{\text{coh}}}{1{-}\tau_{\text{coh}}},0,1\Big),
  \label{eq:app_gate}
\end{equation}
with $\alpha_{\max}{=}0.60$, $\tau_{\text{coh}}{=}0.40$, and $n_{\max}{=}15$. In the single-view \meth{1$\times$ SV} control (\cref{tab:baselines}), $0$ rotated passes are executed and static candidates enter the buffer directly at $s_0{\ge}0.45$ (matching \meth{TDA-adapted}).

\textbf{Metrics and calibration policies ($K0$--$K5$).}
\begin{itemize}\setlength{\itemsep}{2pt}
  \item \textbf{TrueBG@$\tau$:} Proxy-class detections with score $\ge\tau$ and max rotated IoU $<0.10$ against \emph{all} GT boxes (Proxy and Native), divided by total images/patches ($\tau{=}0.30$ on \meth{OpenRSD}, $\tau{=}0.10$ on \meth{OWLv2}). Cross-detector prospective window audits (Appendix~\ref{app:vocab_arch}) separately use axis-aligned HBBs, max IoU $<0.05$, and common threshold $0.10$.
  \item \textbf{Retrospective budget sweeps (deployment-labeled retrospective sweep):} Sort all Proxy-class deployment detections descending by score, group exact tied scores atomically, and select the largest prefix satisfying integer $\text{FP}\le b\cdot N_{\text{dep}}$ (zero-prefix fallback if even the top score group exceeds the cap).
  \item \textbf{Calibration policies.} $K0$ fits a global threshold $\tau$ on all calibration scenes at budget $b$. $K1_\beta$ targets $\beta b$ for $\beta\in\{0.5,0.8\}$. $K2$ fits $\tau$ on raw scores from the second half of calibration scenes. $K3$ searches classwise logit offsets in $\{0,0.5\}$ on the first half to maximize true positives under budget $b$ and fits $\tau$ on the second. $K4$ applies regularized Platt scaling \citep{platt1999probabilistic,guo2017calibration}, fitting a shared positive slope, global intercept, and regularized class intercepts on the first half via L-BFGS-B and selecting $\tau$ on the second. $K5_{\text{frozen}}$ optimizes class thresholds by dynamic programming on all calibration scenes. These policies freeze before deployment (calibration-only frozen deployment). $K5_{\text{oracle}}$ uses deployment labels and serves only as a retrospective upper bound (CIs omitted).
\end{itemize}

\section{Geometric Proofs, $\gamma$ Distribution, and Mechanism Controls}
\label{app:geometry}

\subsection{Proof of Projection-Expansion Condition \eqref{eq:gamma_cond} and Exact Invariance}
\begin{proposition}[Outer-normalization projection rescaling]
Let $w_j, \hat{v}_{t,c,\perp} \in \mathbb{R}^d$ be unit vectors with $P_t \hat{v}_{t,c,\perp} = 0$, let $\alpha \in (0,1)$, and assume $z = (1-\alpha)w_j + \alpha\hat{v}_{t,c,\perp} \neq 0$. Setting $\widetilde{w}_{t,j}^{\text{orth}} = z / \norm{z}$, we have $P_t \widetilde{w}_{t,j}^{\text{orth}} = \gamma P_t w_j$ where $\gamma = (1-\alpha)/\norm{z}$, and
\begin{equation}
  \gamma > 1 \iff w_j^\top \hat{v}_{t,c,\perp} < -\frac{\alpha}{2(1-\alpha)}.
\end{equation}
\end{proposition}
\begin{proof}
Since $P_t$ is linear and $P_t \hat{v}_{t,c,\perp}=0$, $P_t z = (1-\alpha) P_t w_j$, so $P_t \widetilde{w}_{t,j}^{\text{orth}} = \frac{1-\alpha}{\norm{z}} P_t w_j = \gamma P_t w_j$. Because $1-\alpha > 0$ and $\norm{z} > 0$,
\begin{align}
  \gamma > 1
  &\iff \norm{z}^2 < (1-\alpha)^2 \nonumber \\
  &\iff (1-\alpha)^2 \norm{w_j}^2 + \alpha^2 \norm{\hat{v}_{t,c,\perp}}^2 + 2\alpha(1-\alpha)\,w_j^\top \hat{v}_{t,c,\perp} < (1-\alpha)^2 \nonumber \\
  &\iff \alpha^2 + 2\alpha(1-\alpha)\,w_j^\top \hat{v}_{t,c,\perp} < 0
  \iff w_j^\top \hat{v}_{t,c,\perp} < -\frac{\alpha}{2(1-\alpha)},
\end{align}
using $\norm{w_j}=\norm{\hat{v}_{t,c,\perp}}=1$ and $\alpha > 0$.
\end{proof}
When $\alpha \ge 2/3$, $-\frac{\alpha}{2(1-\alpha)} \le -1$, so $\gamma \le 1$ always holds. For $\alpha \in (0, 2/3)$ (including our $\alpha_{\max}=0.60$), strongly anti-aligned template--prototype pairs can yield $\gamma > 1$. On the scene-grouped DOTA-v1.0 \texttt{s42} full stream, we directly observed $\gamma > 1.001$ on \cls{Storage\_Tank} in \textbf{$3{,}110/49{,}610$} active template steps ($\max \gamma = 1.0095$). Outer normalization therefore rescales $P_t w_j$ rather than strictly shrinking it.

\textbf{Exact invariance and conditional logit shift.} For \meth{Exact} in \eqref{eq:blend}--\eqref{eq:exact}, $P_t u_{t,j} = P_t Q_t(\cdot)/\norm{\cdot} = 0$ because $P_t Q_t = U_t U_t^\top (I - U_t U_t^\top) = 0$ when $U_t^\top U_t = I_k$. Hence $P_t \widetilde{w}_{t,j} = P_t^2 w_j + r_{t,j} P_t u_{t,j} = P_t w_j$ and $\norm{\widetilde{w}_{t,j}}^2 = \norm{P_t w_j}^2 + r_{t,j}^2 \norm{u_{t,j}}^2 = \norm{P_t w_j}^2 + (1-\norm{P_t w_j}^2) = 1$. Substituting into \eqref{eq:decomp} under shared $g(x), b(x)$ yields $\Delta\ell_j(x) = g(x)(Q_t x)^\top Q_t(\widetilde{w}_{t,j}-w_j)$ identically. Degeneracy guards fall back to $w_j$ whenever $\norm{Q_t w_j}\le 10^{-4}$, $r_{t,j}\le 10^{-4}$, pre-normalization $\norm{Q_t v_{t,c}}\le 10^{-6}$, or blend norm $\le 10^{-6}$. Live hook audits across $4{,}415{,}640$ template-level checks logged separately across the three FPN levels on full DIOR-R ($3{,}158{,}580$) and DOTA-v1.0 ($1{,}257{,}060$) confirm $\max\|P_t(\widetilde{w}_{t,j}-w_j)\|_\infty \le 1.30{\times}10^{-7}$ ($1.297{\times}10^{-7}$ DIOR-R, $1.258{\times}10^{-7}$ DOTA).

\subsection{Exact Definitions of All Eight Experimental Arms}
\label{app:arms}
On identical shared \meth{Static} caches and background subspaces $U_t$ (\texttt{s42} streams, \cref{sec:native,sec:budget}), let $u_{t,j}^{(A)} = \normalize(Q_t((1-\alpha)\hat{w}_{t,j,\perp}+\alpha\hat{v}_{t,c,\perp}))$ be \meth{Exact}'s orthogonal unit direction, $u_{t,j}^{(D)} = \normalize(Q_t((1-\alpha)w_j+\alpha\hat{v}_{t,c,\perp}))$ be \meth{Orth}'s orthogonal unit direction, $r_{t,j} = \sqrt{1-\norm{P_t w_j}^2}$, and $\gamma_{t,j}$ be \meth{Orth}'s projection scale factor:
\begin{itemize}\setlength{\itemsep}{1pt}
  \item \textbf{\meth{Static}:} $\widetilde{w}_{t,j} = w_j$ (no template updates).
  \item \textbf{$A$ (\meth{Exact}, locked $P_t w_j$, Exact dir.):} $\widetilde{w}_{t,j} = P_t w_j + r_{t,j} u_{t,j}^{(A)}$.
  \item \textbf{$B$ (locked $P_t w_j$, Orth dir.):} $\widetilde{w}_{t,j} = P_t w_j + r_{t,j} u_{t,j}^{(D)}$.
  \item \textbf{$C$ (released $P_t w_j$, Exact dir.):} $\widetilde{w}_{t,j} = \gamma_{t,j} P_t w_j + \sqrt{1-\gamma_{t,j}^2\norm{P_t w_j}^2}\,u_{t,j}^{(A)}$.
  \item \textbf{$D$ (\meth{Orth}, released $P_t w_j$, Orth dir.):} $\widetilde{w}_{t,j} = \normalize((1-\alpha)w_j+\alpha\hat{v}_{t,c,\perp}) = \gamma_{t,j} P_t w_j + \sqrt{1-\gamma_{t,j}^2\norm{P_t w_j}^2}\,u_{t,j}^{(D)}$.
  \item \textbf{$T_E$ (orthogonal-radius control):} setting $r_\gamma = \sqrt{1-\gamma_{t,j}^2\norm{P_t w_j}^2}$ and $t_{t,j} = r_{t,j}/r_\gamma$, defines $\widetilde{w}_{t,j}^{(T_E)} = t_{t,j} \widetilde{w}_{t,j}^{(C)} = (t_{t,j}\gamma_{t,j}) P_t w_j + r_{t,j} u_{t,j}^{(A)}$, matching $A$'s exact orthogonal radius while leaving its parallel component scaled by $t_{t,j}\gamma_{t,j}$ (non-unit norm, with purely parallel difference $\widetilde{w}_{t,j}^{(A)} - \widetilde{w}_{t,j}^{(T_E)} = (1 - t_{t,j}\gamma_{t,j})P_t w_j$).
  \item \textbf{$M_E$, $M_O$ (historical-mean affine parallel-replacement controls):} start from $\widetilde{w}_{t,j}^{(T_E)} = t_{t,j}\widetilde{w}_{t,j}^{(C)}$ (for $M_E$) and $t_{t,j}\widetilde{w}_{t,j}^{(D)}$ (for $M_O$), and replace per-location parallel restoration $g_\ell x^\top(1-t_{t,j}\gamma_{t,j})P_t w_j$ with the constant FPN-level causal historical mean shift $g_\ell \bar{x}_{t,\ell}^\top (1-t_{t,j}\gamma_{t,j})P_t w_j$ (live reconstruction audit $\max\|\widetilde{w}_{t,j}^{(A)} - (\widetilde{w}_{t,j}^{(T_E)} + (1-t_{t,j}\gamma_{t,j})P_t w_j)\|_\infty \le 1.19{\times}10^{-7}$ on DIOR-R \texttt{s42}).
\end{itemize}

\subsection{Offline Unnormalized Intervention, Unit-Sphere Swap, and Rank/Random Controls}
\label{app:offline_mech}
\cref{tab:app_unnorm} reports the offline unnormalized single-variable intervention fixing $r_j u_j$ without outer renormalization while scaling $P_8 w_j$ by $\eta\in\{1.0,0.4,0.0\}$ on FPN level~$1$ (stride~$16$) using pre-cached full-stream $U_8$ and prototypes ($500$ images/dataset, non-empty DOTA patches, slot seed \texttt{2026}). \cref{tab:app_swap} verifies the unit-sphere renormalized swap, and \cref{tab:app_rank} compares rank-$1$, rank-$8$, and random rank-$8$ subspaces.

\begin{table}[ht]
  \caption{Offline unnormalized parallel-component intervention ($500$ images/dataset, non-empty DOTA patches, slot seed \texttt{2026}, offline pre-cached $U_8$, fixed $r_j u_j$, FPN level~$1$). Orthogonal drift $\Delta_\perp$ vanishes identically while shrinking $P_8 w_j$ drives paired background flips from $<0.5\%$ to $100.0\%$.}
  \label{tab:app_unnorm}
  \vskip 0.04in
  \centering
  \resizebox{\linewidth}{!}{%
  \begin{scriptsize}
  \begin{tabular}{llrrrr}
    \toprule
    Dataset & Variant ($\eta$) & Template $\Delta_\parallel$ vs.\ Exact & Template $\Delta_\perp$ vs.\ Exact & Class-Max \texttt{bgDrift} (vs.\ Exact / Static) & Paired Flip ($<0.30 \to {\ge}0.30$) \\
    \midrule
    DIOR-R & $\eta=1.0$ (\meth{Exact}) & $+0.0000$ & $0.00\times 10^0$ & $+0.000$ / $+0.276$ & $0.194\%$ \\
    DIOR-R & $\eta=0.4$ (scaled) & $+4.9262$ ($0.600\times$) & $-0.00\times 10^0$ & $+4.518$ / $+4.794$ & $5.514\%$ \\
    DIOR-R & $\eta=0.0$ (dropped) & $+8.2103$ ($1.000\times$) & $-0.00\times 10^0$ & $+7.690$ / $+7.966$ & $100.000\%$ \\
    \midrule
    DOTA-v1.0 & $\eta=1.0$ (\meth{Exact}) & $+0.0000$ & $0.00\times 10^0$ & $+0.000$ / $+0.209$ & $0.467\%$ \\
    DOTA-v1.0 & $\eta=0.4$ (scaled) & $+4.8188$ ($0.600\times$) & $0.00\times 10^0$ & $+4.341$ / $+4.550$ & $4.783\%$ \\
    DOTA-v1.0 & $\eta=0.0$ (dropped) & $+8.0314$ ($1.000\times$) & $0.00\times 10^0$ & $+7.411$ / $+7.620$ & $100.000\%$ \\
    \bottomrule
  \end{tabular}
  \end{scriptsize}%
  }
\end{table}

\begin{table}[ht]
  \caption{Offline unit-sphere parallel swap ($500$ images/dataset, non-empty DOTA patches, slot seed \texttt{2026}; fixed orthogonal direction $u_j$; FPN level~$1$). Unified to slot seed \texttt{2026}, matching \cref{tab:app_rank} \meth{Static} baselines identically.}
  \label{tab:app_swap}
  \vskip 0.04in
  \centering
  \resizebox{\linewidth}{!}{%
  \begin{scriptsize}
  \begin{tabular}{llrrrrr}
    \toprule
    Dataset & Variant & Proxy AP50 / Native / HM & TrueBG@0.30 & \texttt{bgDrift} ($\Delta_\parallel$ / $\Delta_\perp$) & Paired Flip ($<0.30\!\to\!\ge 0.30$) & \texttt{fgGain} \\
    \midrule
    DIOR-R & \meth{Static} (\texttt{S0}) & 58.02 / 78.27 / 66.64 & 0.176 & $+0.000$ ($+0.000$ / $+0.000$) & $0.000\%$ & $+0.000$ \\
    DIOR-R & Lock $P_8 w_j$ (\texttt{S1}, \meth{Exact}) & 64.14 / 78.28 / 70.51 & 3.460 & $+0.282$ ($-0.000$ / $+0.034$) & $0.194\%$ & $+2.191$ \\
    DIOR-R & Scale $P_8 w_j$ (\texttt{S3}) & 64.41 / 77.96 / 70.54 & 53.354 & $+3.538$ ($+3.092$ / $+0.026$) & $3.178\%$ & $+4.492$ \\
    DIOR-R & Drop $P_8 w_j$ (\texttt{S2}) & 58.64 / 9.14 / 15.81 & 285.280 & $+8.607$ ($+8.210$ / $+0.021$) & $100.000\%$ & $+6.821$ \\
    \midrule
    DOTA-v1.0 & \meth{Static} (\texttt{S0}) & 67.94 / 72.98 / 70.37 & 3.722 & $+0.000$ ($+0.000$ / $+0.000$) & $0.000\%$ & $+0.000$ \\
    DOTA-v1.0 & Lock $P_8 w_j$ (\texttt{S1}, \meth{Exact}) & 76.42 / 72.68 / 74.50 & 23.810 & $+0.214$ ($+0.000$ / $-0.026$) & $0.467\%$ & $+2.435$ \\
    DOTA-v1.0 & Scale $P_8 w_j$ (\texttt{S3}) & 77.70 / 71.54 / 74.49 & 93.396 & $+3.319$ ($+2.842$ / $-0.046$) & $2.915\%$ & $+4.707$ \\
    DOTA-v1.0 & Drop $P_8 w_j$ (\texttt{S2}) & 72.01 / 7.48 / 13.55 & 277.778 & $+8.171$ ($+8.031$ / $-0.060$) & $99.999\%$ & $+6.742$ \\
    \bottomrule
  \end{tabular}
  \end{scriptsize}%
  }
\end{table}

\begin{table}[ht]
  \caption{Rank-$1$, rank-$8$, and random rank-$8$ subspace controls ($500$ images/dataset, non-empty DOTA patches, slot seed \texttt{2026}; fixed $\alpha_{\text{eff}}$ and $\hat{v}_\perp$, FPN level~$1$). Dashes (---) denote fields not recorded in the archived DOTA summary.}
  \label{tab:app_rank}
  \vskip 0.04in
  \centering
  \resizebox{\linewidth}{!}{%
  \begin{scriptsize}
  \begin{tabular}{llrrrrrrr}
    \toprule
    Dataset & Variant & Proxy AP50 & Native AP50 & HM & TrueBG@0.30 & \texttt{bgDrift} (P95) & \texttt{bg>0.30} (\%) & \texttt{fgGain} \\
    \midrule
    DIOR-R & \meth{Static} & 58.02 & 78.27 & 66.64 & 0.176 & $+0.000$ (0.000) & 0.004\% & $+0.000$ \\
    DIOR-R & No projection lock (\meth{Orth}) & 64.74 & 77.61 & 70.59 & 75.024 & $+3.699$ (5.384) & 4.547\% & $+5.185$ \\
    DIOR-R & \meth{Exact} rank-1 & 63.59 & 77.92 & 70.03 & 46.762 & $+0.809$ (3.021) & 1.718\% & $+4.119$ \\
    DIOR-R & \textbf{\meth{Exact} rank-8} & 64.14 & 78.28 & 70.51 & \textbf{3.460} & \textbf{$+0.282$ (1.293)} & \textbf{0.198\%} & $+2.191$ \\
    DIOR-R & Random rank-8 (seeds 1/2/3) & 62.52/62.49/62.06 & 53.83/56.44/54.59 & 57.85/59.31/58.09 & 281.27/279.47/280.65 & $+5.80$/$+5.66$/$+5.72$ & 29.36/27.04/28.70\% & $+6.78$/$+6.77$/$+6.86$ \\
    \midrule
    DOTA-v1.0 & \meth{Static} & 67.94 & 72.98 & 70.37 & 3.72 & $+0.00$ (0.00) & 0.042\% & $+0.00$ \\
    DOTA-v1.0 & No projection lock (\meth{Orth}) & 77.39 & 71.09 & 74.11 & 127.59 & $+3.58$ (5.26) & 3.836\% & $+5.39$ \\
    DOTA-v1.0 & \meth{Exact} rank-1 & 76.88 & 71.29 & 73.98 & 92.34 & $+0.88$ (3.20) & 2.700\% & --- \\
    DOTA-v1.0 & \textbf{\meth{Exact} rank-8} & 76.42 & 72.68 & \textbf{74.50} & \textbf{23.81} & \textbf{$+0.21$ (1.08)} & \textbf{0.509\%} & $+2.44$ \\
    DOTA-v1.0 & Random rank-8 (3 seeds mean$\pm$sd) & --- & $31.2\pm 2.0$ & $44.2\pm 1.9$ & $277.7\pm 0.3$ & $+6.49\pm 0.05$ & $54.3\pm 1.6\%$ & --- \\
    \bottomrule
  \end{tabular}
  \end{scriptsize}%
  }
\end{table}

\section{Full-Stream Baselines, Per-Class Breakdowns, and View-Budget Controls}
\label{app:baselines}

\subsection{External Baseline Implementations and Cross-Detector Configuration Parity}
\begin{itemize}\setlength{\itemsep}{2pt}
  \item \textbf{\meth{TDA-adapted} (\meth{OpenRSD})} \citep{karmanov2024tda}: Per-class positive ($s{\ge}0.45$, $n_{\max}{=}15$) and negative ($0.15{\le}s{\le}0.35$, $n_{\max}{=}15$) binary-entropy-sorted caches on Proxy classes that add $2.0\cdot\operatorname{mean}(\exp(-5.5(1-\cos(x_u, K_p)))) - 1.0\cdot\operatorname{mean}(\exp(-5.5(1-\cos(x_u, K_n))))$ to dense Proxy logits.
  \item \textbf{\meth{BCA+ dense} ($\gamma{=}0.5$)} \citep{zhou2025bcaplus}: Pre-NMS dense adaptation with $\tau_1{=}0.35$, $\tau_2{=}0.75$, scale weight $w_s{=}0.20$, temperature $0.10$, warmup $\ge 5$ entries (max $256$), and canonical FPN scales $\{48,112,256\}/896$, updating Proxy logits via $\ell_c \leftarrow \ell_c + \gamma(\log p_{\text{final},c} - \log p_{\text{init},c})$.
  \item \textbf{\meth{SOBA-inspired} ($\alpha\in\{1.0,2.0\}$)} \citep{ding2025soba}: Per-class top-$n_{\max}$ ($n_{\max}{=}15$, $\tau_{\text{conf}}{=}0.30$) queues refreshed every $25$ frames once $\ge 2$ classes hold $\ge 2$ entries, whitening pooled within-class covariance $\Sigma_W + 0.1 I$, extracting the SVD rotation $Q$ of whitened class means, and adding $\alpha$-scaled rotated cosine logits ($\alpha{=}1.0$ yields $58.43$ / $77.47$ / $1.145$ on DIOR-R and $64.83$ / $69.50$ / $11.574$ on DOTA, while $\alpha{=}2.0$ is reported in \cref{tab:baselines}).
\end{itemize}

\begin{table}[htbp]
  \caption{Exact implementation and threshold differences between \meth{OpenRSD} (\meth{Exact~r8}) and lightweight single-view \meth{OWLv2} (\meth{Exact~r16}). The \meth{OpenRSD}-style gated LVIS transfer (Appendix~\ref{app:vocab_arch}) applies $n_{\min}{=}4$, $\tau_{\text{coh}}{=}0.40$, $n_{\max}{=}15$, and project-normalize-average prototype aggregation onto \meth{OWLv2}.}
  \label{tab:app_owlv2_diff}
  \vskip 0.04in
  \centering
  \resizebox{\linewidth}{!}{%
  \begin{scriptsize}
  \begin{tabular}{p{3.4cm}p{5.8cm}p{6.2cm}}
    \toprule
    Component & \meth{OpenRSD} (\meth{Exact r8}) & \meth{OWLv2} (\meth{Exact r16}, Lightweight Single-View) \\
    \midrule
    Template location ($w_j$) & Post-cross-attention, image-conditioned ($10$/cls, $d=256$) & Static projected text embeddings ($1$/cls, $d=512$); aerial queries use \texttt{"an aerial photo of a ..."} \\
    Multi-view consensus (\meth{CoCal}) & Enabled ($90^\circ$ on-demand, $s_0\!\ge\!0.25$, $s_{90}\!\ge\!0.15$, $\text{IoU}\!\ge\!0.50$) & Disabled (single-view static mining: \texttt{max\_p} $\ge 0.20$ aerial \& 20-cls LVIS; $\ge 0.25$ 1,203-cls LVIS) \\
    Count \& coherence gating & $n_{\min}=4$, $\alpha_{\max}=0.60$, $n_{\max}=15$, $\tau_{\text{coh}}=0.40$ & $n_{\min}=1$, $\alpha_{\max}=0.35$, $n_{\text{ref}}=5$ ($\alpha_{\text{eff}}=\alpha_{\max}\min(n_c/n_{\text{ref}},1)$), no $\tau_{\text{coh}}$ gate \\
    Background subspace estimator & Deterministic dense sampling ($192$/img), cumulative $S_t$ ($\ge 512$ vecs), $k=8$ & Low-score patches (\texttt{max\_p < 0.05}) in $4{,}096$-cap FIFO reservoir, SVD ($\ge 64$ vecs), $k=16$ \\
    Prototype projection order & Project each buffered feature onto $\im(Q_t)$ \& normalize, then average-normalize & Average raw unit features \& normalize, then project onto $\im(Q_t)$ \& normalize \\
    \meth{TDA-adapted} baseline & Post-scale logit residual: $+2.0\cdot\text{pos} - 1.0\cdot\text{neg}$ ($K_{\text{neg}}=15$ entropy-sorted, $0.15\le s\le 0.35$) & Pre-scale cosine residual: $+0.15\cdot\text{pos} - 0.05\cdot\text{neg}$ before \texttt{logit\_scale} ($K_{\text{neg}}=8$ aerial / $6$ LVIS FIFO, $0.05\le p<0.12$) \\
    Background \& flip thresholds & TrueBG@0.30 (rot.\ $\text{IoU}<0.10$), paired flip at $0.30$ & TrueBG@0.10 ($\text{IoU}<0.10$ aerial HBB; $\text{IoU}<0.05$ federated 20-cls LVIS), paired flip at $0.15$ ($\text{IoU}<0.05$) \\
    \bottomrule
  \end{tabular}
  \end{scriptsize}%
  }
\end{table}

\subsection{Per-Class Breakdowns, Ex-\cls{Storage\_Tank} Sensitivity, and Short vs.\ Full Single-View Disentanglement}
\cref{tab:app_dior_cls,tab:app_dota_cls} detail per-class AP50 and full-vocabulary R@1 recalls on shuffled full streams (\cref{tab:baselines}; tables abbreviate \meth{TDA-adapted} as \meth{TDA}). On DIOR-R, \cls{Storage\_Tank} accounts for $+6{,}055 / +7{,}058$ ($85.8\%$) of \meth{Exact}$-$\meth{TDA} net TPs at R@1. Re-sweeping FROC without \cls{Storage\_Tank} (\cref{tab:app_exst}) shifts \cls{Vehicle} recall at R@1 to $49.26\%$ (\meth{Static}), $51.16\%$ (\meth{TDA}), $39.68\%$ (\meth{Orth}), and $50.74\%$ (\meth{Exact}), flipping \meth{Exact}$-$\meth{TDA} on \cls{Vehicle} from $+600$ TP (full vocabulary) to $-112$ TP (Ex-ST). On full DOTA-v1.0, removing \meth{CoCal} (\cref{tab:baselines}, \meth{1$\times$ SV}) drops \meth{Exact} Proxy AP50 by $-4.42$ ($69.00\!\to\!64.58$) primarily because weak-starting \cls{Storage\_Tank} ($15.23$ Static AP50) drops $-21.55$ ($70.78\!\to\!49.23$) under the higher single-view $s_0{\ge}0.45$ threshold (\cls{Harbor} $-6.02$, \cls{Ground\_Track\_Field} $-4.06$). \cref{tab:app_halves,tab:app_short_sv} report stream halves and the $500$-image short-stream \meth{CoCal} ablation.

\begin{table}[htbp]
  \caption{Full shuffled DIOR-R ($11{,}738$ images, $100{,}139$ Proxy GT) per-class Proxy AP50 and R@1 recall.}
  \label{tab:app_dior_cls}
  \vskip 0.04in
  \centering
  \resizebox{\linewidth}{!}{%
  \begin{scriptsize}
  \begin{tabular}{lrrrr}
    \toprule
    Proxy Class (GT Count) & AP50: Static / TDA / Orth / \textbf{Exact} & R@1 Recall (\%): Static / TDA / Orth / \textbf{Exact} & \meth{Exact$-$TDA} Net TP & Share of $+7{,}058$ \\
    \midrule
    \cls{Airplane} ($8{,}212$) & 96.61 / 96.59 / 96.75 / \textbf{96.79} & 94.74 / 94.80 / 95.91 / \textbf{96.20} & $+115$ & $+1.6\%$ \\
    \cls{Airport} ($666$) & 44.21 / \textbf{44.54} / 36.45 / 38.49 & 60.81 / \textbf{61.41} / 60.51 / 60.96 & $-3$ & $-0.0\%$ \\
    \cls{Bridge} ($2{,}589$) & 51.17 / 52.88 / 51.61 / \textbf{53.15} & 47.97 / \textbf{54.38} / 45.69 / 51.14 & $-84$ & $-1.2\%$ \\
    \cls{Chimney} ($1{,}031$) & 73.95 / \textbf{75.14} / 73.32 / 74.83 & 73.33 / 73.81 / 73.62 / \textbf{74.39} & $+6$ & $+0.1\%$ \\
    \cls{Overpass} ($1{,}782$) & 50.75 / 52.68 / 55.97 / \textbf{56.14} & 41.64 / 45.23 / 48.20 / \textbf{52.02} & $+121$ & $+1.7\%$ \\
    \cls{Ship} ($35{,}186$) & 94.33 / 94.31 / \textbf{95.63} / 95.55 & 89.29 / 90.01 / 87.49 / \textbf{90.74} & $+255$ & $+3.6\%$ \\
    \cls{Stadium} ($672$) & 5.94 / \textbf{6.29} / 3.70 / 4.45 & 31.70 / \textbf{38.69} / 23.21 / 37.65 & $-7$ & $-0.1\%$ \\
    \cls{Storage\_Tank} ($23{,}361$) & 28.97 / 43.95 / \textbf{87.53} / 81.95 & 20.83 / 29.90 / \textbf{83.43} / 55.82 & \textbf{$+6{,}055$} & \textbf{$+85.8\%$} \\
    \cls{Vehicle} ($26{,}640$) & 59.56 / 61.32 / 63.24 / \textbf{65.33} & 43.58 / 46.81 / 35.26 / \textbf{49.06} & $+600$ & $+8.5\%$ \\
    \midrule
    \textbf{Total / Mean} ($100{,}139$) & 56.17 / 58.63 / 62.69 / \textbf{62.96} & 58.95 / 62.47 / \textbf{70.80} / 69.52 & \textbf{$+7{,}058$} & $100.0\%$ \\
    \bottomrule
  \end{tabular}
  \end{scriptsize}%
  }
\end{table}

\begin{table}[htbp]
  \caption{Full shuffled DOTA-v1.0 ($5{,}297$ patches, $52{,}288$ Proxy GT) per-class Proxy AP50 and R@1 recall.}
  \label{tab:app_dota_cls}
  \vskip 0.04in
  \centering
  \begin{scriptsize}
  \begin{tabular}{lrrr}
    \toprule
    Proxy Class (GT Count) & AP50: Static / TDA / Orth / \textbf{Exact} & R@1 Recall (\%): Static / TDA / Orth / \textbf{Exact} & \meth{Exact$-$TDA} Net TP \\
    \midrule
    \cls{Bridge} ($785$) & 52.56 / \textbf{55.13} / 51.54 / 50.61 & 52.99 / \textbf{58.73} / 37.07 / 48.92 & $-77$ \\
    \cls{Ground\_Track\_Field} ($212$) & 46.21 / 65.02 / \textbf{70.66} / 69.45 & 29.25 / 36.79 / \textbf{72.64} / 68.87 & $+68$ \\
    \cls{Harbor} ($4{,}167$) & \textbf{75.94} / 72.78 / 39.82 / 60.73 & \textbf{54.62} / 25.63 / 2.38 / 17.40 & $-343$ \\
    \cls{Large\_Vehicle} ($8{,}819$) & 89.43 / \textbf{89.84} / 88.19 / 89.70 & \textbf{84.02} / 80.46 / 77.68 / 79.44 & $-90$ \\
    \cls{Plane} ($4{,}449$) & 90.42 / 92.28 / \textbf{93.32} / 93.12 & 74.98 / 76.22 / \textbf{87.26} / 86.38 & $+452$ \\
    \cls{Ship} ($18{,}537$) & 89.71 / 90.48 / \textbf{90.66} / 90.51 & \textbf{88.18} / 85.93 / 85.27 / 86.51 & $+109$ \\
    \cls{Small\_Vehicle} ($10{,}579$) & 39.75 / \textbf{44.16} / 37.56 / 27.09 & 12.65 / \textbf{37.02} / 34.84 / 14.51 & \textbf{$-2{,}381$} \\
    \cls{Storage\_Tank} ($4{,}740$) & 15.23 / 46.33 / \textbf{72.62} / 70.78 & 0.55 / 1.48 / \textbf{37.66} / 8.50 & $+333$ \\
    \midrule
    \textbf{Total / Mean} ($52{,}288$) & 62.41 / \textbf{69.50} / 68.05 / 69.00 & 59.69 / 61.21 / \textbf{62.26} / 57.53 & \textbf{$-1{,}929$} \\
    \bottomrule
  \end{tabular}
  \end{scriptsize}
\end{table}

\begin{table}[htbp]
  \caption{Full vs.\ Ex-\cls{Storage\_Tank} retrospective FROC (R@1 / 2 / 5) re-swept on identical shuffled full-stream predictions.}
  \label{tab:app_exst}
  \vskip 0.04in
  \centering
  \resizebox{\linewidth}{!}{%
  \begin{scriptsize}
  \begin{tabular}{lrrrr}
    \toprule
    Method & DIOR-R Full ($9$ cls, $100{,}139$ GT) & DIOR-R Ex-ST ($8$ cls, $76{,}778$ GT) & DOTA Full ($8$ cls, $52{,}288$ GT) & DOTA Ex-ST ($7$ cls, $47{,}548$ GT) \\
    \midrule
    \meth{Static} & 58.95 / 64.88 / 71.70 & 73.50 / 78.22 / 83.21 & 59.69 / \textbf{68.51} / \textbf{77.19} & 65.60 / \textbf{75.28} / \textbf{84.72} \\
    \meth{TDA-adapted} & 62.47 / 68.25 / 74.64 & \textbf{74.75} / 78.69 / 82.78 & 61.21 / 67.73 / 75.27 & \textbf{67.17} / 74.25 / 82.26 \\
    \meth{Orth r8} & \textbf{70.80} / \textbf{76.94} / 82.13 & 70.01 / 76.03 / 81.20 & \textbf{62.26} / 67.44 / 74.55 & 64.84 / 69.65 / 76.16 \\
    \textbf{\meth{Exact r8} (+CoCal)} & 69.52 / 76.55 / \textbf{83.73} & 74.72 / \textbf{79.37} / \textbf{84.21} & 57.53 / 64.15 / 74.89 & 62.42 / 69.26 / 79.84 \\
    \bottomrule
  \end{tabular}
  \end{scriptsize}%
  }
\end{table}

\begin{table}[htbp]
  \caption{First-half vs.\ second-half stream breakdown on shuffled full DIOR-R and DOTA-v1.0 (Proxy AP50 / Native AP50 / HM / R@1).}
  \label{tab:app_halves}
  \vskip 0.04in
  \centering
  \resizebox{\linewidth}{!}{%
  \begin{scriptsize}
  \begin{tabular}{lrrrr}
    \toprule
    Method & DIOR-R First Half & DIOR-R Second Half & DOTA-v1.0 First Half & DOTA-v1.0 Second Half \\
    \midrule
    \meth{Static} & 56.16 / 78.07 / 65.33 / 58.10 & 56.47 / 77.07 / 65.18 / 59.79 & 64.42 / 73.38 / 68.61 / 59.18 & 60.83 / 67.35 / 63.92 / 60.18 \\
    \meth{TDA-adapted} & 58.64 / 78.07 / 66.97 / 61.64 & 58.80 / 77.07 / 66.71 / 63.26 & \textbf{71.42} / 73.32 / \textbf{72.36} / \textbf{61.90} & 68.00 / 67.28 / 67.64 / 60.81 \\
    \meth{Orth r8} & 62.56 / 77.14 / 69.09 / \textbf{69.90} & 62.90 / 75.84 / 68.77 / \textbf{71.67} & 67.93 / 70.88 / 69.37 / 61.65 & \textbf{69.89} / 64.58 / 67.13 / \textbf{62.84} \\
    \textbf{\meth{Exact r8} (+CoCal)} & \textbf{63.00} / 78.06 / \textbf{69.73} / 68.65 & \textbf{63.05} / 76.94 / \textbf{69.31} / 70.30 & 69.45 / 73.22 / 71.29 / 56.72 & 69.31 / 67.14 / \textbf{68.21} / 58.23 \\
    \bottomrule
  \end{tabular}
  \end{scriptsize}%
  }
\end{table}

\begin{table}[htbp]
  \caption{Short-stream ($500$-image, non-empty DOTA patches, slot seed \texttt{2026}) single-view vs.\ \meth{CoCal} ablation, contrasting with full-scale single-view parity in \cref{tab:baselines}.}
  \label{tab:app_short_sv}
  \vskip 0.04in
  \centering
  \begin{scriptsize}
  \begin{tabular}{llrr}
    \toprule
    Method & View Protocol & DIOR-R Proxy AP50 & DOTA-v1.0 Proxy AP50 \\
    \midrule
    \meth{Static} & Single-view & 58.02 & 67.94 \\
    \meth{TDA-adapted} & Single-view & 60.15 & \textbf{70.25} \\
    \meth{Orth r8} (+CoCal) & Conditional $90^\circ$ & 56.68 & 65.07 \\
    \meth{Exact r8} (no CoCal) & Single-view & 59.06 & 64.03 \\
    \textbf{\meth{Exact r8} (+CoCal)} & Conditional $90^\circ$ & \textbf{60.27} & 66.63 \\
    \bottomrule
  \end{tabular}
  \end{scriptsize}
\end{table}

\section{Per-GT Native and Proxy Attrition Audit}
\label{app:attribution}

\subsection{Same-GT Native Pairing, Stage Cross-Tabs, and Dual-IoU Verification}
On the scene-grouped \texttt{s42} deployment segment (DOTA: $3{,}875$ patches / $321$ scenes, $2{,}492$ Native GT, $35{,}653$ Proxy GT; DIOR-R: $8{,}217$ images, $16{,}900$ Native GT, $69{,}648$ Proxy GT), we verified strict consistency between OpenCV rotated IoU and MMCV rotated IoU AP50 ($\max |\Delta\text{AP50}| \le 0.007$~pp across all $8$ arms on DOTA; \cref{tab:app_dota_native_8arm}). Across every arm, covered-but-unmatched failures $=0$ and duplicate Native FPs $=0$: every Native TP difference comes from lost final coverage rather than matching competition. On jointly detected Native GTs ($2{,}123$ for $A/C$, $2{,}104$ for $B/D$ on DOTA), median $\Delta\text{score}=0.0$, median $\Delta\text{rank}=0.0$, and $86.06\% / 86.22\%$ have identical higher-ranked FP counts.

\textbf{Stage-code cross-tabulation and DOTA legacy limitation.} Joining per-GT records back to raw stage logs by image ID, GT index, and class confirms $100.0\%$ class agreement across all GTs. On DIOR-R ($S{=}A(0)\setminus C(0)$, $|S|{=}262$), $179$ targets have stage code~$4$ (lost at final top-$300$) and are recovered by \texttt{relaxed\_ext}, $82$ have stage code~$1$ (lost at Stage-1 per-level top-$K_\ell$) and remain missed, and $1$ has stage code~$2$ (lost at internal NMS/max-$2{,}000$) and remains missed ($82{+}1{+}179{=}262$). For $B{-}D$ on DIOR-R ($|S|{=}366$), $250$ are code~$4$ recovered by \texttt{relaxed\_ext} and $116/116$ remaining misses are code~$1$ at per-level top-$K_\ell$ ($116{+}0{+}250{=}366$). On DOTA, the archived collection merged pre-internal-output stage codes $0/1/2$, so the $6$ ($A{-}C$) and $7$ ($B{-}D$) targets still missing after removing the final cap are explicitly retained as unsubdivided pre-Stage-2 losses.

\textbf{Scene concentration and per-class Native distribution.} On DOTA ($A{-}C$, $113$ targets across $22$ scenes), the top six original scenes hold $51, 23, 8, 5, 4, 2$ targets (top two scenes \texttt{P1384} and \texttt{P2331} hold $74/113 = 65.5\%$). Per-class counts are \cls{Swimming\_Pool} $56$, \cls{Roundabout} $21$, \cls{Tennis\_Court} $18$, \cls{Soccer\_Ball\_Field} $13$, \cls{Baseball\_Field} $2$, \cls{Basketball\_Court} $2$, and \cls{Helicopter} $1$. On DIOR-R ($A{-}C$, $262$ targets across $165$ images, max $9$ per image), per-class counts are \cls{Harbor} $126$, \cls{Baseball\_Field} $52$, \cls{Windmill} $44$, \cls{Tennis\_Court} $16$, \cls{Ground\_Track\_Field} $9$, \cls{Expressway\_Toll\_Station} $5$, \cls{Basketball\_Court} $3$, \cls{Golf\_Field} $3$, \cls{Expressway\_Service\_Area} $2$, \cls{Trainstation} $1$, and \cls{Dam} $1$. On DOTA, $A{-}C$ and $B{-}D$ share $106$ identical rescued Native GTs ($7$ unique to $A{-}C$, $19$ unique to $B{-}D$, $0$ reverse losses).

\begin{table}[ht]
  \caption{DOTA-v1.0 \texttt{s42} all-$8$-arm Native final-cap counterfactual and dual-IoU AP50 check ($3{,}875$ deployment patches, $2{,}492$ Native GT; $5{,}297$ full-stream patches, $3{,}516$ Native GT). Arms $B, T_E, M_O$ lack \texttt{relaxed\_ext} prediction caches (marked ---); $B$'s pre-cap binary coverage verified via stage codes $4/5$ is $2{,}252/2{,}492$ ($90.369\%$).}
  \label{tab:app_dota_native_8arm}
  \vskip 0.04in
  \centering
  \resizebox{\linewidth}{!}{%
  \begin{scriptsize}
  \begin{tabular}{lrrrrrrr}
    \toprule
    Arm & Full AP50 (CV2 / MMCV) & Dep Native Preds & Cap-300 Hit Rate & Dep Nat.\ TP ($q{=}0\!\to\!\texttt{relext}$) & Removed by Top-300 & Dep Nat.\ AP50 ($q{=}0\!\to\!\texttt{relext}$) & Static TP Retained \\
    \midrule
    \meth{Static} & 69.570 / 69.57 & 36,477 & 5.16\% & 2,252 $\to$ 2,252 & 0 & 71.503 $\to$ 71.497 & 2,252 / 2,252 (100.0\%) \\
    $A$ (\meth{Exact}) & 69.387 / 69.39 & 28,306 & 11.56\% & 2,236 $\to$ 2,252 & 16 & 71.228 $\to$ 71.510 & 2,236 / 2,252 (99.29\%) \\
    $B$ (Orth+Lock) & 69.320 / 69.32 & 26,745 & --- & 2,229 $\to$ --- & --- & 71.123 $\to$ --- & 2,229 / 2,252 (98.98\%) \\
    $C$ (Exact+Rel) & 67.323 / 67.33 & 8,167 & 99.43\% & 2,123 $\to$ 2,243 & 120 & 68.917 $\to$ 71.489 & 2,123 / 2,252 (94.27\%) \\
    $D$ (\meth{Orth}) & 66.925 / 66.92 & 7,006 & 99.72\% & 2,104 $\to$ 2,241 & 137 & 68.605 $\to$ 71.477 & 2,104 / 2,252 (93.43\%) \\
    $T_E$ (Iso.\ scale) & 67.172 / 67.17 & 5,035 & --- & 2,113 $\to$ --- & --- & 68.995 $\to$ --- & 2,113 / 2,252 (93.83\%) \\
    $M_E$ (Hist.\ mean) & 69.568 / 69.57 & 38,017 & 2.35\% & 2,252 $\to$ 2,252 & 0 & 71.502 $\to$ 71.497 & 2,252 / 2,252 (100.0\%) \\
    $M_O$ (Hist.\ mean) & 69.572 / 69.57 & 36,994 & --- & 2,252 $\to$ --- & --- & 71.504 $\to$ --- & 2,252 / 2,252 (100.0\%) \\
    \bottomrule
  \end{tabular}
  \end{scriptsize}%
  }
\end{table}

\subsection{Proxy Four-Tier Conservation and \cls{Small\_Vehicle} Size-Bin Attribution (DOTA \texttt{s42})}
Every Proxy GT satisfies exact conservation $\Delta\text{hit} = \Delta\text{cov} - \Delta\text{cov\_fail} - \Delta\text{below\_thr}$. Under retrospective $b{=}1$ on DOTA \texttt{s42} ($35{,}653$ Proxy GT), $A{-}C$ has positive total coverage and strict matching ($\Delta\text{cov}{=}{+}304$, $\Delta\text{cov\_fail}{=}0$), while $\Delta\text{below\_thr}{=}{+}555$ yields $\Delta\text{hit}{=}{-}251$ TP ($1{,}203/1{,}258{=}95.6\%$ of $A$-lost GTs are strictly matched detections falling below the budget threshold). Similarly, $B{-}D$ has $\Delta\text{cov}{=}{+}295$, $\Delta\text{below\_thr}{=}{+}604$, and $\Delta\text{hit}{=}{-}309$ ($1{,}258/1{,}310{=}96.0\%$ threshold-intercepted). Relaxing to $b{=}5$ reduces $\Delta\text{below\_thr}$ from $+555$ to $+12$, flipping $A{-}C$ to $+292$ TP (a $+543$ TP swing), while $B{-}D$ flips from $-309$ to $+419$ (a $+728$ TP swing). Per-class swing contributors are \cls{Small\_Vehicle} ($-432\!\to\!{+}12$, $+444$ swing) and \cls{Harbor} ($+615\!\to\!{+}976$, $+361$ swing), whereas \cls{Storage\_Tank} remains negative ($-610\!\to\!{-}681$). \cref{tab:app_sv_size} details the unrounded $\sqrt{w{\times}h}$ size stratification for \cls{Small\_Vehicle}. Within-class fixed-FP diagnostics (fixing each class's FP allowance to $A$'s realized FP at $b{=}1$ and $b{=}5$) confirm top-rank compression on \cls{Small\_Vehicle} at $b{=}1$ ($2{,}302$ FPs: $A$ $14.23\%$ and $B$ $14.14\%$ vs.\ $C$ $20.22\%$, $D$ $20.78\%$, and \meth{Static} $29.74\%$), which disappears by $b{=}5$ ($15{,}653$ FPs: $A$ $57.38\%$ vs.\ $C$ $57.07\%$). On \cls{Harbor} ($80$ FPs), within-class recall favors $C$ ($20.75\%$ $A$ vs.\ $26.33\%$ $C$) yet global $b{=}1$ yields $640$ vs.\ $25$ TP ($+615$ TP), confirming cross-class global budget protection.

\begin{table}[ht]
  \caption{DOTA-v1.0 \texttt{s42} \cls{Small\_Vehicle} unrounded $\sqrt{w{\times}h}$ size-bin attribution ($A{-}C$, deployment-labeled retrospective sweep at $b{=}1$ and $b{=}5$). Coverage and strict matching span $96.87\%$--$98.80\%$ across bins ($A$ leads $C$ by $+6$ GTs), so the increase in below-threshold matches more than accounts for the $-432$ TP net deficit at $b{=}1$ ($454$ lost, $22$ gained), with $82.2\%$ ($355/432$) in $16$--$32$~px.}
  \label{tab:app_sv_size}
  \vskip 0.04in
  \centering
  \resizebox{\linewidth}{!}{%
  \begin{scriptsize}
  \begin{tabular}{lrrrrrr}
    \toprule
    Size Bin (px) & GT Count & Cov$=$Strict ($A$ / $C$) & $b{=}1$ Rec\% ($A$ / $B$ / $C$ / $D$ / Static) & $b{=}1$ TP ($A{-}C$) & $b{=}5$ Rec\% ($A$ / $B$ / $C$ / $D$) & $b{=}5$ TP ($A{-}C$) \\
    \midrule
    $<16$ & 2,042 & 97.06\% / 96.87\% & 4.51 / 4.06 / 6.51 / 6.07 / 8.13 & $-41$ ($92$ vs.\ $133$) & 40.84 / 38.64 / 39.37 / 36.68 & $+30$ ($834$ vs.\ $804$) \\
    \textbf{$16$--$32$} & \textbf{3,487} & \textbf{98.74\% / 98.68\%} & \textbf{20.25 / 20.73 / 30.43 / 31.69 / 20.85} & \textbf{$-355$ ($706$ vs.\ $1{,}061$)} & \textbf{68.28 / 68.74 / 68.57 / 68.60} & \textbf{$-10$ ($2{,}381$ vs.\ $2{,}391$)} \\
    $32$--$64$ & 332 & 98.80\% / 98.80\% & 10.84 / 12.65 / 21.69 / 22.29 / 10.84 & $-36$ ($36$ vs.\ $72$) & 44.58 / 45.48 / 46.99 / 46.99 & $-8$ ($148$ vs.\ $156$) \\
    $\ge 64$ & 0 & --- & --- & 0 & --- & 0 \\
    \midrule
    \textbf{Total} & \textbf{5,861} & --- & --- & \textbf{$-432$ ($834$ vs.\ $1{,}266$)} & --- & \textbf{$+12$ ($3{,}363$ vs.\ $3{,}351$)} \\
    \bottomrule
  \end{tabular}
  \end{scriptsize}%
  }
\end{table}

\subsection{DOTA Scene Sensitivity and Fixed-Member Cross-Order Replication}
\label{app:scene_order}
\textbf{Fixed-trajectory DOTA scene sensitivity (\cref{tab:app_dota_sens}).} Because \texttt{P1384} ($51$ targets) and \texttt{P2331} ($23$ targets) account for $74/113$ ($65.5\%$) of DOTA \texttt{s42} protected Native targets $S{=}A(0)\setminus C(0)$, we performed evaluation-only scene-removal sensitivity checks on the fixed \texttt{s42} online trajectory (leaving online update histories untouched; $2{,}000$ paired scene bootstrap draws, seed \texttt{20260161}). Excluding both top scenes leaves $319$ scenes, $3{,}814$ patches, and $2{,}275$ Native GTs, where $A$ still protects $39$ Native GTs across $20$ scenes ($+1.714$~pp $[0.849, 2.841]$, zero reverse losses for $A(0)\setminus C(0)$) and $C(30)$ recovers $31/39$ ($79.49\%$). Across all $321$ leave-one-scene-out (LOSO) removals, $\Delta\text{Rec}@q{=}0 \in [+2.679, +5.036]$~pp (zero reverse losses everywhere), $C(30)/S \in [87.10\%, 95.37\%]$, and $A(30){-}C(30) \in [+0.289, +0.490]$~pp. The full $321$-scene evaluation remains our primary analysis.

\begin{table}[ht]
  \caption{DOTA-v1.0 \texttt{s42} evaluation-only scene sensitivity on the fixed online trajectory ($2{,}000$ paired scene bootstrap resamples, seed \texttt{20260161}). Reverse losses are strictly zero for $A(0)\setminus C(0)$ across all subsets and all $321$ LOSO removals.}
  \label{tab:app_dota_sens}
  \vskip 0.04in
  \centering
  \resizebox{\linewidth}{!}{%
  \begin{scriptsize}
  \begin{tabular}{lrrrrrr}
    \toprule
    Subset & Scenes / Patches / Nat.\ GT & Aff.\ Scenes & $S$ / Rev & $\Delta\text{Rec}@q{=}0$ [95\% CI] (pp) & $C(30)/S$ [95\% CI] & $A(30){-}C(30)$ [95\% CI] (pp) \\
    \midrule
    \texttt{full\_321} (primary) & 321 / 3,875 / 2,492 & 22 & 113 / 0 & $+4.535$ [$+1.249, +9.156$] & 104/113 (92.04\%) [70.49, 97.96] & $+11$ ($+0.441$ [$+0.088, +0.912$]) \\
    \texttt{drop\_P1384} & 320 / 3,826 / 2,314 & 21 & 62 / 0 & $+2.679$ [$+1.017, +5.431$] & 54/62 (87.10\%) [62.79, 97.87] & $+10$ ($+0.432$ [$+0.052, +0.948$]) \\
    \texttt{drop\_P2331} & 320 / 3,863 / 2,453 & 21 & 90 / 0 & $+3.669$ [$+0.968, +7.735$] & 81/90 (90.00\%) [64.52, 97.37] & $+10$ ($+0.408$ [$+0.047, +0.870$]) \\
    \texttt{drop\_P1384\_P2331} & 319 / 3,814 / 2,275 & 20 & 39 / 0 & $+1.714$ [$+0.849, +2.841$] & 31/39 (79.49\%) [58.33, 96.00] & $+9$ ($+0.396$ [$+0.000, +0.866$]) \\
    \bottomrule
  \end{tabular}
  \end{scriptsize}%
  }
\end{table}

\textbf{Fixed-member cross-order replication (\texttt{order100}; \cref{tab:app_order100_native}).} To test arrival-order dependence without changing split membership, \texttt{order100} fixes the exact \texttt{cal\_fit}, \texttt{cal\_thr}, and \texttt{dep} member sets from \texttt{s42}, independently shuffles arrival order within each segment (by parent scene on DOTA, by image on DIOR-R; Python \texttt{random.Random(100)}), and rebuilds online history from an empty state. Formal split membership and zero-overlap verification uses \texttt{check\_split\_ids.py} calling the exact reordering function (an auxiliary audit script also ran independent NumPy permutations \texttt{1001}/\texttt{1002}/\texttt{1003} purely as a secondary consistency check). Redefining $S{=}\text{TP}[A(0)]\setminus\text{TP}[C(0)]$ per order replicates zero-reversal Native protection, DOTA high $q{=}30$ recovery vs.\ DIOR-R pre-cap residual, and large TrueBG@0.30 reductions (DOTA $23.48$ vs.\ $106.85$, $\Delta{=}{-}83.4$; DIOR-R $4.05$ vs.\ $59.08$, $\Delta{=}{-}55.0$). Note that the $82$ unrecovered DIOR-R targets after external cap removal under \texttt{order100} are distinct from the $82$ Stage-1-localized targets (out of $83$ cap-removed misses) logged on \texttt{s42}.

\begin{table}[ht]
  \caption{Fixed-member cross-order Native protection replication (\texttt{s42} vs.\ \texttt{order100}; $2{,}492$ DOTA / $16{,}900$ DIOR-R Native GTs; TrueBG@0.30 under default top-$300$ cap). $S{=}\text{TP}[A(0)]\setminus\text{TP}[C(0)]$ is redefined independently per order.}
  \label{tab:app_order100_native}
  \vskip 0.04in
  \centering
  \resizebox{\linewidth}{!}{%
  \begin{scriptsize}
  \begin{tabular}{lrrrrrrr}
    \toprule
    Dataset \& Order & $S$ / Rev & $\Delta\text{Rec}@q{=}0$ (pp) & $C(30)$ Recovery & Cap-Removed Recovery & Cap-Removed Residual & Dep $A$ / $C$ TrueBG@0.30 \\
    \midrule
    DOTA \texttt{s42} & 113 / 0 & $+4.535$ & 104/113 (92.04\%) & 107/113 (94.69\%) & 6 & 23.82 / 110.88 \\
    DOTA \texttt{order100} & 117 / 0 & $+4.695$ & 107/117 (91.45\%) & 110/117 (94.02\%) & 7 & 23.48 / 106.85 \\
    DIOR-R \texttt{s42} & 262 / 0 & $+1.550$ & 173/262 (66.03\%) & 179/262 (68.32\%) & 83 & 4.02 / 58.66 \\
    DIOR-R \texttt{order100} & 270 / 0 & $+1.598$ & 182/270 (67.41\%) & 188/270 (69.63\%) & 82 & 4.05 / 59.08 \\
    \bottomrule
  \end{tabular}
  \end{scriptsize}%
  }
\end{table}

\section{Complete Fixed-Capacity Reservation Tables}
\label{app:capacity}

\cref{tab:app_cap_dota,tab:app_cap_dior} report all $46$ available arm--condition rows from our fixed-capacity reservation audit across $q{=}0$ (original top-$300$), $q{=}30$ (fixed $300$ total outputs, reserving up to $30$ slots for Native boxes by replacing lowest-scoring Proxy outputs), proportional reservation $q_{\text{prop}}$ ($q{=}140$ on DOTA, $q{=}165$ on DIOR-R, proportional to Native class share), and full external cap removal (\texttt{relaxed\_ext}).

\textbf{Missing-arm handling and subset verification.} Prediction caches for $B$, $T_E$, and $M_O$ were saved only at $q{=}0$ (not under \texttt{relaxed\_ext}), so $q{=}30$, $q_{\text{prop}}$, and \texttt{relaxed\_ext} are evaluated on the five full-cache arms (\meth{Static}, $A$, $C$, $D$, $M_E$). On $B{-}D$, same-target recovery is measured conservatively on the $D$ side against $B(0)$-only Native GTs ($116/125$ DOTA and $246/366$ DIOR-R under $q{=}30$; $118/125$ and $250/366$ under \texttt{relaxed\_ext}), while $B$'s pre-cap binary coverage is verified via stage codes $4/5$ ($2{,}252/2{,}492$ on DOTA). On both datasets, $C_{q=30}$ is a strict subset of $C_{\text{relaxed\_ext}}$ with zero reverse misses ($|C_{q=30}\setminus C_{\text{relaxed\_ext}}|=0$). Proportional reservation $q_{\text{prop}}$ incurs noticeable Proxy recall drops on \meth{Static} and $A$ (e.g., DIOR-R \meth{Static} R@1 $59.67\%\!\to\!57.51\%$; $A$ $69.21\%\!\to\!68.34\%$), whereas $q{=}30$ keeps Proxy AP50 within $0.05$~pp for $A$ and $C$ (while on DOTA, \meth{Static} and $M_E$ drop by $0.235$ and $0.237$~pp, respectively).

\begin{table}[htbp]
  \caption{Complete DOTA-v1.0 \texttt{s42} deployment-segment ($3{,}875$ patches / $321$ scenes, $2{,}492$ Native GT, $35{,}653$ Proxy GT) fixed-capacity reservation table across all $23$ archived arm--condition rows ($q{=}0$, $q{=}30$, $q_{\text{prop}}{=}140$, and \texttt{relaxed\_ext}). Retrospective R@1/2/5 uses deployment-labeled retrospective sweeps.}
  \label{tab:app_cap_dota}
  \vskip 0.04in
  \centering
  \renewcommand{\arraystretch}{1.08}
  \resizebox{\linewidth}{!}{%
  \begin{scriptsize}
  \begin{tabular}{llrrrrrr}
    \toprule
    Condition & Arm & Native AP50 & Native TP & Native Rec\% & Proxy AP50 & TrueBG@0.30 & Reswept R@1 / 2 / 5 (\%) \\
    \midrule
    \multirow{8}{*}{$q{=}0$ (orig.\ cap $300$)} & \meth{Static} & 71.503 & 2,252 & 90.369 & 62.924 & 2.64 & 61.77 / 68.34 / 76.57 \\
    & $A$ (\meth{Exact}) & 71.228 & 2,236 & 89.727 & 68.204 & 23.82 & 60.12 / 64.43 / 73.46 \\
    & $B$ (Orth+Lock) & 71.123 & 2,229 & 89.446 & 67.244 & 26.79 & 60.06 / 64.49 / 73.53 \\
    & $C$ (Exact+Rel) & 68.917 & 2,123 & 85.193 & 68.877 & 110.88 & 60.82 / 64.95 / 72.64 \\
    & $D$ (\meth{Orth}) & 68.605 & 2,104 & 84.430 & 67.363 & 128.82 & 60.93 / 65.05 / 72.35 \\
    & $T_E$ (Iso.\ scale) & 68.995 & 2,113 & 84.791 & 67.843 & 142.94 & 59.37 / 64.05 / 73.20 \\
    & $M_E$ (Hist.\ mean) & 71.502 & 2,252 & 90.369 & 62.509 & 0.50 & 56.99 / 62.07 / 70.11 \\
    & $M_O$ (Hist.\ mean) & 71.504 & 2,252 & 90.369 & 62.679 & 1.30 & 55.95 / 60.54 / 67.97 \\
    \addlinespace[2pt]\midrule\addlinespace[2pt]
    \multirow{5}{*}{$q{=}30$ (fixed $300$)} & \meth{Static} & 71.502 & 2,252 & 90.369 & 62.689 & 2.62 & 61.22 / 67.76 / 75.95 \\
    & $A$ (\meth{Exact}) & 71.489 & 2,250 & 90.289 & 68.177 & 23.69 & 60.01 / 64.32 / 73.35 \\
    & $C$ (Exact+Rel) & 71.475 & 2,239 & 89.848 & 68.863 & 110.46 & 60.79 / 64.92 / 72.61 \\
    & $D$ (\meth{Orth}) & 71.465 & 2,238 & 89.807 & 67.355 & 128.34 & 60.92 / 65.04 / 72.35 \\
    & $M_E$ (Hist.\ mean) & 71.502 & 2,252 & 90.369 & 62.272 & 0.50 & 56.39 / 61.45 / 69.47 \\
    \addlinespace[2pt]\midrule\addlinespace[2pt]
    \multirow{5}{*}{$q_{\text{prop}}{=}140$ (fixed $300$)} & \meth{Static} & 71.500 & 2,252 & 90.369 & 61.451 & 2.59 & 58.03 / 64.59 / 72.67 \\
    & $A$ (\meth{Exact}) & 71.512 & 2,252 & 90.369 & 68.148 & 23.52 & 59.95 / 64.26 / 73.29 \\
    & $C$ (Exact+Rel) & 71.490 & 2,243 & 90.008 & 68.860 & 110.13 & 60.79 / 64.92 / 72.61 \\
    & $D$ (\meth{Orth}) & 71.477 & 2,241 & 89.928 & 67.353 & 128.07 & 60.92 / 65.04 / 72.35 \\
    & $M_E$ (Hist.\ mean) & 71.499 & 2,252 & 90.369 & 61.058 & 0.49 & 53.31 / 58.28 / 66.33 \\
    \addlinespace[2pt]\midrule\addlinespace[2pt]
    \multirow{5}{*}{\texttt{relaxed\_ext} (no ext.\ cap)} & \meth{Static} & 71.497 & 2,252 & 90.369 & 63.857 & 2.66 & 63.85 / 70.53 / 78.64 \\
    & $A$ (\meth{Exact}) & 71.510 & 2,252 & 90.369 & 69.093 & 27.04 & 62.41 / 66.80 / 75.55 \\
    & $C$ (Exact+Rel) & 71.489 & 2,243 & 90.008 & 69.862 & 130.80 & 63.13 / 67.32 / 74.85 \\
    & $D$ (\meth{Orth}) & 71.477 & 2,241 & 89.928 & 68.305 & 153.41 & 63.24 / 67.42 / 74.59 \\
    & $M_E$ (Hist.\ mean) & 71.497 & 2,252 & 90.369 & 63.366 & 0.52 & 59.27 / 64.20 / 72.20 \\
    \bottomrule
  \end{tabular}
  \end{scriptsize}%
  }
\end{table}

\begin{table}[htbp]
  \caption{Complete DIOR-R \texttt{s42} deployment-segment ($8{,}217$ images, $16{,}900$ Native GT, $69{,}648$ Proxy GT) fixed-capacity reservation table across all $23$ archived arm--condition rows ($q{=}0$, $q{=}30$, $q_{\text{prop}}{=}165$, and \texttt{relaxed\_ext}).}
  \label{tab:app_cap_dior}
  \vskip 0.04in
  \centering
  \renewcommand{\arraystretch}{1.08}
  \resizebox{\linewidth}{!}{%
  \begin{scriptsize}
  \begin{tabular}{llrrrrrr}
    \toprule
    Condition & Arm & Native AP50 & Native TP & Native Rec\% & Proxy AP50 & TrueBG@0.30 & Reswept R@1 / 2 / 5 (\%) \\
    \midrule
    \multirow{8}{*}{$q{=}0$ (orig.\ cap $300$)} & \meth{Static} & 77.824 & 14,900 & 88.166 & 56.460 & 0.15 & 59.67 / 65.51 / 72.10 \\
    & $A$ (\meth{Exact}) & 77.749 & 14,869 & 87.982 & 63.249 & 4.02 & 69.21 / 75.85 / 83.27 \\
    & $B$ (Orth+Lock) & 77.719 & 14,857 & 87.911 & 63.223 & 5.57 & 68.53 / 75.57 / 83.35 \\
    & $C$ (Exact+Rel) & 77.155 & 14,607 & 86.432 & 63.503 & 58.66 & 71.06 / 76.69 / 81.60 \\
    & $D$ (\meth{Orth}) & 76.804 & 14,491 & 85.746 & 63.244 & 72.83 & 70.50 / 76.26 / 81.28 \\
    & $T_E$ (Iso.\ scale) & 76.337 & 14,333 & 84.811 & 63.358 & 81.64 & 70.01 / 76.09 / 81.57 \\
    & $M_E$ (Hist.\ mean) & 77.823 & 14,899 & 88.160 & 59.844 & 0.16 & 64.17 / 72.31 / 80.35 \\
    & $M_O$ (Hist.\ mean) & 77.822 & 14,898 & 88.154 & 60.670 & 0.36 & 64.01 / 71.37 / 80.01 \\
    \addlinespace[2pt]\midrule\addlinespace[2pt]
    \multirow{5}{*}{$q{=}30$ (fixed $300$)} & \meth{Static} & 77.826 & 14,901 & 88.172 & 56.411 & 0.15 & 59.53 / 65.35 / 71.94 \\
    & $A$ (\meth{Exact}) & 77.827 & 14,896 & 88.142 & 63.202 & 4.02 & 69.09 / 75.73 / 83.13 \\
    & $C$ (Exact+Rel) & 77.653 & 14,806 & 87.609 & 63.479 & 58.49 & 71.03 / 76.62 / 81.53 \\
    & $D$ (\meth{Orth}) & 77.572 & 14,775 & 87.426 & 63.226 & 72.54 & 70.49 / 76.22 / 81.23 \\
    & $M_E$ (Hist.\ mean) & 77.826 & 14,901 & 88.172 & 59.802 & 0.16 & 64.15 / 72.29 / 80.26 \\
    \addlinespace[2pt]\midrule\addlinespace[2pt]
    \multirow{5}{*}{$q_{\text{prop}}{=}165$ (fixed $300$)} & \meth{Static} & 77.824 & 14,901 & 88.172 & 55.745 & 0.15 & 57.51 / 63.30 / 69.87 \\
    & $A$ (\meth{Exact}) & 77.825 & 14,900 & 88.166 & 62.944 & 4.00 & 68.34 / 74.94 / 82.31 \\
    & $C$ (Exact+Rel) & 77.655 & 14,813 & 87.651 & 63.480 & 58.47 & 71.03 / 76.62 / 81.53 \\
    & $D$ (\meth{Orth}) & 77.573 & 14,779 & 87.450 & 63.226 & 72.51 & 70.49 / 76.22 / 81.23 \\
    & $M_E$ (Hist.\ mean) & 77.824 & 14,901 & 88.172 & 59.132 & 0.16 & 62.38 / 70.26 / 78.15 \\
    \addlinespace[2pt]\midrule\addlinespace[2pt]
    \multirow{5}{*}{\texttt{relaxed\_ext} (no ext.\ cap)} & \meth{Static} & 77.824 & 14,901 & 88.172 & 56.530 & 0.15 & 59.88 / 65.75 / 72.31 \\
    & $A$ (\meth{Exact}) & 77.825 & 14,900 & 88.166 & 63.336 & 4.03 & 69.39 / 76.06 / 83.49 \\
    & $C$ (Exact+Rel) & 77.655 & 14,813 & 87.651 & 63.597 & 63.47 & 71.24 / 76.89 / 81.70 \\
    & $D$ (\meth{Orth}) & 77.573 & 14,779 & 87.450 & 63.334 & 79.22 & 70.68 / 76.45 / 81.34 \\
    & $M_E$ (Hist.\ mean) & 77.824 & 14,901 & 88.172 & 59.946 & 0.16 & 64.24 / 71.95 / 79.67 \\
    \bottomrule
  \end{tabular}
  \end{scriptsize}%
  }
\end{table}

\subsection{Stage-1 Capacity $2{\times}2$ Causal Intervention on DIOR-R \texttt{s42}}
\label{app:stage1_interv}
To test causally whether Stage-1 per-level candidate pruning drives the $83$ DIOR-R targets still missed by $C$ after external top-$300$ cap removal ($82$ localized to Stage~1 and $1$ to internal NMS/cap), we ran an independent $2{\times}2$ capacity intervention on DIOR-R \texttt{s42} arms $A$ and $C$ (distinct from the $A/B/C/D$ geometry $2{\times}2$). All four conditions share the identical \meth{Static} online history ($5{,}937$ \meth{CoCal} triggers) and identical single forward pass per image ($179.944$~ms/img mean) over the $8{,}217$ deployment images ($16{,}900$ Native GTs), with the external top-$300$ cap removed and external per-class rotated NMS ($\text{IoU}{=}0.30$) retained. We independently vary the Stage-1 per-level limit $K_\ell = \texttt{nms\_pre}\in\{2\text{k},10\text{k}\}$ and the internal post-NMS output cap $M = \texttt{max\_per\_img}\in\{2\text{k},10\text{k}\}$ (\cref{tab:app_stage1_interv}).

\begin{table}[ht]
  \caption{DIOR-R \texttt{s42} Stage-1 capacity $2{\times}2$ intervention ($8{,}217$ deployment images, $16{,}900$ Native GTs, external top-$300$ cap removed, shared forward pass and online history). Columns separate locked-target recovery (same $82$ Stage-1 / $83$ cap-removed / $262$ $S$ targets) from full $16{,}900$-GT net TP shifts. Paired $95\%$ CIs use $2{,}000$ image bootstrap draws (seed \texttt{20260161}).}
  \label{tab:app_stage1_interv}
  \vskip 0.04in
  \centering
  \resizebox{\linewidth}{!}{%
  \begin{scriptsize}
  \begin{tabular}{lrrrrrrr}
    \toprule
    Config ($K_\ell$ / $M$) & $C$ Rec.\ / $82$ Stage-1 & $C$ Rec.\ / $83$ Unrec. & $C$ Hit / $262$ $S$ & $C$ Full TP & $C$ Net vs.\ $E_0$ (Out-83) & Same-Config $A{-}C$ TP ($\Delta$Rec\%, 95\% CI) \\
    \midrule
    $E_0$ ($2\text{k}$ / $2\text{k}$) & 0 (0.00\%) & 0 (0.00\%) & 179 (68.32\%) & 14,813 & 0 (0) & 87 ($+0.515$ [$+0.358, +0.711$]) \\
    $E_2$ ($2\text{k}$ / $10\text{k}$) & 0 (0.00\%) & 0 (0.00\%) & 179 (68.32\%) & 14,813 & 0 (0) & 87 ($+0.515$ [$+0.358, +0.711$]) \\
    $E_1$ ($10\text{k}$ / $2\text{k}$) & \textbf{77 (93.90\%)} & \textbf{78 (93.98\%)} & 257 (98.09\%) & 14,886 & $+73$ ($-5$) & 15 ($+0.089$ [$+0.029, +0.165$]) \\
    $E_3$ ($10\text{k}$ / $10\text{k}$) & \textbf{80 (97.56\%)} & \textbf{81 (97.59\%)} & 260 (99.24\%) & 14,896 & $+83$ ($+2$) & 5 ($+0.030$ [$+0.000, +0.060$]) \\
    \bottomrule
  \end{tabular}
  \end{scriptsize}%
  }
\end{table}

\textbf{Single-factor decoupling and remaining targets.} Raising only the internal post-NMS cap ($E_2$) recovers $0/82$ Stage-1 targets and leaves $C$'s full Native TP unchanged ($14{,}813$), ruling out internal output truncation as the primary bottleneck. Raising only Stage-1 per-level capacity ($E_1$) recovers $77/82$ ($93.90\%$) Stage-1 targets and $78/83$ ($93.98\%$) cap-removed misses ($+73$ full-set net TP, with $-5$ net change outside the $83$ targets while $A$ moves $14{,}900\!\to\!14{,}901$), cutting the $A{-}C$ gap from $87$ to $15$ TP ($+0.089$~pp). Joint expansion ($E_3$) recovers $80/82$ ($97.56\%$) Stage-1 targets ($81/83$, $260/262{=}99.24\%$, $+83$ full-set net TP, $+2$ outside the $83$) and substantially narrows the $A{-}C$ gap to $5$ TP ($+0.030$~pp $[0.000, 0.060]$). The $3$ additional targets recovered from $E_1$ to $E_3$ ($77\!\to\!80$) all occur in a single dense \cls{Harbor} image; the $2$ targets still unrecovered under $E_3$ have no archived pre-truncation rank.

\textbf{Cap-removed TrueBG@0.05 and decode-time cost (distinct from TrueBG@0.30).} Because this intervention removes the external top-$300$ cap, background predictions are measured at score floor $0.05$ with max rotated OpenCV IoU $<0.10$ against all GTs (\textbf{TrueBG@0.05}), which is not directly comparable to the top-$300$ TrueBG@0.30 values in \cref{tab:native}, \cref{tab:app_cap_dota,tab:app_cap_dior}, or \texttt{order100}. Expanding $C$ from $E_0$ to $E_3$ raises TrueBG@0.05 from $445.89$ to $793.87$/img ($+347.98$), total post-NMS boxes from $500.53$ to $864.03$/img, and decode time from $732.07$ to $876.92$~ms/img ($+144.85$~ms/img). Under same-capacity $E_3$, $C$ still emits $793.87$ vs.\ $46.46$/img TrueBG@0.05 for $A$ ($17.1\times$), $864.03$ vs.\ $92.06$/img total boxes, and $876.92$ vs.\ $574.20$~ms/img decode time ($+302.72$~ms/img); decode time is reported separately from the shared $179.944$~ms/img forward pass and end-to-end latency in Appendix~\ref{app:repro}.

\textbf{Stage-1 top-$2{,}000$ candidate-pool composition.} Logging raw pre-Stage-1 head outputs for arm $C$ confirms that $82/82$ Stage-1 targets had raw head hits before truncation ($81$ at FPN \texttt{lvl=0}, $1$ at \texttt{lvl=1}). Weighted across the $82$ targets at their best hit level, the top-$2{,}000$ slots contain on average $1{,}957.96$ Proxy candidates ($97.90\%$) and $42.04$ Native candidates ($2.10\%$), with Proxy TrueBG occupying $1{,}512.34/2{,}000$ ($75.62\%$). Deduplicating by unique $(\text{img\_id}, \text{lvl})$ pairs ($n{=}51$) gives $1{,}956.00$ Proxy ($97.80\%$), $44.00$ Native ($2.20\%$), and $1{,}521.98$ Proxy TrueBG ($76.10\%$). These proportions describe the candidate-pool composition at affected levels; the causal identification of the bottleneck comes from the $2{\times}2$ capacity intervention in \cref{tab:app_stage1_interv}.

\subsection{Qualitative Aerial Case Gallery (Success and Failure Modes)}
\label{app:gallery}
\begin{figure}[htbp]
  \centering
  \includegraphics[width=\linewidth]{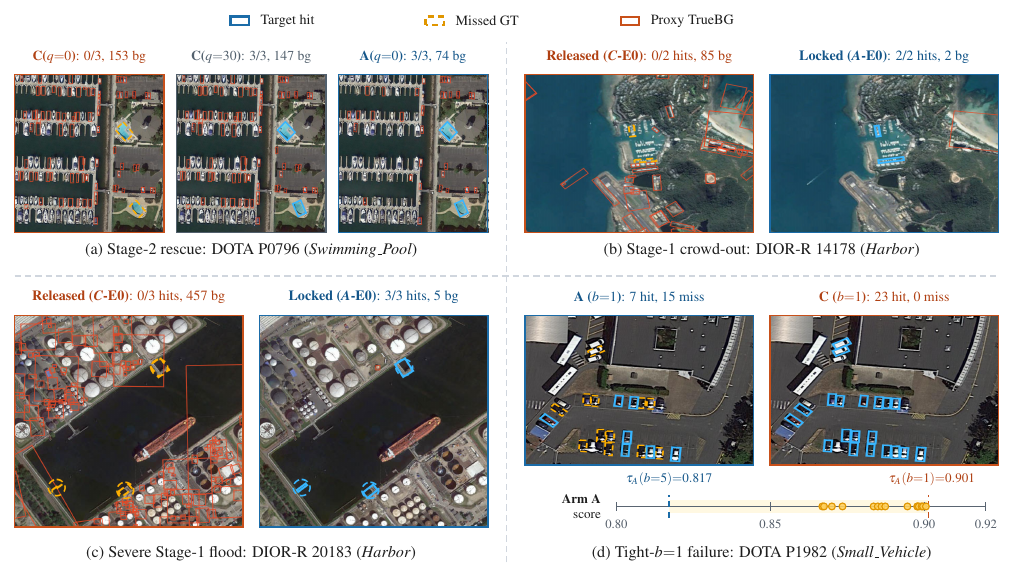}
  \vskip -0.05in
  \caption{Real aerial qualitative gallery across success and failure modes.
  \textbf{(a) Case~1 (Stage-2 final-cap rescue, DOTA-v1.0 \texttt{P0796\_\_1024\_\_0\_\_\_824}, \cls{Swimming\_Pool}, \texttt{gt\_idx} $\{29,30,31\}$, display $\ge 0.25$):} under $q{=}0$, $C$ misses $3/3$ targets with $153$ Proxy TrueBG boxes; reserving $q{=}30$ slots recovers all $3/3$ targets ($0.667/0.669/0.434$) while leaving $147$ TrueBG boxes, whereas projection-locked $A(q{=}0)$ retains all $3/3$ targets ($0.667/0.669/0.471$) with $74$ TrueBG boxes.
  \textbf{(b) Case~2 (Stage-1 crowd-out, DIOR-R \texttt{14178}, \cls{Harbor}, \texttt{gt\_idx} $\{3,7\}$, $E_0$ \texttt{relaxed\_ext}, display $\ge 0.20$):} even without the external top-$300$ cap, $C$ misses $2/2$ targets ($85$ displayed TrueBG, $476$ at $0.05$) while $A$ retains $2/2$ ($0.084/0.078$; $2$ displayed TrueBG, $22$ at $0.05$).
  \textbf{(c) Case~3 (Severe Stage-1 flood, DIOR-R \texttt{20183}, \cls{Harbor}, \texttt{gt\_idx} $\{162,166,168\}$, $E_0$ \texttt{relaxed\_ext}, display $\ge 0.30$):} $C$ emits $457$ displayed Proxy TrueBG boxes ($640$ at $0.05$) and misses all $3/3$ targets---all three also remain missed under $E_1$ and require joint expansion $E_3$ in $C$---whereas $A$ detects $3/3$ ($0.088/0.101/0.109$) with $5$ displayed TrueBG ($141$ at $0.05$).
  \textbf{(d) Case~4 (Tight-$b{=}1$ threshold-lag failure, DOTA-v1.0 \texttt{P1982\_\_1024\_\_824\_\_\_824}, \cls{Small\_Vehicle} $16$--$32$~px, $15$ lagged \texttt{gt\_idx} in $\{12\text{--}47\}$, retrospective $b{=}1$, $q{=}0$):} both arms emit $0$ TrueBG above threshold, but $A$ ($\tau_A(b{=}1){=}0.9013$) retains $7$ detections above threshold while $15$ covered strict-TP vehicles ($0.8669$--$0.9005$) fall below $\tau_A(b{=}1)$ yet well above $\tau_A(b{=}5){=}0.817$ (bottom score axis), whereas $C$ ($\tau_C(b{=}1){=}0.9917$) passes all $23$ hits ($0.9919$--$0.9958$).}
  \label{fig:app_gallery}
\end{figure}

\cref{fig:app_gallery} visualizes real archived \meth{OpenRSD} predictions across all four regimes analyzed in the main text: a Stage-2 final-cap rescue on DOTA-v1.0, two Stage-1 per-level crowd-out scenes on DIOR-R (including a severe flood where $E_1$ alone still misses all three targets), and a tight-budget ($b{=}1$) threshold-lag failure mode on DOTA-v1.0 \cls{Small\_Vehicle}. All bounding boxes are rendered directly from archived experimental predictions without synthetic box editing; complete image identifiers, target indices, filter settings, and display thresholds are logged in \texttt{figures/assets/case\_metadata.json} and reproduced by \texttt{scripts/render\_real\_cases.py}.

\section{Statistical Protocol, Calibration Replay, and Multi-Seed Deployment}
\label{app:calibration}

\subsection{Bootstrap Conditioning, Pre-Completion Lock, and Budget Interactions}
The \texttt{s42} attribution and reservation analyses use $2{,}000$ paired bootstrap draws \citep{efron1993bootstrap} (seed \texttt{20260161}) over $321$ DOTA deployment scenes or $8{,}217$ DIOR-R deployment images, conditional on the observed online trajectory and calibration split. Pointwise percentile intervals use $95\%$ coverage. Retrospective sweeps reselect the threshold in every draw with tied scores grouped atomically, whereas frozen thresholds remain fixed. The DIOR-R analysis protocol was frozen prior to evaluating the $8{,}217$-image deployment split. \cref{tab:app_interaction} reports primary contrasts for $I{=}\Delta(5){-}\Delta(1)$, and \cref{fig:budget} reports $J{=}I(30){-}I(0)$.

\begin{table}[ht]
  \caption{Deployment-labeled retrospective sweep and calibration-only frozen deployment budget interactions $I{=}\Delta(5){-}\Delta(1)$ across $q\in\{0,30,q_{\text{prop}}\}$ on \texttt{s42} deployment segments. Frozen $4$-corner compliance requires both compared arms to pass integer FP caps at both $b{=}1$ and $b{=}5$.}
  \label{tab:app_interaction}
  \vskip 0.04in
  \centering
  \resizebox{\linewidth}{!}{%
  \begin{scriptsize}
  \begin{tabular}{lllcrrrr}
    \toprule
    Dataset & Policy & Pair & 4-Corner Pass? & $\Delta(1)$ (pp) & $\Delta(5)$ (pp) & $I{=}\Delta(5){-}\Delta(1)$ (pp) & 95\% CI (pp) \\
    \midrule
    \multirow{10}{*}{\textbf{DOTA-v1.0}} & Retrospective & $A{-}C$ ($q{=}0$) & N/A (dep.\ lbls) & $-0.704$ & $+0.819$ & $+1.523$ & $[+0.116, +3.183]$ \\
    & Retrospective & $B{-}D$ ($q{=}0$) & N/A (dep.\ lbls) & $-0.867$ & $+1.175$ & $+2.042$ & $[+0.528, +3.789]$ \\
    & Retrospective & $A{-}C$ ($q{=}30$) & N/A (dep.\ lbls) & $-0.777$ & $+0.746$ & $+1.523$ & $[+0.115, +3.183]$ \\
    & Retrospective & $A{-}C$ ($q_{\text{prop}}$) & N/A (dep.\ lbls) & $-0.844$ & $+0.679$ & $+1.523$ & $[+0.115, +3.183]$ \\
    & Frozen $K0$ & $A{-}C$ ($q{=}0$) & No & $-2.227$ & $+0.135$ & $+2.362$ & $[+0.777, +4.204]$ \\
    & Frozen $K1_{0.5}$ & $A{-}C$ ($q{=}0$) & \textbf{Yes} & $-2.210$ & $-0.853$ & $+1.358$ & $[-0.151, +2.861]$ \\
    & Frozen $K1_{0.5}$ & $A{-}C$ ($q{=}30$) & \textbf{Yes} & $-2.278$ & $-0.920$ & $+1.358$ & $[-0.154, +2.866]$ \\
    & Frozen $K1_{0.8}$ & $A{-}C$ ($q{=}0$) & No & $-2.238$ & $-0.084$ & $+2.154$ & $[+0.779, +3.719]$ \\
    & Frozen $K1_{0.8}$ & $A{-}C$ ($q{=}30$) & No & $-2.300$ & $-0.151$ & $+2.148$ & $[+0.775, +3.697]$ \\
    & Frozen $K3$ & $A{-}C$ ($q{=}0$) & No & $-1.198$ & $-0.070$ & $+1.128$ & $[-1.004, +3.425]$ \\
    \midrule
    \multirow{10}{*}{\textbf{DIOR-R}} & Retrospective & $A{-}C$ ($q{=}0$) & N/A (dep.\ lbls) & $-1.846$ & $+1.664$ & $+3.511$ & $[+2.138, +4.923]$ \\
    & Retrospective & $B{-}D$ ($q{=}0$) & N/A (dep.\ lbls) & $-1.970$ & $+2.078$ & $+4.047$ & $[+2.676, +5.495]$ \\
    & Retrospective & $A{-}C$ ($q{=}30$) & N/A (dep.\ lbls) & $-1.941$ & $+1.602$ & $+3.544$ & $[+2.179, +4.921]$ \\
    & Retrospective & $A{-}C$ ($q_{\text{prop}}$) & N/A (dep.\ lbls) & $-2.694$ & $+0.783$ & $+3.476$ & $[+2.116, +4.854]$ \\
    & Frozen $K0$ & $A{-}C$ ($q{=}0$) & No & $-2.610$ & $+1.660$ & $+4.270$ & $[+2.854, +5.767]$ \\
    & Frozen $K1_{0.5}$ & $A{-}C$ ($q{=}0$) & \textbf{Yes} & $-2.594$ & $+0.112$ & $+2.706$ & $[+1.515, +3.883]$ \\
    & Frozen $K1_{0.5}$ & $A{-}C$ ($q{=}30$) & \textbf{Yes} & $-2.625$ & $+0.072$ & $+2.696$ & $[+1.508, +3.871]$ \\
    & Frozen $K1_{0.8}$ & $A{-}C$ ($q{=}0$) & \textbf{Yes} & $-2.918$ & $+1.286$ & $+4.204$ & $[+2.790, +5.684]$ \\
    & Frozen $K1_{0.8}$ & $A{-}C$ ($q{=}30$) & \textbf{Yes} & $-3.004$ & $+1.219$ & $+4.223$ & $[+2.817, +5.689]$ \\
    & Frozen $K3$ & $A{-}C$ ($q{=}0$) & No & $-0.798$ & $+1.566$ & $+2.365$ & $[+0.990, +3.850]$ \\
    \bottomrule
  \end{tabular}
  \end{scriptsize}%
  }
\end{table}

\subsection{Multi-Seed Fair Calibration Replay ($K0$--$K5$)}
We compared \meth{Exact~r8} and \meth{Orth~r8} across $12$ primary cells (DOTA seeds \texttt{s42}, \texttt{s100}, \texttt{s2026} and full DIOR-R \texttt{s42}, each at $b\!\in\!\{1,2,5\}$) using $2{,}000$ paired bootstrap draws per split (seed \texttt{20260101}). All $192$ Platt fits converged. At $b{=}1$, DOTA \texttt{s100} reached $5.99$~FP/patch with frozen \meth{Orth+Platt}, while the retrospective \meth{Exact} advantage was $+9.22$ $[+5.46,+11.86]$~pp. At $b{=}1$ on DIOR-R \texttt{s42} excluding \cls{Storage\_Tank} (Ex-ST), both arms passed $b{=}1$ under $K1_{0.8}$ ($+4.68$ $[+3.95,+5.52]$~pp). Under $K4$, both exceeded budget ($1.044$ and $1.105$~FP/image for \meth{Exact} and \meth{Orth}), so the observed $+1.10$~pp gap is descriptive rather than strictly budget-compliant. Proxy recalibration leaves Native AP50 unchanged: Native AP50 loss relative to \meth{Static} ranged from $1.02$ to $2.90$~pp for \meth{Orth} and was at most $0.27$~pp for \meth{Exact}. For frozen policies, paired intervals condition on the fitted calibration parameters. \cref{tab:app_calib_replay} reports the frozen recall difference only for pairs satisfying the budget, whereas the retrospective comparison reselects each threshold on the deployment split (for example, $K4$'s $9/12$ wins and $+2.37$~pp mean gain reflect cross-budget retrospective \meth{Exact} vs.\ \meth{Orth} resweeps, whereas strict frozen both-pass compliance occurs in only $1/12$ cell at $+0.04$~pp).

\begin{table}[ht]
  \caption{Multi-seed fair calibration replay across the $12$ primary cells (DOTA $3$ seeds + full DIOR-R \texttt{s42}, $b\!\in\!\{1,2,5\}$; \meth{Exact~r8} vs.\ \meth{Orth~r8}). $K5_{\text{oracle}}$ uses deployment labels (diagnostic upper bound only, CIs omitted).}
  \label{tab:app_calib_replay}
  \vskip 0.04in
  \centering
  \resizebox{\linewidth}{!}{%
  \begin{scriptsize}
  \begin{tabular}{lccc}
    \toprule
    Calibrator & Exact Lower Realized FP & Frozen Both-Pass Cells (Exact Wins / Mean $\Delta$Rec) & Retrospective Same-Budget (Exact Wins / Sig$+$ / Mean $\Delta$Rec) \\
    \midrule
    $K0$ (raw calibration) & \textbf{12/12} & 0/12 (N/A) & 3/12 (2 sig$+$, $-0.73$~pp) \\
    $K1_{0.5}$ (conservative $0.5b$) & \textbf{12/12} & 12/12 (1 win, $-2.36$~pp) & 3/12 (2 sig$+$, $-0.73$~pp) \\
    $K1_{0.8}$ (conservative $0.8b$) & \textbf{11/12} & 5/12 (2 wins, $-0.54$~pp) & 3/12 (2 sig$+$, $-0.73$~pp) \\
    $K2$ (second-half threshold) & \textbf{9/12} & 0/12 (N/A) & 3/12 (2 sig$+$, $-0.73$~pp) \\
    $K3$ (split classwise shift) & \textbf{9/12} & 0/12 (N/A) & 3/12 (2 sig$+$, $-0.56$~pp) \\
    $K4$ (split classwise Platt) & \textbf{9/12} & 1/12 (1 win, $+0.04$~pp) & \textbf{9/12} (7 sig$+$, $+2.37$~pp) \\
    $K5_{\text{frozen}}$ (cal.\ per-class DP) & \textbf{10/12} & 0/12 (N/A) & --- \\
    $K5_{\text{oracle}}$ (dep.\ upper bound) & 4/12 & N/A (oracle) & --- \\
    \bottomrule
  \end{tabular}
  \end{scriptsize}%
  }
\end{table}

\subsection{Multi-Seed $K0$ Frozen Deployment, Ex-ST, and Warmup-Trimming Diagnostic}
\cref{tab:app_dior_k0,tab:app_dota_k0} archive the full $K0$ multi-seed frozen-threshold splits with exact positive Proxy GT denominators (Full / Ex-ST, Cal $\to$ Dep): DIOR \texttt{s42} $30{,}491$ ($22{,}599$) $\to$ $69{,}648$ ($54{,}179$), DIOR \texttt{s100} $6{,}476$ ($5{,}515$) $\to$ $17{,}107$ ($12{,}536$), DIOR \texttt{s2026} $8{,}611$ ($6{,}921$) $\to$ $16{,}308$ ($12{,}540$), DOTA \texttt{s42} $16{,}635$ ($15{,}030$) $\to$ $35{,}653$ ($32{,}518$), DOTA \texttt{s100} $19{,}384$ ($18{,}105$) $\to$ $32{,}904$ ($29{,}443$), and DOTA \texttt{s2026} $14{,}907$ ($13{,}339$) $\to$ $37{,}381$ ($34{,}209$). Status markers denote \passmk\ strict ($\text{FP}\!\le\!b$), \tolmk\ $+10\%$ tolerance ($b\!<\!\text{FP}\!\le\!1.10b$), and \failmk\ exceeding $+10\%$. \cref{tab:app_warmup} tests removing the first $W\in\{0,200,500\}$ cold-start calibration frames. On DIOR-R, $W{=}200$ improves \meth{Exact~r8} strict compliance ($3/9\!\to\!5/9$) and $+10\%$ compliance ($8/9\!\to\!9/9$, max overshoot $+8.8\%$ from $2.175/2.0$), whereas on DOTA-v1.0 trimming worsens worst-case overshoot ($+57.9\%\!\to\!+88.6\%\!\to\!+124.7\%$), indicating that cross-scene density shift rather than cold start dominates DOTA threshold transfer.

\begin{table}[htbp]
  \caption{Multi-seed DIOR-R $K0$ frozen deployment (Full vocabulary, $b\!\in\!\{0.5,1,2,5\}$~FP/img; \texttt{Frozen $\tau$ | Realized FP / Recall\% Status}).}
  \label{tab:app_dior_k0}
  \vskip 0.04in
  \centering
  \renewcommand{\arraystretch}{1.10}
  \resizebox{\linewidth}{!}{%
  \setlength{\tabcolsep}{4pt}
  \begin{scriptsize}
  \begin{tabular}{llrrrr}
    \toprule
    Split (Cal $\to$ Dep) & Method (Dep HM) & $b = 0.5$ & $b = 1.0$ & $b = 2.0$ & $b = 5.0$ \\
    \midrule
    \multirow{4}{*}{\textbf{DIOR \texttt{s42}} ($3521\!\to\!8217$)} & \meth{Static} (65.44) & 0.3134 $|$ 0.502 / 51.63\% \tolmk & 0.2300 $|$ 0.955 / 59.23\% \passmk & 0.1675 $|$ 1.890 / 65.07\% \passmk & 0.1006 $|$ 4.889 / 71.92\% \passmk \\
    & \meth{TDA-adapted} (66.99) & 0.3546 $|$ 0.490 / 54.74\% \passmk & 0.2407 $|$ 0.948 / 62.23\% \passmk & 0.1625 $|$ 1.889 / 68.02\% \passmk & 0.0968 $|$ 4.717 / 74.43\% \passmk \\
    & \meth{Orth r8} (69.35) & 0.9864 $|$ 0.620 / 64.02\% \failmk & 0.9729 $|$ 1.149 / 71.80\% \failmk & 0.9474 $|$ 2.255 / 77.03\% \failmk & 0.8775 $|$ 5.611 / 81.83\% \failmk \\
    & \textbf{\meth{Exact r8} (69.75)} & 0.7623 $|$ 0.558 / 62.28\% \failmk & 0.6513 $|$ 1.066 / 69.89\% \tolmk & 0.5159 $|$ 2.209 / 76.75\% \failmk & 0.3245 $|$ 5.403 / 83.76\% \tolmk \\
    \addlinespace[2pt]\midrule\addlinespace[2pt]
    \multirow{4}{*}{\textbf{DIOR \texttt{s100}} ($900\!\to\!2100$)} & \meth{Static} (66.14) & 0.3018 $|$ 0.536 / 48.28\% \tolmk & 0.2193 $|$ 1.081 / 57.22\% \tolmk & 0.1599 $|$ 2.136 / 63.72\% \tolmk & 0.0998 $|$ 4.832 / 70.54\% \passmk \\
    & \meth{TDA-adapted} (67.76) & 0.3523 $|$ 0.543 / 53.83\% \tolmk & 0.2392 $|$ 1.048 / 61.49\% \tolmk & 0.1593 $|$ 2.148 / 67.84\% \tolmk & 0.0950 $|$ 5.027 / 74.01\% \tolmk \\
    & \meth{Orth r8} (70.12) & 0.9831 $|$ 0.659 / 69.12\% \failmk & 0.9672 $|$ 1.322 / 76.85\% \failmk & 0.9332 $|$ 2.832 / 81.49\% \failmk & 0.8522 $|$ 6.878 / 85.22\% \failmk \\
    & \textbf{\meth{Exact r8} (70.55)} & 0.7960 $|$ 0.398 / 59.00\% \passmk & 0.6663 $|$ 0.983 / 68.87\% \passmk & 0.5186 $|$ 2.091 / 77.61\% \tolmk & 0.3290 $|$ 5.195 / 85.23\% \tolmk \\
    \addlinespace[2pt]\midrule\addlinespace[2pt]
    \multirow{4}{*}{\textbf{DIOR \texttt{s2026}} ($900\!\to\!2100$)} & \meth{Static} (66.07) & 0.3002 $|$ 0.582 / 52.86\% \failmk & 0.2208 $|$ 1.071 / 60.74\% \tolmk & 0.1651 $|$ 1.986 / 66.44\% \passmk & 0.1018 $|$ 4.754 / 73.00\% \passmk \\
    & \meth{TDA-adapted} (67.96) & 0.3520 $|$ 0.551 / 57.19\% \failmk & 0.2375 $|$ 1.103 / 65.27\% \failmk & 0.1669 $|$ 1.979 / 70.23\% \passmk & 0.0992 $|$ 4.904 / 76.10\% \passmk \\
    & \meth{Orth r8} (69.90) & 0.9858 $|$ 0.658 / 64.53\% \failmk & 0.9719 $|$ 1.148 / 74.19\% \failmk & 0.9465 $|$ 2.183 / 79.94\% \tolmk & 0.8787 $|$ 5.207 / 84.23\% \tolmk \\
    & \textbf{\meth{Exact r8} (70.35)} & 0.7735 $|$ 0.585 / 63.13\% \failmk & 0.6728 $|$ 1.051 / 70.32\% \tolmk & 0.5520 $|$ 1.882 / 76.15\% \passmk & 0.3504 $|$ 4.818 / 83.70\% \passmk \\
    \bottomrule
  \end{tabular}
  \end{scriptsize}%
  }
\end{table}

\begin{table}[htbp]
  \caption{Multi-seed DOTA-v1.0 $K0$ scene-grouped frozen deployment ($458$ scenes: $137\!\to\!321$, $b\!\in\!\{0.5,1,2,5\}$~FP/patch; \texttt{Frozen $\tau$ | Realized FP / Recall\% Status}).}
  \label{tab:app_dota_k0}
  \vskip 0.04in
  \centering
  \renewcommand{\arraystretch}{1.10}
  \resizebox{\linewidth}{!}{%
  \setlength{\tabcolsep}{4pt}
  \begin{scriptsize}
  \begin{tabular}{llrrrr}
    \toprule
    Split (Cal $\to$ Dep Patches) & Method (Dep HM) & $b = 0.5$ & $b = 1.0$ & $b = 2.0$ & $b = 5.0$ \\
    \midrule
    \multirow{4}{*}{\textbf{DOTA \texttt{s42}} ($1422\!\to\!3875$)} & \meth{Static} (66.94) & 0.4664 $|$ 0.320 / 52.96\% \passmk & 0.4012 $|$ 0.717 / 59.12\% \passmk & 0.3390 $|$ 1.711 / 66.81\% \passmk & 0.2330 $|$ 7.256 / 79.18\% \failmk \\
    & \meth{TDA-adapted} (\textbf{70.27}) & 0.6742 $|$ 0.228 / 50.54\% \passmk & 0.6078 $|$ 0.549 / 57.51\% \passmk & 0.5193 $|$ 1.824 / 66.44\% \passmk & 0.3485 $|$ 7.203 / 78.07\% \failmk \\
    & \meth{Orth r8} (67.97) & 0.9961 $|$ 0.658 / 58.77\% \failmk & 0.9931 $|$ 1.780 / 64.26\% \failmk & 0.9884 $|$ 3.723 / 69.62\% \failmk & 0.9717 $|$ 8.707 / 79.24\% \failmk \\
    & \textbf{\meth{Exact r8}} (69.69) & 0.9227 $|$ 0.433 / 55.93\% \passmk & 0.8945 $|$ 1.267 / 61.39\% \failmk & 0.8560 $|$ 3.038 / 68.03\% \failmk & 0.7498 $|$ 7.893 / 79.37\% \failmk \\
    \addlinespace[2pt]\midrule\addlinespace[2pt]
    \multirow{4}{*}{\textbf{DOTA \texttt{s100}} ($1681\!\to\!3616$)} & \meth{Static} (65.06) & 0.4230 $|$ 0.657 / 55.45\% \failmk & 0.3779 $|$ 1.129 / 60.03\% \failmk & 0.3304 $|$ 1.968 / 66.18\% \passmk & 0.2549 $|$ 5.275 / 75.76\% \tolmk \\
    & \meth{TDA-adapted} (68.12) & 0.6420 $|$ 0.495 / 53.50\% \passmk & 0.5843 $|$ 0.947 / 59.89\% \passmk & 0.5135 $|$ 2.152 / 66.86\% \tolmk & 0.3785 $|$ 6.164 / 75.89\% \failmk \\
    & \meth{Orth r8} (68.79) & 0.9953 $|$ 0.618 / 58.10\% \failmk & 0.9927 $|$ 1.284 / 63.24\% \failmk & 0.9887 $|$ 2.563 / 68.57\% \failmk & 0.9769 $|$ 5.996 / 76.65\% \failmk \\
    & \textbf{\meth{Exact r8} (69.34)} & 0.9103 $|$ 0.610 / 56.14\% \failmk & 0.8845 $|$ 1.248 / 60.91\% \failmk & 0.8535 $|$ 2.451 / 66.23\% \failmk & 0.7804 $|$ 5.663 / 75.14\% \failmk \\
    \addlinespace[2pt]\midrule\addlinespace[2pt]
    \multirow{4}{*}{\textbf{DOTA \texttt{s2026}} ($1711\!\to\!3586$)} & \meth{Static} (67.87) & 0.4190 $|$ 0.700 / 56.33\% \failmk & 0.3659 $|$ 1.406 / 63.80\% \failmk & 0.3154 $|$ 2.555 / 72.02\% \failmk & 0.2631 $|$ 4.513 / 78.40\% \passmk \\
    & \meth{TDA-adapted} (69.38) & 0.5734 $|$ 1.030 / 61.83\% \failmk & 0.5035 $|$ 2.058 / 70.42\% \failmk & 0.4577 $|$ 3.091 / 73.86\% \failmk & 0.3731 $|$ 5.344 / 78.26\% \tolmk \\
    & \meth{Orth r8} (\textbf{70.72}) & 0.9932 $|$ 0.973 / 61.86\% \failmk & 0.9902 $|$ 1.682 / 66.85\% \failmk & 0.9861 $|$ 2.675 / 69.88\% \failmk & 0.9755 $|$ 5.086 / 74.72\% \tolmk \\
    & \textbf{\meth{Exact r8}} (70.60) & 0.8973 $|$ 0.776 / 56.86\% \failmk & 0.8760 $|$ 1.295 / 61.33\% \failmk & 0.8512 $|$ 2.109 / 66.98\% \tolmk & 0.7869 $|$ 4.539 / 75.60\% \passmk \\
    \bottomrule
  \end{tabular}
  \end{scriptsize}%
  }
\end{table}

\begin{table}[ht]
  \caption{Post-warmup calibration trimming (\meth{Exact~r8}, Full vocabulary, $b\!\in\!\{1,2,5\}$; dropping first $W\!\in\!\{0,200,500\}$ calibration frames; bold FP satisfies strict $\le b$; overshoots computed from unrounded 3-decimal FPs).}
  \label{tab:app_warmup}
  \vskip 0.04in
  \centering
  \resizebox{\linewidth}{!}{%
  \begin{scriptsize}
  \begin{tabular}{lccc}
    \toprule
    Dataset \& Split & $W = 0$ ($b{=}1$ / $2$ / $5$) & $W = 200$ ($b{=}1$ / $2$ / $5$) & $W = 500$ ($b{=}1$ / $2$ / $5$) \\
    \midrule
    \textbf{DIOR \texttt{s42}} & 1.07/69.9\% $\cdot$ 2.21/76.8\% $\cdot$ 5.40/83.8\% & 1.06/69.8\% $\cdot$ 2.18/76.6\% $\cdot$ 5.27/83.6\% & 1.08/70.0\% $\cdot$ 2.19/76.6\% $\cdot$ 5.30/83.7\% \\
    \textbf{DIOR \texttt{s100}} & \textbf{0.98}/68.9\% $\cdot$ 2.09/77.6\% $\cdot$ 5.20/85.2\% & \textbf{0.89}/67.8\% $\cdot$ \textbf{1.92}/76.6\% $\cdot$ \textbf{4.87}/84.7\% & \textbf{0.94}/68.4\% $\cdot$ 2.07/77.5\% $\cdot$ 5.46/85.5\% \\
    \textbf{DIOR \texttt{s2026}} & 1.05/70.3\% $\cdot$ \textbf{1.88}/76.2\% $\cdot$ \textbf{4.82}/83.7\% & 1.01/69.9\% $\cdot$ \textbf{1.80}/75.8\% $\cdot$ \textbf{4.69}/83.6\% & \textbf{0.97}/69.4\% $\cdot$ \textbf{1.79}/75.7\% $\cdot$ \textbf{4.84}/83.7\% \\
    \midrule
    \textbf{DOTA \texttt{s42}} & 1.27/61.4\% $\cdot$ 3.04/68.0\% $\cdot$ 7.89/79.4\% & 1.43/62.1\% $\cdot$ 3.65/69.9\% $\cdot$ 9.43/81.8\% & 1.87/63.9\% $\cdot$ 4.09/71.1\% $\cdot$ 9.17/81.4\% \\
    \textbf{DOTA \texttt{s100}} & 1.25/60.9\% $\cdot$ 2.45/66.2\% $\cdot$ 5.66/75.1\% & 1.26/60.9\% $\cdot$ 2.39/66.0\% $\cdot$ 5.39/74.4\% & 1.83/63.7\% $\cdot$ 3.29/69.0\% $\cdot$ 6.89/77.6\% \\
    \textbf{DOTA \texttt{s2026}} & 1.30/61.3\% $\cdot$ 2.11/67.0\% $\cdot$ \textbf{4.54}/75.6\% & 1.32/61.5\% $\cdot$ 2.09/66.9\% $\cdot$ \textbf{4.41}/75.4\% & 2.25/67.8\% $\cdot$ 3.87/74.1\% $\cdot$ 6.36/78.8\% \\
    \bottomrule
  \end{tabular}
  \end{scriptsize}%
  }
\end{table}

\subsection{Fixed-Member Cross-Order Budget Replication (\texttt{order100})}
\label{app:order100_budget}
\cref{tab:app_order100_budget} summarizes Proxy budget interactions under the fixed-member reordered streams (\texttt{order100}, $q{=}0$). In retrospective sweeps, $I{=}\Delta(5){-}\Delta(1)$ stays strictly positive on both streams: DOTA $\approx{+}1.91$~pp $[+0.336, +3.851]$ ($\Delta R@1{=}{-}0.65$, $\Delta R@2{=}{-}0.50$, $\Delta R@5{=}{+}1.26$~pp) and DIOR-R $\approx{+}3.18$~pp $[+1.868, +4.614]$ ($\Delta R@1{=}{-}1.52$, $\Delta R@2{=}{-}0.66$, $\Delta R@5{=}{+}1.66$~pp). Here the \texttt{order100} retrospective point estimates are differences of $2$-decimal rounded per-budget deltas, whereas the $95\%$ CIs are computed directly from $2{,}000$ paired scene/image bootstrap resweeps. Under calibration-only frozen deployment across the four tested policies ($K0$, $K1_{0.8}$, $K2$, $K3$), DOTA \texttt{order100} yields $0$ both-pass cells ($K1_{0.8}$ passes only $A$ at $b{=}1$ [$0.6147$ vs.\ $1.0217$] and $b{=}2$ [$1.7894$ vs.\ $2.5332$]). On DIOR-R \texttt{order100}, $K1_{0.8}$ ($q{=}0$) passes strictly for both arms at $b\!\in\!\{1,2,5\}$, shifting $A{-}C$ from $-2.47$~pp ($b{=}1$: $0.8599/67.67\%$ vs.\ $0.9394/70.14\%$) and $-1.23$~pp ($b{=}2$: $1.7476/74.65\%$ vs.\ $1.7968/75.88\%$) to $+1.42$~pp ($b{=}5$: $4.3343/82.32\%$ vs.\ $4.3300/80.90\%$), giving a descriptive frozen interaction $I{=}{+}3.89$~pp (exact integer difference $((57{,}335{-}56{,}344){-}(47{,}132{-}48{,}853))/69{,}648\times 100{=}{+}3.894$~pp).

\begin{table}[ht]
  \caption{Fixed-member cross-order (\texttt{order100}, $q{=}0$) Proxy budget replication ($A{-}C$; $35{,}653$ DOTA / $69{,}648$ DIOR-R Proxy GTs). Retrospective $95\%$ CIs use $2{,}000$ paired bootstrap resweeps; frozen DIOR-R $K1_{0.8}$ passes strictly at all three budgets (descriptive $I{=}{+}3.89$~pp, exact integer $+3.894$~pp).}
  \label{tab:app_order100_budget}
  \vskip 0.04in
  \centering
  \resizebox{\linewidth}{!}{%
  \begin{scriptsize}
  \begin{tabular}{llrrrr}
    \toprule
    Dataset (\texttt{order100}) & Protocol ($q{=}0$) & $\Delta(1)$ (pp) & $\Delta(2)$ (pp) & $\Delta(5)$ (pp) & $I{=}\Delta(5){-}\Delta(1)$ (pp) \\
    \midrule
    DOTA-v1.0 & Retrospective $A{-}C$ & $-0.65$ [$-2.415, +0.842$] & $-0.50$ [$-2.533, +1.648$] & $+1.26$ [$-0.954, +3.713$] & $\approx{+}1.91$ [$+0.336, +3.851$] \\
    DIOR-R & Retrospective $A{-}C$ & $-1.52$ [$-3.088, -0.105$] & $-0.66$ [$-1.968, +0.496$] & $+1.66$ [$+1.026, +2.302$] & $\approx{+}3.18$ [$+1.868, +4.614$] \\
    DIOR-R & Frozen $K1_{0.8}$ (all pass \passmk) & $-2.47$ ($0.860$ vs.\ $0.939$) & $-1.23$ ($1.748$ vs.\ $1.797$) & $+1.42$ ($4.334$ vs.\ $4.330$) & $+3.89$ (descriptive) \\
    \bottomrule
  \end{tabular}
  \end{scriptsize}%
  }
\end{table}

\section{Vocabulary Generalization, Cross-Detector Drift Prediction, and LVIS/RemoteCLIP Boundaries}
\label{app:vocab_arch}

\subsection{Full Eight-Condition Vocabulary Generalization Frozen Audit ($V0$--$V3$)}
\cref{tab:app_vocab_frozen} complements \cref{tab:vocab} with frozen $K0$, $K3$, and $K4$ ($b{=}1$) compliance and deployment recall across all eight (dataset, vocabulary) conditions on the scene-grouped \texttt{s42} splits ($30\%\!\to\!70\%$).

\begin{table}[htbp]
  \caption{Frozen $b{=}1$ compliance and deployment micro-recall across all $8$ vocabulary conditions ($V0$--$V3$ on DOTA-v1.0 and DIOR-R \texttt{s42}, calibration-only frozen deployment). Each cell reports \texttt{FP (P/F) / Rec\%}. On DOTA $V2$ $K0$, all four methods pass strictly with \meth{Exact} highest ($46.25\%$).}
  \label{tab:app_vocab_frozen}
  \vskip 0.04in
  \centering
  \renewcommand{\arraystretch}{1.06}
  \setlength{\tabcolsep}{9pt}
  \begin{footnotesize}
  \begin{tabular}{lllrrr}
    \toprule
    Dataset & Vocab & Method & Frozen $K0$ & Frozen $K3$ & Frozen $K4$ \\
    \midrule
    \multirow{16}{*}{\textbf{DOTA-v1.0}} & \multirow{4}{*}{$V0$} & \meth{Static} & 0.717(\passmk)/59.12 & 1.124(\failmk)/63.05 & 1.391(\failmk)/65.04 \\
    & & \meth{TDA} & 0.549(\passmk)/57.51 & 1.298(\failmk)/66.07 & 1.268(\failmk)/68.78 \\
    & & \meth{Orth} & 1.780(\failmk)/64.26 & 2.483(\failmk)/67.58 & 1.253(\failmk)/64.89 \\
    & & \meth{Exact} & 1.267(\failmk)/61.39 & 2.201(\failmk)/66.38 & 1.208(\failmk)/66.31 \\
    \cmidrule(lr){2-6}
    & \multirow{4}{*}{$V1$} & \meth{Static} & 0.970(\passmk)/71.93 & 2.497(\failmk)/80.28 & 1.185(\failmk)/79.16 \\
    & & \meth{TDA} & 0.992(\passmk)/67.34 & 2.671(\failmk)/78.71 & 1.364(\failmk)/78.43 \\
    & & \meth{Orth} & 1.126(\failmk)/66.17 & 1.520(\failmk)/69.76 & 1.306(\failmk)/71.17 \\
    & & \meth{Exact} & 1.139(\failmk)/67.81 & 2.100(\failmk)/75.70 & 1.355(\failmk)/76.07 \\
    \cmidrule(lr){2-6}
    & \multirow{4}{*}{$V2$} & \meth{Static} & 0.783(\passmk)/35.95 & 1.078(\failmk)/40.99 & 0.770(\passmk)/35.14 \\
    & & \meth{TDA} & 0.753(\passmk)/36.32 & 1.025(\failmk)/42.96 & 0.701(\passmk)/31.84 \\
    & & \meth{Orth} & 0.994(\passmk)/44.59 & 1.186(\failmk)/46.01 & 1.514(\failmk)/31.43 \\
    & & \textbf{\meth{Exact}} & \textbf{0.914(\passmk)/46.25} & 1.136(\failmk)/48.27 & 2.243(\failmk)/41.98 \\
    \cmidrule(lr){2-6}
    & \multirow{4}{*}{$V3$} & \meth{Static} & 1.623(\failmk)/30.77 & 3.327(\failmk)/62.94 & 1.331(\failmk)/68.56 \\
    & & \meth{TDA} & 1.016(\failmk)/30.56 & 3.130(\failmk)/60.49 & 1.323(\failmk)/70.39 \\
    & & \meth{Orth} & 1.457(\failmk)/60.41 & 2.451(\failmk)/66.74 & 1.432(\failmk)/63.92 \\
    & & \meth{Exact} & 1.387(\failmk)/53.49 & 2.599(\failmk)/65.71 & 1.216(\failmk)/65.90 \\
    \addlinespace[3pt]\midrule\addlinespace[3pt]
    \multirow{16}{*}{\textbf{DIOR-R}} & \multirow{4}{*}{$V0$} & \meth{Static} & 0.955(\passmk)/59.23 & 1.017(\failmk)/61.57 & 0.988(\passmk)/61.74 \\
    & & \meth{TDA} & 0.948(\passmk)/62.23 & 0.980(\passmk)/64.06 & 0.960(\passmk)/65.37 \\
    & & \meth{Orth} & 1.149(\failmk)/71.80 & 1.007(\failmk)/71.99 & 0.962(\passmk)/76.27 \\
    & & \meth{Exact} & 1.066(\failmk)/69.89 & 1.034(\failmk)/71.73 & 1.030(\failmk)/75.06 \\
    \cmidrule(lr){2-6}
    & \multirow{4}{*}{$V1$} & \meth{Static} & 0.975(\passmk)/82.21 & 0.895(\passmk)/81.76 & 0.890(\passmk)/81.77 \\
    & & \meth{TDA} & 0.921(\passmk)/80.91 & 0.866(\passmk)/80.76 & 0.893(\passmk)/81.18 \\
    & & \meth{Orth} & 0.977(\passmk)/75.18 & 0.919(\passmk)/75.58 & 0.956(\passmk)/77.49 \\
    & & \meth{Exact} & 0.968(\passmk)/78.95 & 0.907(\passmk)/79.08 & 0.929(\passmk)/80.28 \\
    \cmidrule(lr){2-6}
    & \multirow{4}{*}{$V2$} & \meth{Static} & 0.957(\passmk)/32.00 & 0.933(\passmk)/42.57 & 0.984(\passmk)/52.24 \\
    & & \meth{TDA} & 0.924(\passmk)/26.11 & 0.884(\passmk)/34.52 & 0.972(\passmk)/52.23 \\
    & & \meth{Orth} & 1.073(\failmk)/13.22 & 0.955(\passmk)/15.75 & 1.890(\failmk)/47.33 \\
    & & \meth{Exact} & 1.030(\failmk)/17.29 & 0.958(\passmk)/23.82 & 1.648(\failmk)/47.78 \\
    \cmidrule(lr){2-6}
    & \multirow{4}{*}{$V3$} & \meth{Static} & 0.927(\passmk)/75.56 & 0.919(\passmk)/77.40 & 0.925(\passmk)/78.06 \\
    & & \meth{TDA} & 0.833(\passmk)/74.34 & 0.844(\passmk)/76.45 & 0.905(\passmk)/77.94 \\
    & & \meth{Orth} & 1.089(\failmk)/68.79 & 0.995(\passmk)/70.56 & 1.076(\failmk)/77.27 \\
    & & \meth{Exact} & 1.090(\failmk)/75.54 & 1.008(\failmk)/76.98 & 1.024(\failmk)/79.17 \\
    \bottomrule
  \end{tabular}
  \end{footnotesize}
\end{table}

\subsection{Prospective Window-Ahead Cross-Detector Drift Prediction}
\begin{figure}[htbp]
  \centering
  \includegraphics[width=\linewidth]{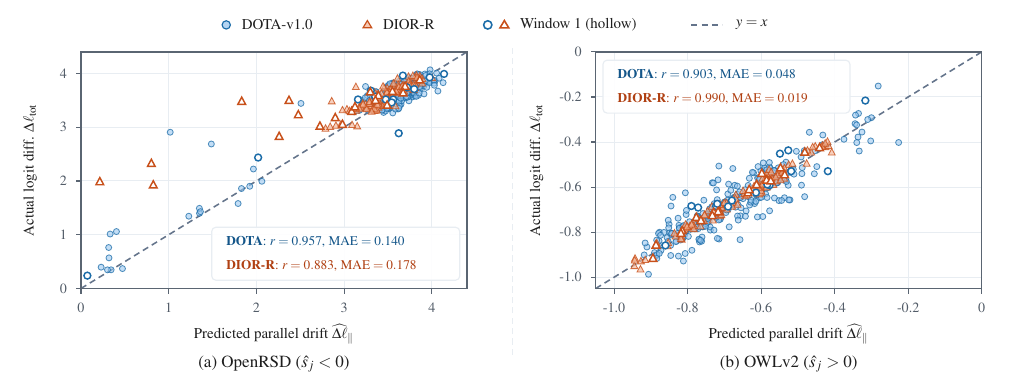}
  \vskip -0.05in
  \caption{Prospective window-ahead predicted parallel drift $\widehat{\Delta\ell}_\parallel$ versus observed total background logit difference $\Delta\ell_{\mathrm{tot}}$ (\meth{Orth}$-$\meth{Exact}) across all $819$ active $(\text{window}, \text{class})$ pairs from \cref{tab:app_window_drift}. \textbf{(a)}~\meth{OpenRSD} ($\hat{s}_j{<}0$, $269$ DOTA + $140$ DIOR-R pairs) aligns tightly along $y{=}x$ in the positive quadrant; \textbf{(b)}~\meth{OWLv2} ($\hat{s}_j{>}0$, $270$ DOTA + $140$ DIOR-R pairs) aligns in the negative quadrant. Hollow markers indicate the first scorable post-warmup window (window~$1$).}
  \label{fig:app_exp63_scatter}
\end{figure}

Across \meth{OpenRSD} and frozen \meth{OWLv2} \citep{minderer2023owlv2} on DOTA and DIOR-R streams, we evaluate window-ahead prediction of background logit differences (\meth{Orth}$-$\meth{Exact}) using unified axis-aligned HBB background masking (max IoU $<0.05$ against all GTs) and common score threshold $0.10$. Streams are partitioned into non-overlapping scene-grouped windows (stride equal to window size): DOTA uses $25$ original scenes per window ($19$ windows total, $15$ classes), and DIOR-R uses $250$ scenes per window across the first $2{,}000$ images ($8$ windows total, $20$ classes). Each evaluation pair is a $(\text{window}, \text{class})$ entry with at least one active template at window start, skipping window~$0$ because no prior window exists. This yields $18{\times}15{=}270$ nominal pairs on DOTA ($269$ active on \meth{OpenRSD} because \cls{Helicopter} is not yet active at the start of window~$1$; $270$ on \meth{OWLv2}) and $7{\times}20{=}140$ active pairs on DIOR-R. The first scored window (window~$1$) uses a lag estimate accumulated during warm-up; excluding this window to assess sensitivity to initialization removes $14$, $15$, $20$, and $20$ pairs on \meth{OpenRSD}~DOTA, \meth{OWLv2}~DOTA, \meth{OpenRSD}~DIOR-R, and \meth{OWLv2}~DIOR-R, respectively. Because a fixed detector-sign baseline (predicting $+1$ for \meth{OpenRSD}, $-1$ for \meth{OWLv2}) already matches sign on $100.0\%$ of active logit-difference windows ($269/269$, $140/140$, $270/270$, $140/140$) and $94.3\%$--$100.0\%$ of post-NMS FP windows, prediction \emph{magnitude} (MAE, Pearson $r$) is the informative test. \cref{tab:app_window_drift} reports total logit-difference metrics both across all scorable post-warmup windows and after excluding the first scorable post-warmup window, and \cref{fig:app_exp63_scatter} visualizes all $819$ active $(\text{window}, \text{class})$ pairs along $y{=}x$ across both detector sign regimes. Cross-unit correlations for post-NMS TrueBG@0.10 differences are $r{=}0.322$ (geo) vs.\ $0.266$ (lag) on \meth{OpenRSD} DOTA, $0.257$ vs.\ $0.194$ on \meth{OpenRSD} DIOR-R, $0.464$ vs.\ $0.332$ on \meth{OWLv2} DOTA, and $0.537$ vs.\ $0.433$ on \meth{OWLv2} DIOR-R.

\begin{table}[ht]
  \caption{Prospective window-ahead prediction of total background logit difference (\meth{Orth}$-$\meth{Exact}) across all four detector $\times$ dataset streams, comparing the closed-form geometric parallel term against the lagged empirical window predictor before and after excluding the first scorable post-warmup window. Even after excluding the first window, the geometric formula retains higher Pearson $r$ on all $4/4$ streams while the lagged baseline achieves lower MAE on both \meth{OpenRSD} streams.}
  \label{tab:app_window_drift}
  \vskip 0.04in
  \centering
  \resizebox{\linewidth}{!}{%
  \begin{scriptsize}
  \begin{tabular}{llrrrrrr}
    \toprule
    Detector $\times$ Dataset & Window Scope & Pairs & Geo MAE & Lag MAE & Geo Pearson $r$ & Lag Pearson $r$ & Fixed-Sign Acc. \\
    \midrule
    \meth{OpenRSD} $\times$ DOTA & All scorable & 269 & \textbf{0.1398} & 0.1576 & \textbf{0.9566} & 0.8417 & 100.0\% \\
    \meth{OpenRSD} $\times$ DOTA & Drop 1st scorable & 255 & 0.1355 & \textbf{0.1045} & \textbf{0.9564} & 0.9213 & 100.0\% \\
    \meth{OpenRSD} $\times$ DIOR-R & All scorable & 140 & \textbf{0.1784} & 0.2873 & \textbf{0.8833} & 0.7159 & 100.0\% \\
    \meth{OpenRSD} $\times$ DIOR-R & Drop 1st scorable & 120 & 0.1202 & \textbf{0.0954} & \textbf{0.8735} & 0.6654 & 100.0\% \\
    \midrule
    \meth{OWLv2} $\times$ DOTA & All scorable & 270 & \textbf{0.0482} & 0.0907 & \textbf{0.9034} & 0.6903 & 100.0\% \\
    \meth{OWLv2} $\times$ DOTA & Drop 1st scorable & 255 & \textbf{0.0481} & 0.0698 & \textbf{0.9023} & 0.8135 & 100.0\% \\
    \meth{OWLv2} $\times$ DIOR-R & All scorable & 140 & \textbf{0.0190} & 0.0578 & \textbf{0.9897} & 0.8491 & 100.0\% \\
    \meth{OWLv2} $\times$ DIOR-R & Drop 1st scorable & 120 & \textbf{0.0190} & 0.0455 & \textbf{0.9895} & 0.9602 & 100.0\% \\
    \bottomrule
  \end{tabular}
  \end{scriptsize}%
  }
\end{table}

\subsection{Complete \meth{OWLv2} Aerial HBB, Official LVIS Validation, and \meth{RemoteCLIP-RN50} Sanity Checks}
\cref{tab:app_owlv2_aerial} reports all seven causal single-pass variants on frozen \meth{OWLv2} (\texttt{google/owlv2-base-patch16-ensemble}, direct aerial prompts \texttt{"an aerial photo of a ..."}, $500$ images/dataset, with DOTA using the first $500$ filename-sorted non-empty patches), complementing recent zero-shot aerial evaluations noting high \meth{OWLv2} false-positive rates \citep{tsourveloudis2026aerial}. Because \meth{OWLv2}'s baseline background projections are positive ($\hat{s}_j{>}0$), shrinking $P_{16} w_j$ (\meth{Orth~r16}) drives background logits \emph{downward} (\texttt{bgDrift} $-0.700$ and $-0.469$), yielding lower TrueBG@0.10 than \meth{Exact~r16} while \meth{Exact~r16} still outperforms \meth{Static} on AP50 ($+3.34$ and $+3.73$). \cref{tab:app_lvis} reports official $1{,}203$-class \texttt{LVISEval} ($4{,}809$ images in LVIS v1 val $\cap$ COCO \texttt{val2017} \citep{lin2014coco,gupta2019lvis}). Adding \meth{OpenRSD}-style count and coherence gating blocks $249$ sparse tail classes ($1{,}093\!\to\!844$ active) and recovers $+2.17$ to $+2.24$ AP, yet stays $-4.29$ to $-4.50$ AP below \meth{Static}. On a separate $500$-image, $20$-class custom LVIS-subset diagnostic (Clean vs.\ Heavy Fog $\alpha_{\text{fog}}{=}0.65$), federated subset R@1/2/5 is $57.2/67.6/76.2\%$ (\meth{Static}), $61.4/68.6/75.8\%$ (\meth{Orth}), and $62.3/69.6/76.3\%$ (\meth{Exact}) under Clean, and $47.6/55.0/62.2\%$, $50.8/55.5/61.5\%$, and $50.7/56.0/62.0\%$ under Fog. Because this diagnostic drops image-category pairs marked as non-exhaustive, all official LVIS claims rely exclusively on \cref{tab:app_lvis}. Finally, \cref{tab:app_remoteclip} provides a $200$-image causal region-head sanity check scoring automatic \meth{OpenRSD} rotated proposals with frozen \meth{RemoteCLIP-RN50} \citep{liu2024remoteclip}. Note that \meth{OWLv2}'s live projection error ($\sim 10^{-4}$ vs.\ $1.30{\times}10^{-7}$ on \meth{OpenRSD}) reflects two implementation differences: \meth{OWLv2} computes its rank-$16$ basis via \texttt{float32} SVD over up to $4{,}096{\times}512$ matrices and audits projection error using the $L_2$ norm, whereas \meth{OpenRSD} accumulates covariance and solves \texttt{eigh} in \texttt{float64} and logs the $L_\infty$ norm.

\begin{table}[ht]
  \caption{Complete causal single-pass \meth{OWLv2} aerial HBB results ($500$ images/dataset; TrueBG@0.10 at $\text{IoU}<0.10$, paired flip at $0.15$ with $\text{IoU}<0.05$; live audit \texttt{r16\_max\_proj\_err} $=1.11{\times}10^{-4}$ DIOR-R, $1.03{\times}10^{-4}$ DOTA; \texttt{max\_norm\_err} $=1.19{\times}10^{-7}$).}
  \label{tab:app_owlv2_aerial}
  \vskip 0.04in
  \centering
  \resizebox{\linewidth}{!}{%
  \begin{scriptsize}
  \begin{tabular}{lcccc}
    \toprule
    Method & DIOR-R AP50 (R@1/2/5) & DIOR-R TrueBG / bgDrift / Flip / fgGain & DOTA AP50 (R@1/2/5) & DOTA TrueBG / bgDrift / Flip / fgGain \\
    \midrule
    \meth{Static} & 9.61 (6.1 / 10.1 / 19.1) & 15.94 / $+0.000$ / 0.00\% / $+0.000$ & 17.50 (3.0 / 4.4 / 10.6) & 30.75 / $+0.000$ / 0.00\% / $+0.000$ \\
    \texttt{raw\_blend} & 12.15 (4.5 / 9.7 / 19.3) & 259.29 / $+4.088$ / 31.76\% / $+2.567$ & 18.25 (3.7 / 6.9 / 12.6) & 232.39 / $+3.708$ / 29.28\% / $+2.705$ \\
    Random r16 & 12.21 (5.1 / 10.4 / 20.2) & 257.77 / $+3.975$ / 30.59\% / $+2.507$ & 18.13 (4.0 / 7.2 / 12.8) & 231.57 / $+3.620$ / 28.53\% / $+2.631$ \\
    \meth{TDA-adapted} & 10.31 (5.0 / 9.9 / 20.8) & 24.55 / $+0.086$ / 0.20\% / $+0.084$ & 18.47 (3.3 / 5.8 / 12.2) & 42.19 / $+0.064$ / 0.47\% / $+0.045$ \\
    \meth{Orth r16} & 12.66 (\textbf{7.6 / 17.8 / 30.7}) & 21.67 / $-0.700$ / 0.25\% / $-0.254$ & \textbf{21.46} (\textbf{5.5 / 9.0 / 16.1}) & 43.03 / $-0.469$ / 0.77\% / $-0.204$ \\
    \meth{Exact r8} & 12.24 (5.8 / 15.5 / 27.7) & 66.20 / $+0.286$ / 1.76\% / $+0.895$ & 20.73 (4.4 / 8.0 / 14.7) & 85.37 / $+0.308$ / 2.74\% / $+0.785$ \\
    \textbf{\meth{Exact r16}} & \textbf{12.95} (7.4 / 17.2 / 29.6) & 41.00 / $+0.165$ / 0.76\% / $+0.608$ & 21.23 (5.4 / 8.8 / 15.7) & 64.55 / $+0.187$ / 1.61\% / $+0.540$ \\
    \bottomrule
  \end{tabular}
  \end{scriptsize}%
  }
\end{table}

\begin{table}[ht]
  \caption{Official \texttt{LVISEval} on \meth{OWLv2} ($4{,}809$ images, $1{,}203$ classes; live \texttt{max\_proj\_err} $=1.06{\times}10^{-4}$, \texttt{max\_norm\_err} $=1.79{\times}10^{-7}$). Ungated runs ($n_{\min}{=}1$) adapt $1{,}093$ classes; \meth{OpenRSD}-style gated runs ($n_{\min}{=}4, \tau_{\text{coh}}{=}0.40$) block $249$ sparse tail classes ($844$ active) yet stay negative vs.\ \meth{Static}.}
  \label{tab:app_lvis}
  \vskip 0.04in
  \centering
  \begin{scriptsize}
  \begin{tabular}{lrrrrrr}
    \toprule
    Method & AP & AP50 & APr (Rare) & APc (Common) & APf (Frequent) & ms/img \\
    \midrule
    \textbf{\meth{Static} (\meth{OWLv2})} & \textbf{48.68} & \textbf{66.54} & \textbf{41.56} & \textbf{50.43} & \textbf{48.40} & 390.1 \\
    \texttt{raw\_blend} (ungated) & 32.80 & 45.18 & 13.88 & 24.63 & 43.44 & 396.4 \\
    \meth{TDA-adapted} (online) & 48.41 & 66.19 & 41.35 & 49.87 & 48.39 & 2713.1 \\
    \meth{Orth r16} (ungated $n_{\min}{=}1$) & 42.22 & 57.49 & 32.80 & 39.60 & 46.23 & 817.9 \\
    \meth{Exact r16} (ungated $n_{\min}{=}1$) & 41.94 & 57.09 & 32.41 & 38.98 & 46.28 & 818.1 \\
    \meth{Orth r16} (\meth{OpenRSD}-style gated) & 44.39 & 60.57 & 36.06 & 44.15 & 46.09 & 1517.2 \\
    \textbf{\meth{Exact r16} (\meth{OpenRSD}-style gated)} & 44.18 & 60.32 & 35.01 & 43.94 & 46.06 & 1517.9 \\
    \bottomrule
  \end{tabular}
  \end{scriptsize}
\end{table}

\begin{table}[ht]
  \caption{Causal region-head sanity check (\meth{RemoteCLIP-RN50} scoring automatic \meth{OpenRSD} rotated proposals, $200$ images/dataset, non-empty DOTA patches). Dashes (---) indicate FROC values omitted for collapsed runs.}
  \label{tab:app_remoteclip}
  \vskip 0.04in
  \centering
  \begin{scriptsize}
  \begin{tabular}{lrrrr}
    \toprule
    Method & DOTA-v1.0 E2E AP50 & DOTA R@1 / 2 / 5 & DIOR-R E2E AP50 & DIOR-R R@1 / 2 / 5 \\
    \midrule
    \meth{Static} (\meth{RemoteCLIP-RN50}) & 16.84 & 4.3 / 6.3 / 8.3 & 23.17 & 7.1 / 9.8 / 12.8 \\
    \texttt{raw\_blend} (online) & 11.16 & --- & 13.69 & --- \\
    Random rank-16 (online) & 11.14 & --- & 13.71 & --- \\
    \meth{TDA-adapted} (online) & 17.17 & 5.6 / 6.7 / 8.8 & 23.18 & 7.7 / 10.6 / 15.1 \\
    \meth{Orth r16} (online) & 13.45 & --- & 23.31 & 7.9 / 10.3 / 13.6 \\
    \textbf{\meth{Exact r16}} & \textbf{17.43} & 5.4 / 6.7 / 7.9 & 23.09 & 7.8 / \textbf{11.1} / 14.3 \\
    \bottomrule
  \end{tabular}
  \end{scriptsize}
\end{table}

\section{Reproducibility, Latency Decomposition, and Licenses}
\label{app:repro}

\subsection{Compute Environment and Same-GPU Latency Decomposition}
All primary GPU inference streams were executed on NVIDIA L20 GPUs (PyTorch 2.x, MMDetection/MMRotate stack \citep{zhou2022mmrotate} for \meth{OpenRSD~A12}, HuggingFace \texttt{transformers} for \meth{OWLv2}). \cref{tab:app_latency} reports our same-GPU latency audit alongside per-split deployment timings. Because our research harness executes \texttt{bbox\_head} twice per frame for all adapted methods (one static pass for leak-free prototype mining, one adapted pass for scoring), single-view \meth{TDA-adapted} measures $2.23\times$ \meth{Static}. Vectorized \meth{Exact~r8} (+CoCal, $3.31\times$) is faster than unvectorized \meth{Orth~r8} ($3.96\times$) because \meth{Orth~r8} remains unvectorized and emits $18.2\times$ more candidates above the NMS floor, inflating \texttt{nms\_rotated} latency. Reusing shared static head features in a production single-pass engine may reduce overhead across adapted methods, though we did not measure this optimization. Because jobs ran on shared multi-tenant L20 GPUs, absolute millisecond timings fluctuate across sessions and comparisons should rely on within-session relative multipliers (\meth{Ratio vs.\ Static}).

\begin{table}[ht]
  \caption{Same-GPU latency audit on shared multi-tenant NVIDIA L20 (Top: $100$ DIOR-R images + $10$ warmup, vectorized \meth{Exact~r8} numerical parity $4.47{\times}10^{-8}$; Middle: separate raw unvectorized-hook session at \meth{Static} $360.2$~ms; Bottom: per-split deployment timings excluding raw image I/O).}
  \label{tab:app_latency}
  \vskip 0.04in
  \centering
  \resizebox{\linewidth}{!}{%
  \setlength{\tabcolsep}{4pt}
  \begin{scriptsize}
  \begin{tabular}{llrrrrl}
    \toprule
    Benchmark / Split & Method & Mean (ms) & P50 (ms) & P95 (ms) & Ratio vs.\ Static & CoCal Rate / Per-Trigger \\
    \midrule
    \multirow{6}{*}{\textbf{Same-GPU Clean} (DIOR 100 imgs)} & \meth{Static} & 533.5 & 491.7 & 822.4 & 1.00$\times$ & --- \\
    & \meth{TDA-adapted} & 1189.3 & 1113.3 & 1780.2 & 2.23$\times$ & --- \\
    & \meth{SOBA-inspired} ($\alpha{=}2.0$) & 1288.3 & 1199.9 & 1927.2 & 2.41$\times$ & --- \\
    & \meth{BCA+ dense} ($\gamma{=}0.5$) & 1344.8 & 1298.7 & 1923.8 & 2.52$\times$ & --- \\
    & \meth{Orth r8} (unvectorized) & 2111.7 & 2042.8 & 2912.5 & 3.96$\times$ & 0.60 / 652.0~ms \\
    & \textbf{\meth{Exact r8}} (vectorized) & 1768.4 & 1689.5 & 2879.9 & 3.31$\times$ & 0.60 / 672.9~ms \\
    \midrule
    \multirow{2}{*}{\textbf{Same-GPU Raw Hook} (separate run)} & \meth{Static} & 360.2 & 360.8 & 525.4 & 1.00$\times$ & --- \\
    & \meth{Exact r8} (unvectorized) & 3100.3 & 3148.1 & 3975.0 & 8.61$\times$ & 0.60 / 469.1~ms \\
    \midrule
    \textbf{Deploy DIOR \texttt{s42}} ($8{,}217$ imgs) & Static / TDA / Orth / \textbf{Exact} & 364.3 / 809.1 / 1543.4 / 1159.2 & 350.7 / 789.9 / 1550.7 / 1112.6 & 640.7 / 1374.2 / 2428.5 / 1987.1 & 1.00 / 2.22 / 4.24 / 3.18$\times$ & CoCal: 0.506 \\
    \textbf{Deploy DIOR \texttt{s100}} ($2{,}100$ imgs) & Static / TDA / Orth / \textbf{Exact} & 196.8 / 379.1 / 679.7 / 520.3 & 183.1 / 363.6 / 648.4 / 491.7 & 383.1 / 671.0 / 1184.9 / 939.5 & 1.00 / 1.93 / 3.45 / 2.64$\times$ & CoCal: 0.538 \\
    \textbf{Deploy DIOR \texttt{s2026}} ($2{,}100$ imgs) & Static / TDA / Orth / \textbf{Exact} & 195.8 / 388.4 / 711.1 / 548.5 & 189.0 / 363.4 / 675.0 / 519.6 & 375.2 / 705.2 / 1262.0 / 962.1 & 1.00 / 1.98 / 3.63 / 2.80$\times$ & CoCal: 0.525 \\
    \textbf{Deploy DOTA \texttt{s42}} ($3{,}875$ patches) & Static / TDA / Orth / \textbf{Exact} & 177.3 / 353.4 / 609.1 / 481.9 & 159.7 / 309.6 / 543.6 / 431.5 & 363.0 / 728.2 / 1274.7 / 1004.6 & 1.00 / 1.99 / 3.44 / 2.72$\times$ & CoCal: 0.522 \\
    \textbf{Deploy DOTA \texttt{s100}} ($3{,}616$ patches) & Static / TDA / Orth / \textbf{Exact} & 109.7 / 207.3 / 345.5 / 278.2 & 81.7 / 159.5 / 276.1 / 220.4 & 263.0 / 483.9 / 831.9 / 622.2 & 1.00 / 1.89 / 3.15 / 2.54$\times$ & CoCal: 0.541 \\
    \textbf{Deploy DOTA \texttt{s2026}} ($3{,}586$ patches) & Static / TDA / Orth / \textbf{Exact} & 114.5 / 219.7 / 364.4 / 294.1 & 87.1 / 171.0 / 288.3 / 238.3 & 271.3 / 496.4 / 874.7 / 659.8 & 1.00 / 1.92 / 3.18 / 2.57$\times$ & CoCal: 0.519 \\
    \bottomrule
  \end{tabular}
  \end{scriptsize}%
  }
\end{table}

\subsection{Reproducibility Summary}
All experiments use public benchmark splits and frozen pretrained checkpoints listed below; all reported tables, calibration replays, stage-localization counts, and vector figures are generated deterministically from archived prediction records and real-case crop manifests without synthetic box editing. Automated consistency checks verify zero image and parent-scene overlap across calibration and deployment splits, consistent integer counts across all $210$ frozen-budget comparisons, subset and intervention assertions, and numerical parity for vectorized \meth{Exact~r8}.

\subsection{Dataset and Model Licenses}
All datasets and pretrained checkpoints are publicly available for academic research under their respective licenses: DOTA-v1.0 \citep[academic research use]{xia2018dota}, DIOR-R \citep[academic research use]{cheng2022anchor}, COCO \citep[annotations under CC-BY 4.0; images subject to Flickr Terms of Use]{lin2014coco}, LVIS v1 \citep[CC-BY 4.0]{gupta2019lvis}, \meth{OpenRSD} \citep[Apache-2.0 / research release]{huang2025openrsd}, \meth{OWLv2} \citep[Apache-2.0]{minderer2023owlv2}, and \meth{RemoteCLIP} \citep[MIT / academic release]{liu2024remoteclip}. No raw dataset images or third-party weights are redistributed.

\end{document}